\documentclass[10pt,a4paper]{genrender_report}
\ifdefined\pdfsuppressptexinfo\pdfsuppressptexinfo=-1\relax\fi
\usepackage[utf8]{inputenc}
\usepackage{amsmath,amsfonts,bm}

\def\eqref#1{equation~\ref{#1}}

\def\1{\bm{1}}

\DeclareMathAlphabet{\mathsfit}{\encodingdefault}{\sfdefault}{m}{sl}
\SetMathAlphabet{\mathsfit}{bold}{\encodingdefault}{\sfdefault}{bx}{n}

\usepackage{amsmath,amssymb,amsfonts,amsthm}
\usepackage{tabularx,enumitem,float,longtable,makecell,colortbl,pifont,array,adjustbox}
\usepackage{tikz}
\usetikzlibrary{arrows.meta,positioning,fit,calc,shapes.geometric,shapes.misc,backgrounds,decorations.pathreplacing}
\newcommand{\Rtheta}{R_\theta}

\newcommand{\obsfn}{\Phi}
\newcommand{\compiler}{\mathcal{P}}
\newcommand{\dyn}{F}

\newcommand{\chunk}[1]{^{(#1)}}

\newcommand{\statusreported}{\textsf{\scriptsize\color{grteal}[reported]}}
\newcommand{\statusadapted}{\textsf{\scriptsize\color{grsea!80!black}[adapted]}}
\newcommand{\statusproposed}{\textsf{\scriptsize\color{grcoral}[proposed]}}
\newcommand{\yes}{\ding{51}}

\newtcolorbox{insight}[2][]{enhanced,breakable,colback=grpaper,
  colframe=grrule,boxrule=0.45pt,arc=0.7mm,left=3mm,right=3mm,
  top=1.5mm,bottom=1.5mm,fonttitle=\sffamily\bfseries\small,
  coltitle=grteal,colbacktitle=grsaffron!13!grpaper,title={#2},#1}
\newtcolorbox{takeaway}[1][]{enhanced,breakable,colback=grmist!80!white,
  colframe=grteal!28!white,boxrule=0.45pt,arc=0.7mm,left=3mm,right=3mm,
  top=1.2mm,bottom=1.2mm,fonttitle=\sffamily\bfseries\small,coltitle=grteal,
  colbacktitle=grteal!11!grmist,title={Takeaways},#1}
\newtcolorbox{crosstier}[2][]{enhanced,breakable,colback=grsea!6!white,
  colframe=grsea!80!black,boxrule=0.5pt,arc=1.6mm,left=3mm,right=3mm,
  top=1.5mm,bottom=1.5mm,fonttitle=\sffamily\bfseries\small,coltitle=white,
  colbacktitle=grsea!85!black,title={Across tiers: #2},#1}
\newtcolorbox{runningexample}[2][]{enhanced,breakable,
  colback=grpaper!55!white,colframe=grteal!28!white,
  borderline west={2.2pt}{0pt}{grteal},
  boxrule=0.45pt,arc=1.8mm,
  left=3.6mm,right=3.4mm,top=2.2mm,bottom=2.2mm,
  toptitle=1.6mm,bottomtitle=1.6mm,
  fonttitle=\sffamily\bfseries\small,coltitle=grteal,
  colbacktitle=grmist!90!white,
  title={\faCompass[regular]\hspace{0.45em}Running example:\hspace{0.3em}#2},#1}

\newif\ifshowauthornotes\showauthornotestrue
\newcommand{\authornote}[1]{}

\setlist[itemize]{leftmargin=1.4em,itemsep=2pt,topsep=4pt}
\setlist[enumerate]{leftmargin=1.7em,itemsep=2pt,topsep=4pt}
\renewcommand{\arraystretch}{1.12}

\renewcommand{\eqref}[1]{(\ref{#1})}

\newcolumntype{L}[1]{>{\raggedright\arraybackslash}p{#1}}
\newcolumntype{Y}{>{\raggedright\arraybackslash}X}

\newif\ifshowboard\showboardfalse
\definecolor{grok}{HTML}{2E7D4F}

\newcommand{\chapterbrief}[5]{}

\newcommand{\todo}[1]{}

\newcommand{\agentstatus}[1]{}

\definecolor{grblue}{HTML}{526F91}
\definecolor{grplum}{HTML}{806886}
\definecolor{grgold}{HTML}{AD803B}
\newcommand{\grtag}[2]{\begingroup\setlength{\fboxsep}{2.2pt}\colorbox{#1!13!white}{\textcolor{#1}{\sffamily\bfseries\scriptsize\strut #2}}\endgroup}
\newcommand{\grkey}[2]{\begingroup\setlength{\fboxsep}{2.5pt}\colorbox{#1}{\textcolor{white}{\sffamily\bfseries\scriptsize\strut #2}}\endgroup}
\newcommand{\grmark}{\textcolor{grteal}{\ding{51}}}
\newcommand{\gropt}{\textcolor{grgold}{$\circ$}}
\newcommand{\gropen}{\textcolor{black!30}{\textendash}}
\newcommand{\grcross}{\textcolor{black!45}{\ding{55}}}
\newcommand{\grnr}{\textcolor{black!45}{\textsf{\scriptsize NR}}}
\newcommand{\cmpmethod}[2]{#1 {\scriptsize\textcolor{grblue}{\citep{#2}}}}
\newcommand{\cmpgroup}[2]{\rowcolor{grteal!8!white}\multicolumn{#1}{@{}l}{\strut\sffamily\bfseries\color{grteal}#2}\\}
\DeclareRobustCommand{\cmpicon}[2]{\makebox[4.1mm][c]{\tikz[baseline=0.65mm,x=1mm,y=1mm,line width=0.58pt,line cap=round,line join=round,draw=#1,fill=#1]{\path[use as bounding box] (0,0) rectangle (3.7,3.5);\csname grglyph#2\endcsname}}}
\colorlet{grictext}{grteal}\colorlet{gricapp}{grgold}\colorlet{griccomp}{grcoral}%
\colorlet{gricstruct}{grplum}\colorlet{gricoff}{black!23}%
\def\grdefic#1#2#3{\expandafter\def\csname gric-glyph-#1\endcsname{#2}\expandafter\def\csname gric-col-#1\endcsname{#3}}
\grdefic{text}{prompt}{grictext}
\grdefic{image}{image}{gricapp}
\grdefic{video}{film}{gricapp}
\grdefic{audio}{volume-up}{gricapp}
\grdefic{compose}{compose}{griccomp}
\grdefic{proxy}{cube}{gricstruct}
\grdefic{depth}{database}{gricstruct}
\grdefic{semantics}{paint-brush}{gricstruct}
\grdefic{gbuffer}{layer-group}{gricstruct}
\grdefic{boxes}{vector-square}{gricstruct}
\grdefic{identity}{user}{gricapp}
\grdefic{look}{palette}{gricapp}
\grdefic{sound}{volume-up}{gricapp}
\grdefic{style}{sun}{gricapp}
\grdefic{geometry}{setsquare}{gricstruct}
\grdefic{motion}{running}{gricstruct}
\grdefic{camera}{video}{gricstruct}
\grdefic{events}{clock}{gricstruct}
\grdefic{fixed}{fixed}{gricstruct}
\grdefic{stream}{stream}{gricstruct}
\newcommand{\gricdraw}[2]{\ifcsname gric-glyph-#2\endcsname\else\PackageError{table_symbols}{Unknown icon `#2'}{Use a name from the shared icon vocabulary.}\fi
  \edef\grictmp{\noexpand\cmpicon{#1}{\csname gric-glyph-#2\endcsname}}\grictmp}
\DeclareRobustCommand{\gri}[2][on]{\ifstrequal{#1}{off}{\gricdraw{gricoff}{#2}}{\gricdraw{\csname gric-col-#2\endcsname}{#2}}}
\newcommand{\gron}[2]{\ifnum#1=1 \gri{#2}\else\gri[off]{#2}\fi}
\newcommand{\cmpinputs}[5]{\gron{#1}{depth}\gron{#2}{semantics}\gron{#3}{gbuffer}\gron{#4}{proxy}\gron{#5}{boxes}}
\newcommand{\cmprefs}[3]{\gron{#1}{image}\gron{#2}{video}\gron{#3}{audio}}

\newcommand{\cmphead}[1]{{\sffamily\bfseries #1}}

\expandafter\def\csname grglyphdatabase\endcsname{\draw (0.2,0.6)--(1.9,0.1)--(3.5,0.6) (0.2,1.4)--(1.9,0.9)--(3.5,1.4);\draw (0.2,2.3)--(1.9,3)--(3.5,2.3)--(1.9,1.6)--cycle;\draw[densely dotted] (1.9,1.55)--(1.9,0.1);}

\expandafter\def\csname grglyphpaint-brush\endcsname{\draw (0.3,0.3) rectangle (3.3,3.1);\draw (0.3,1.3)--(1.4,1.3)--(1.4,3.1) (1.4,2.1)--(3.3,2.1);\fill (0.7,0.7) circle (0.2);\draw (2,0.7)--(2.8,1.5);}

\expandafter\def\csname grglyphlayer-group\endcsname{\draw (0.25,0.3) rectangle (2.45,2.5);\draw (0.8,2.5)--(0.8,3.05)--(3,3.05)--(3,0.85)--(2.45,0.85);\draw (0.7,1.3)--(1.25,1.9)--(2,0.9);\fill (0.75,0.75) circle (0.16);}

\expandafter\def\csname grglyphcube\endcsname{\draw (0.15,0.8)--(1.8,0.15)--(3.5,0.8)--(1.8,1.45)--cycle;\draw (0.8,1.05)--(0.8,2.3)--(1.6,2.8)--(2.5,2.3)--(2.5,1.05);\draw (0.8,2.3)--(1.6,1.8)--(2.5,2.3) (1.6,1.8)--(1.6,0.6);}

\expandafter\def\csname grglyphvector-square\endcsname{\draw (0.2,2.6)--(0.2,3.1)--(0.8,3.1) (2.9,3.1)--(3.5,3.1)--(3.5,2.6) (0.2,0.8)--(0.2,0.3)--(0.8,0.3) (2.9,0.3)--(3.5,0.3)--(3.5,0.8);\draw (0.7,0.7) rectangle (1.6,2.3);\draw (2,0.7) rectangle (3,1.7);}

\expandafter\def\csname grglyphimage\endcsname{\draw (0.25,0.3)--(3.3,0.3)--(3.3,2.4)--(2.7,3)--(0.25,3)--cycle;\draw (2.7,3)--(2.7,2.4)--(3.3,2.4);\draw (0.6,0.7)--(1.4,1.65)--(2.1,0.85)--(2.6,1.3);\fill (0.9,2.25) circle (0.2);}

\expandafter\def\csname grglyphfilm\endcsname{\draw (0.2,0.6) rectangle (1.15,2.65);\draw (1.4,0.6) rectangle (2.35,2.65);\draw (2.6,0.6) rectangle (3.55,2.65);\draw (0.55,1.4)--(0.85,1.85) (1.7,1.15)--(2,1.9) (2.9,1.8)--(3.2,1.2);}

\expandafter\def\csname grglyphvolume-up\endcsname{\draw (0.2,1.65)--(0.65,1.65)--(1,2.7)--(1.45,0.65)--(1.85,2.25)--(2.25,1.05)--(2.6,1.65)--(3.4,1.65);\fill (3.4,1.65) circle (0.17);}

\expandafter\def\csname grglyphuser\endcsname{\draw (1.8,2.5) circle (0.65);\draw (0.5,0.45)..controls(0.5,1.65)and(3.1,1.65)..(3.1,0.45);\draw (0.3,2.3)--(0.3,3.2)--(1.1,3.2) (2.5,3.2)--(3.3,3.2)--(3.3,2.3);}

\expandafter\def\csname grglyphpalette\endcsname{\draw (0.3,0.4) rectangle (3.2,3.1);\draw (1.75,0.4)--(1.75,3.1) (0.3,1.75)--(3.2,1.75);\draw (0.5,0.65)--(1.5,1.5) (0.5,1.05)--(1.1,1.55);\fill (2.5,2.4) circle (0.3);}

\expandafter\def\csname grglyphsun\endcsname{\draw (1.75,1.65) circle (0.7);\draw (1.75,2.6)--(1.75,3.15) (1.75,0.15)--(1.75,0.7) (0.25,1.65)--(0.8,1.65) (2.7,1.65)--(3.25,1.65);\draw (0.55,2.85)--(1,2.4) (2.5,0.9)--(2.95,0.45);}

\expandafter\def\csname grglyphrunning\endcsname{\draw (0.3,0.5)..controls(0.5,2.6)and(1.6,0.9)..(2,2.1)..controls(2.4,3.3)and(3.2,2.9)..(3.3,2.3);\draw (2.75,2.55)--(3.3,2.3)--(3.45,2.95);\fill (0.3,0.5) circle (0.22);}

\expandafter\def\csname grglyphvideo\endcsname{\draw (0.25,1) rectangle (1.5,2.4);\draw (1.5,1.65)--(3.3,0.45)--(3.3,2.95)--cycle;\draw (0.85,1)--(0.85,0.35);\fill (0.85,1.7) circle (0.2);}

\expandafter\def\csname grglyphclock\endcsname{\draw (0.15,1.3)--(3.5,1.3);\draw (0.7,0.9)--(0.7,1.7) (2.9,0.9)--(2.9,1.7);\draw (1.8,0.85)--(2.25,1.3)--(1.8,1.75)--(1.35,1.3)--cycle;\draw (1.8,2.1)--(1.8,3);}

\expandafter\def\csname grglyphprompt\endcsname{\draw (0.3,0.7)--(0.3,3)--(3.3,3)--(3.3,0.7)--(1.25,0.7)--(0.65,0.2)--(0.65,0.7)--cycle;\draw (0.85,2.3)--(2.75,2.3) (0.85,1.5)--(2.15,1.5);}
\expandafter\def\csname grglyphcompose\endcsname{\draw (0.15,2.1) rectangle (1.05,3.1);\draw (1.4,2.1) rectangle (2.3,3.1);\draw (2.65,2.1) rectangle (3.55,3.1);\draw (0.6,2.1)--(0.6,1.35)--(3.1,1.35)--(3.1,2.1) (1.85,2.1)--(1.85,0.8);\draw (1.2,0.2) rectangle (2.5,0.8);}
\expandafter\def\csname grglyphfixed\endcsname{\draw (0.15,0.65)--(0.15,2.6) (3.55,0.65)--(3.55,2.6);\draw (0.55,1.05) rectangle (3.15,2.2);\draw (1.4,1.05)--(1.4,2.2) (2.3,1.05)--(2.3,2.2);}
\expandafter\def\csname grglyphstream\endcsname{\draw (0.1,1.05) rectangle (0.95,2.2);\draw (1.3,1.05) rectangle (2.15,2.2);\draw (2.5,1.6)--(3.6,1.6)--(3.1,2.1) (3.6,1.6)--(3.1,1.1);}
\expandafter\def\csname grglyphsetsquare\endcsname{\draw (0.3,0.3)--(0.3,3.2)--(1.15,3.2)--(1.15,1.15)--(3.4,1.15)--(3.4,0.3)--cycle;\draw (0.3,2.45)--(0.75,2.45) (0.3,1.75)--(0.75,1.75) (1.9,0.3)--(1.9,0.75) (2.65,0.3)--(2.65,0.75);}

\title{Video Models as Generative Renderers:}
\subtitle{Foundations, Interfaces, Systems, and Beyond}
\newcommand{\grleadicon}{%
  \raisebox{0.42ex}{\tikz[x=1mm,y=1mm,baseline=-0.1mm]{%
    \fill[grcovergold] (0,0.94) -- (0.29,0.29) -- (0.94,0) -- (0.29,-0.29)
      -- (0,-0.94) -- (-0.29,-0.29) -- (-0.94,0) -- (-0.29,0.29) -- cycle;}}}%
\newcommand{\grcoreicon}{%
  \raisebox{0.46ex}{\tikz[x=1mm,y=1mm,baseline=-0.1mm]{%
    \fill[grcoveraccent] (90:0.86) -- (126:0.35) -- (162:0.86) -- (198:0.35) -- (234:0.86)
      -- (270:0.35) -- (306:0.86) -- (342:0.35) -- (18:0.86) -- (54:0.35) -- cycle;}}}%
\newcommand{\grsenioricon}{%
  \raisebox{0.42ex}{\tikz[x=1mm,y=1mm,baseline=-0.1mm]{%
    \fill[grplum] (0,0.85) -- (0.76,0) -- (0,-0.85) -- (-0.76,0) -- cycle;}}}%

\renewcommand{\authorlist}{%
  \begingroup
  \setlength{\parskip}{0pt}\coverfont\bfseries\fontsize{8.35}{11.2}\selectfont\color{grcoverink}%
  \noindent\makebox[\linewidth][s]{%
    Xinye~Li\textsuperscript{1}\grcoreicon\hspace{0.04em}\grleadicon\hfill
    Liuzhou~Zhang\textsuperscript{2}\grcoreicon\hfill
    Te~Sun\textsuperscript{3}\grcoreicon\hfill
    Shipeng~Luo\textsuperscript{4}\grcoreicon\hfill
    Lingshuai~Lin\textsuperscript{5}\grcoreicon\hfill
    Yijie~Jin\textsuperscript{3}\grcoreicon\hfill
    Zirui~Lang\textsuperscript{3}\grcoreicon\hfill
    Guian~Fang\textsuperscript{6}\grcoreicon}\\[1.6pt]
  \noindent\makebox[\linewidth][s]{%
    Haoqin~Hong\textsuperscript{7,8}\hfill
    Xuyang~Liu\textsuperscript{9}\hfill
    Yuxuan~Tian\textsuperscript{4}\hfill
    Chaoran~Feng\textsuperscript{10}\hfill
    Yue~Su\textsuperscript{11}\hfill
    Enjun~Du\textsuperscript{11,2}\hfill
    Shihong~Huang\textsuperscript{4}\hfill
    Yuzhe~Chen\textsuperscript{12}}\\[1.6pt]
  \noindent\makebox[\linewidth][s]{%
    Jiarui~Chen\textsuperscript{5}\hfill
    Jiaxin~Fang\textsuperscript{5}\hfill
    Kexu~Cheng\textsuperscript{13}\hfill
    Hanqing~Wang\textsuperscript{2}\hfill
    Xiangnan~Wu\textsuperscript{4}\hfill
    Jingwen~Wu\textsuperscript{7}\hfill
    Haojing~Chen\textsuperscript{14}\hfill
    Ye~Huang\textsuperscript{10}}\\[1.6pt]
  \noindent\makebox[\linewidth][s]{%
    Zhenhao~Zhang\textsuperscript{14}\hfill
    Siyuan~Li\textsuperscript{15}\hfill
    Dengpeng~Wu\textsuperscript{14}\hfill
    Haodong~Chen\textsuperscript{16}\hfill
    Disen~Lan\textsuperscript{5}\hfill
    Yuanlei~Wang\textsuperscript{17}\hfill
    Tinghe~Zhang\textsuperscript{4}\hfill
    Wulin~Xie\textsuperscript{4}}\\[2.6pt]
  \noindent\makebox[\linewidth][c]{%
    Shu~Wu\textsuperscript{4}\hspace{0.06em}\grsenioricon\hspace{1.45em}%
    Yan~Huang\textsuperscript{4}\hspace{0.06em}\grsenioricon\hspace{1.45em}%
    Yanbiao~Ma\textsuperscript{18}\hspace{0.06em}\grsenioricon\hspace{1.45em}%
    Shaofeng~Zhang\textsuperscript{7}\hspace{0.06em}\grsenioricon\hspace{1.45em}%
    Yuchao~Gu\textsuperscript{6}\hspace{0.06em}\grsenioricon}\\[1.6pt]
  \noindent\makebox[\linewidth][c]{%
    Kevin~Qinghong~Lin\textsuperscript{6}\hspace{0.06em}\grsenioricon\hspace{1.45em}%
    Zhijie~Deng\textsuperscript{3}\hspace{0.06em}\grsenioricon\hspace{1.45em}%
    Fangqiang~Ding\textsuperscript{2}\hspace{0.06em}\grsenioricon\hspace{1.45em}%
    Linfeng~Zhang\textsuperscript{3}\hspace{0.06em}\grsenioricon\hspace{1.45em}%
    Wai~Lam\textsuperscript{1}\hspace{0.06em}\grsenioricon}%
  \par\endgroup
}

\renewcommand{\affiliationlist}{%
  \begingroup
  \centering\coverfont\bfseries\fontsize{8.05}{10.8}\selectfont\color{grcoversoft}%
  \newcommand{\affsep}{\hspace{0.44em}{\color{grcovermute!60!white}$\cdot$}\hspace{0.44em}}%
  \textsuperscript{1}\,CUHK\affsep
  \textsuperscript{2}\,HKUST(GZ)\affsep
  \textsuperscript{3}\,SJTU\affsep
  \textsuperscript{4}\,CASIA\affsep
  \textsuperscript{5}\,FDU\affsep
  \textsuperscript{6}\,NUS\affsep
  \textsuperscript{7}\,USTC\affsep
  \textsuperscript{8}\,CityUHK\affsep
  \textsuperscript{9}\,PolyU\\[1.1pt]
  \textsuperscript{10}\,PKU\affsep
  \textsuperscript{11}\,HKU\affsep
  \textsuperscript{12}\,TJU\affsep
  \textsuperscript{13}\,UCAS\affsep
  \textsuperscript{14}\,THU\affsep
  \textsuperscript{15}\,NJU\affsep
  \textsuperscript{16}\,HKUST\affsep
  \textsuperscript{17}\,SYSU\affsep
  \textsuperscript{18}\,RUC%
  \par\endgroup
}

\renewcommand{\contributionlist}{%
  \begingroup
  \centering\coverfont\fontsize{8.15}{9.8}\selectfont\color{grcovermute}%
  \raisebox{-0.20ex}{\grcoreicon}\hspace{0.26em}\textbf{\color{grcoversoft}Core Contributors}\qquad\quad
  \raisebox{-0.20ex}{\grleadicon}\hspace{0.26em}\textbf{\color{grcoversoft}Project Lead}\qquad\quad
  \raisebox{-0.20ex}{\grsenioricon}\hspace{0.26em}\textbf{\color{grcoversoft}Senior Authors}%
  \par\endgroup
}

\newcommand{\grlockup}[2][4.5mm]{%
  \raisebox{-0.5\height}{\includegraphics[height=#1]{figures/logos/lockups/#2.png}}}

\institutionwall{%
  \noindent\makebox[\linewidth][s]{%
    \grlockup[3.75mm]{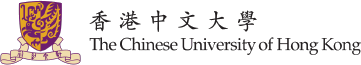}\hfill
    \grlockup[4.55mm]{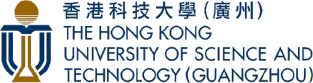}\hfill
    \grlockup[4.45mm]{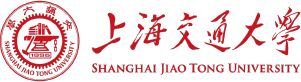}\hfill
    \grlockup[3.40mm]{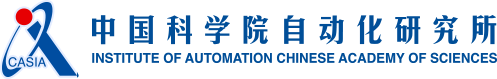}\hfill
    \grlockup[4.45mm]{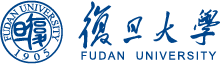}\hfill
    \grlockup[4.45mm]{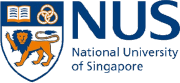}\hfill
    \grlockup[3.55mm]{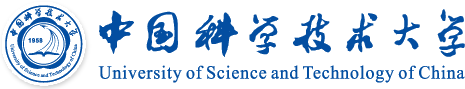}\hfill
    \grlockup[4.25mm]{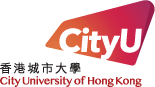}\hfill
    \grlockup[4.25mm]{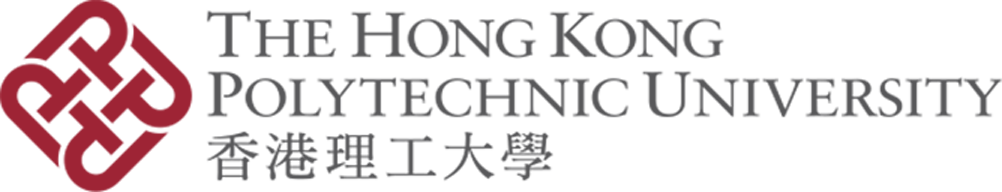}}%
  \\[3.4pt]
  \noindent\makebox[\linewidth][s]{%
    \grlockup[4.50mm]{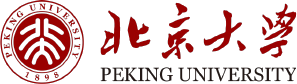}\hfill
    \grlockup[3.85mm]{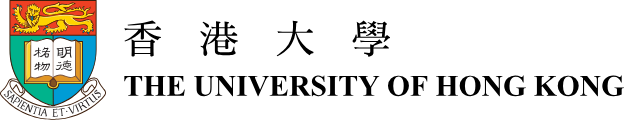}\hfill
    \grlockup[4.50mm]{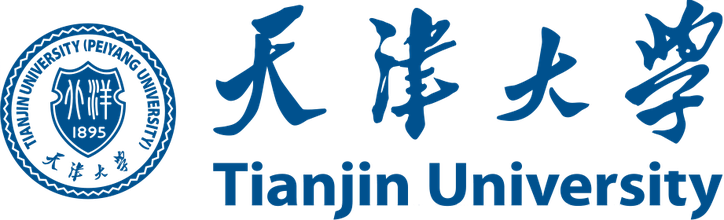}\hfill
    \grlockup[3.75mm]{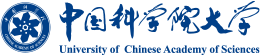}\hfill
    \grlockup[4.50mm]{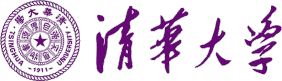}\hfill
    \grlockup[4.25mm]{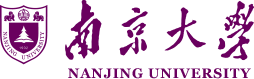}\hfill
    \grlockup[4.40mm]{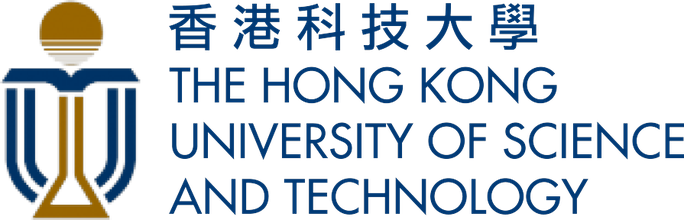}\hfill
    \grlockup[4.50mm]{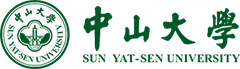}\hfill
    \grlockup[4.10mm]{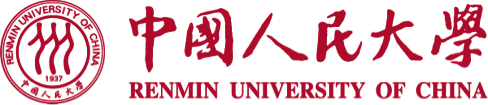}}}

\date{November 2026}
\reporttype{}
\reportlogo[height=11.5mm]{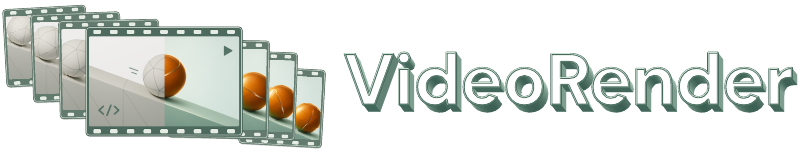}
\resourcelinks{%
  {\coverfont\fontsize{9.4}{13.4}\selectfont
    \begin{tabular}{@{}l@{\hspace{0.65em}}l@{}}
      {\color{grcoveraccent}\faGlobe\hspace{0.42em}\textbf{Survey Hub:}} & \href{https://genrender-hub.github.io}{\texttt{https://genrender-hub.github.io}} \\
      {\color{grcoveraccent}\faGithub\hspace{0.42em}\textbf{GitHub Repo:}} & \href{https://github.com/GenRender-Hub/Awesome-Generative-Renderers}{\texttt{https://github.com/GenRender-Hub/Awesome-Generative-Renderers}} \\
      {\color{grcoveraccent}\faEnvelope[regular]\hspace{0.42em}\textbf{Contact:}} & \href{mailto:xyli@se.cuhk.edu.hk}{\texttt{xyli@se.cuhk.edu.hk}}
    \end{tabular}}}
\abstract{Computer graphics separates building a scene from rendering it into pixels, whereas early text-to-video models folded both tasks into one generator. Recent systems are separating them again: what a video contains and how it unfolds are increasingly specified upstream---through detailed prompts, reference images and clips, or spatial proxies from artists, programs, game engines, and simulators---leaving the video model to preserve what is specified and fill in the remaining visual detail. We call video models used this way \emph{generative renderers}, and argue that video generation is shifting from open-ended content invention toward faithful conditional rendering. We organize external inputs along a \emph{specification ladder}: text prompts (tier~0), subject references (tier~1), combinations of images, clips, audio, and timed text (tier~2), and externally constructed structure (tier~3), supplied as a fixed clip before generation (3a) or streamed from an evolving state (3b). Synthesizing over 340 works and comparing 72 representative systems across tiers~\mbox{1--3}, we examine why this shift is happening now (physics, memory, iteration cost), why completing coarse proxies generatively remains attractive where rasterization requires finished 3D assets, and what separates 2026 systems from 2023 pipelines: persistent programmatic state, native clay references in commercial models, and real-time streaming. We then review \textbf{interfaces}, \textbf{proxy interpretation}, \textbf{training}, \textbf{streaming}, \textbf{adherence evaluation}, and the conditions under which this separation would fold back toward end-to-end generation.
}
\reportteaser{{\centering\includegraphics[width=0.97\linewidth]{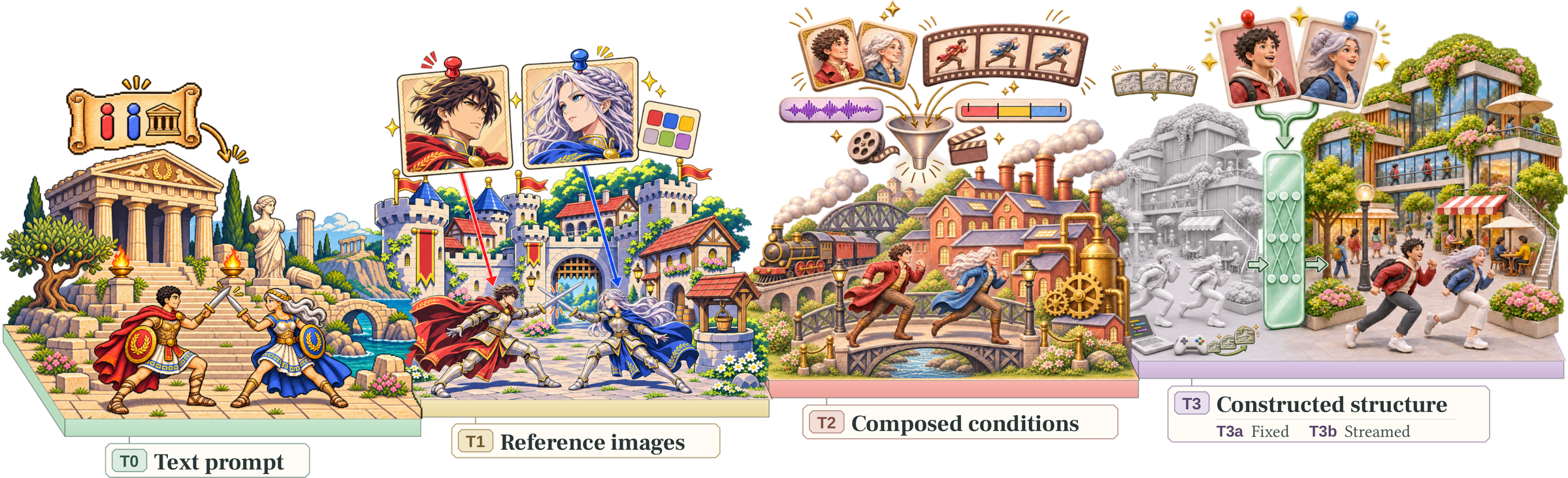}\par}
\captionof{figure}{\textbf{\color{grcoverink}External specification in generative video rendering.}
Text describes content (tier~0), references anchor appearance (tier~1), and composed conditions specify separate content factors (tier~2).
An external system supplies a complete structural proxy before rendering (tier~3a) or streams proxy chunks as its state changes (tier~3b).}
\label{fig:teaser}
}

\begin{document}
\maketitle
\maintextgeometry
\begingroup
\small
\setlength{\parskip}{0pt}
\tableofcontents
\endgroup
\clearpage

\section{Introduction}
\label{sec:introduction}

\label{sec:thesis}

Traditional computer graphics separates scene construction from rendering: an artist, simulator, or game engine determines geometry, motion, and camera framing, and a renderer turns that scene into pixels. Early text-to-video models collapsed both responsibilities into a single network that had to invent the cast, layout, choreography, and timing while synthesizing frames. Recent video systems are pulling the two tasks apart again. Decisions about what appears on screen and how it behaves are moving upstream---first into detailed prompts, then into reference images and clips, and now into explicit spatial proxies produced by artists, programs, game engines, and simulators---leaving the video model to preserve what the specification fixes and synthesize the visual detail left open. We refer to video models used in this role as \emph{generative renderers} and argue that frontier video generation is shifting from open-ended content invention toward faithful conditional rendering. Chapter~\ref{sec:other-path} compares this division of labor with stronger end-to-end generators, and Section~\ref{sec:when-e2e} sets out the observations that would decide against it.

Evidence of this transition appears simultaneously across commercial platforms, research prototypes, and benchmarks. On the product side, ByteDance's Seedance~2.5 accepts untextured clay renders as references to lock in spatial layout, character poses, motion paths, and camera angles while inferring realistic lighting from the scene geometry \citep{bytedance2026seedance25}. In research, DAR frames 4D synthesis as rendering a pretrained video prior from an animated mesh, a camera trajectory, and an appearance reference \citep{chen2026dar}. In our master table (Appendix~\ref{app:master}), 36 of the 54 structure-conditioned renderers appeared between mid-August and late November 2026, 18 of them in October alone, spanning coding-agent and multi-granularity world renderers \citep{chen2026cwm,huang2026pwm,fang2026coder,wang2026cwm2}, real-time and interaction-centric game and dynamic-context renderers \citep{zhang2026matrixgame4,wu2026boxworld,he2026gamewm,wang2026contextrenderer}, renderers with geometry-aligned appearance memory \citep{lin2026memorenderer,shin2026m2r}, shared-proxy multiplayer renderers \citep{li2026cocodeworld}, and representation-general renderers \citep{fang2026solarrenderer}. Benchmarks follow the same shift: PROWBench, WorldDraft, WMEval, and StreamEval test whether video generators execute the entities, physical outcomes, target appearances, and multi-turn changes prescribed by an external program or simulator \citep{huang2026prowbench,hou2026worlddraft,hu2026wmeval,streamevalteam2026streameval}.

Figure~\ref{fig:teaser} illustrates the perspective of this survey. We arrange external inputs along a \emph{specification ladder} spanning text prompts (tier~0), subject reference images (tier~1), multimodal compositions of images, clips, audio, and timed captions (tier~2), and externally constructed structure (tier~3), supplied either as a complete clip before generation (3a) or as a causal stream from an evolving state (3b). Surveys of world models ask how a video model can simulate a world on its own. We focus primarily on tier~3 and ask how the model faithfully, consistently, and interactively renders a scene whose state is decided elsewhere.

\subsection{Text as the earliest external specification}
\label{sec:prompts}

Efforts to move content specification upstream began with text. In image generation, DALL$\cdot$E~3 showed that training on dense synthetic captions markedly improves prompt adherence, and that at inference time a large language model (LLM) can ``upsample'' a brief user query into a detailed scene description before sampling \citep{betker2023dalle3}. Text-to-video pipelines adopted the same strategy to bridge the gap between terse user inputs and verbose training captions: VPO optimizes a prompt rewriter using both text-level and video-level preference feedback \citep{cheng2025vpo}, Prompt-A-Video adapts an LLM rewriter to a specific video generator via reward-guided evolution and preference optimization \citep{ji2024promptavideo}, and VC4VG decomposes video captions into structured factor dimensions whose coverage correlates strongly with reconstruction quality \citep{du2025vc4vg}. A dense caption thus already acts as a written scene specification, and the prompt rewriter serves as an upstream module that settles visual details before the video generator runs.

Even a carefully written prompt, however, offers limited precision and no binding authority over the output. Words can name a character without fixing a face, or call for a camera turn without pinning down its trajectory or exact frame timing, and diffusion models frequently drop or swap attributes when prompts grow complex \citep{betker2023dalle3}. Each of these blind spots motivated richer conditioning modalities: reference photos to anchor character identity and dress, reference clips and audio tracks to convey motion and timing, and 3D or spatial proxies from engines, programs, and simulators to specify geometry frame by frame. Meanwhile, once an LLM sits upstream of the generator, its role extends from rewriting prompts to planning multi-shot scripts, selecting reference assets, and writing executable scene code. Companion surveys examine how such agents plan and orchestrate tools \citep{fan2026harness,huang2026agenticvisual}. We focus on the video model on the receiving end of that interface.

Despite very different production workflows, several major application domains have converged on a similar division of responsibilities (Table~\ref{tab:who-decides}). Whether the upstream source is a studio's casting sheet, an LLM avatar planner, a game engine, or a physics simulator, core decisions about cast, layout, motion, and events are settled before the video generator samples.

\begin{table}[!htb]
\centering\footnotesize
\caption{\textbf{Upstream specification across application domains.} In each workflow, key content factors are settled upstream before sampling, and the video generator synthesizes the remaining visual detail (Chapter~\ref{sec:domains}).}
\label{tab:who-decides}
\setlength{\tabcolsep}{3pt}
\renewcommand{\arraystretch}{1.25}
\begin{tabularx}{\linewidth}{@{}L{32mm}YL{42mm}l@{}}
\toprule
\cmphead{Domain} & \cmphead{Settled upstream} & \cmphead{Conditioning interface} & \cmphead{Tier}\\
\midrule
\cmpmethod{Short-form drama}{shi2026dramachain,chen2026worldnarrative} & Cast appearance, voices, and shot script (studio) & Reference portraits, voice clips, timed text & \grkey{grgold}{T1}\,\grkey{grcoral}{T2}\,\grkey{grplum}{T3a}\,\textit{emerging}\\
\cmpmethod{Digital humans}{jiang2025omnihuman15,ding2025klingavatar} & Dialogue delivery and gesture plan (multimodal LLM planner) & Reference portrait, speech audio, action plan & \grkey{grcoral}{T2}\\
\cmpmethod{Games and coding agents}{chen2026cwm,huang2026pwm,zhang2026matrixgame4} & World state, entity logic, and rules (engine or program) & Frame-aligned spatial proxy per clip or chunk & \grkey{grplum}{T3}\\
\cmpmethod{Physics simulation}{liu2024physgen,li2025wonderplay} & Object trajectories and contact dynamics (simulator) & Simulated motion fields or point trajectories & \grkey{grplum}{T3a}\\
\cmpmethod{Driving and robotics}{lu2026neuralsrender,ren2025cosmosdrivedreams,liu2025robotransfer} & Road layout, agent boxes, and scene geometry (simulator) & G-buffers, HD maps, and 3D bounding boxes & \grkey{grplum}{T3a}\\
\bottomrule
\end{tabularx}
\end{table}

\subsection{Upstream specification and lineage convergence}
\label{sec:ladder-intro}
\label{sec:two-routes}

Section~\ref{sec:ladder} formalizes the specification ladder by coverage, precision, and state authority (Figure~\ref{fig:ladder} and Table~\ref{tab:ladder}). Before that, the courtyard duel below introduces a diagnostic scenario revisited throughout Chapters~\ref{sec:interfaces}--\ref{sec:evaluation}. It shows that moving content decisions upstream \emph{trades} one class of failures (ungrounded generation and attribute drift) for another (over-constrained proxies and visual-memory conflicts), which motivates the interface, training, streaming, and evaluation problems analyzed in the rest of this survey.

\begin{runningexample}[breakable=false]{Two fighters in a courtyard (revisited in Chs.~\ref{sec:interfaces}--\ref{sec:evaluation})}
\textbf{\sffamily\color{grteal}Scenario.} Two fighters---one in red and one in blue---duel in a courtyard. At \texttt{0:04} the red fighter is knocked down and must remain down while the camera circles them. Climbing the ladder shifts more of this scene upstream, trading open-ended drift for stricter conditioning contracts:\par\vspace{1.8mm}
{\footnotesize\setlength{\tabcolsep}{3.2pt}\renewcommand{\arraystretch}{1.28}%
\begin{tabularx}{\linewidth}{@{}lL{42mm}L{37mm}>{\raggedright\arraybackslash\leavevmode\color{grcoral!85!black}}X@{}}
\cmphead{Tier} & \cmphead{Upstream specification} & \cmphead{Synthesized by renderer} & \multicolumn{1}{@{}l@{}}{\cmphead{Characteristic failure traded into}}\\
\midrule
\grkey{grteal}{T0} & \gri{text}\ Text prompt & Faces, choreography, timing, camera & Wrong fighter falls or stands back up\\[1.5pt]
\arrayrulecolor{grrule!55!white}\hline
\grkey{grgold}{T1} & \gri{image}\ One reference portrait per fighter & Choreography, timing, camera, background & Portrait poses and backgrounds copied\\[1.5pt]
\hline
\grkey{grcoral}{T2} & \gri{compose}\ Portraits, fight clip, ``0:04 red falls'', audio & Exact 3D layout, contact timing, routing & Outfits swap; actors from clip leak in\\[1.5pt]
\hline
\grkey{grplum}{T3a} & \gri{proxy}\ Pre-fixed clay clip with skeletons + portraits & Materials, lighting, fine motion detail & Stiff placeholder keyframing copied verbatim\\[1.5pt]
\hline
\grkey{grplum}{T3b} & \gri{stream}\ Live engine state streamed chunk by chunk & Surface continuity via visual memory & Cached memory revives the fallen fighter\\
\arrayrulecolor{black}
\end{tabularx}}\par\vspace{1.8mm}
{\footnotesize\color{grslate!88!black}\textbf{\sffamily\color{grteal}Where this returns:} Fight World Model instantiates this loop for a fighting game, letting an executable engine resolve hits and health while a video model renders motion detail, textures, and effects \citep{li2026fightwm}. Later chapters revisit this knockdown to compare structural interfaces (Ch.~\ref{sec:interfaces}), proxy interpretation (Ch.~\ref{sec:architectures}), training objectives (Ch.~\ref{sec:training}), live intervention latency (Ch.~\ref{sec:streaming}), and adherence evaluation (Ch.~\ref{sec:evaluation}).}
\end{runningexample}

The ladder classifies input specifications and says nothing about historical descent. Structure-conditioned rendering descends from computer-graphics synthesis and video-to-video translation (Section~\ref{sec:lineage}), a lineage separate from reference-to-video (R2V) customization. The two threads meet at tier~3 when structural renderers reuse R2V pathways for appearance---or even for structure itself. Seedance~2.5 exposes clay renders alongside image, video, and audio references in one unified interface \citep{bytedance2026seedance25}, and OmniVBench evaluates factor preservation, disentanglement, and routing across omni-reference tasks that include white-box structural videos \citep{li2026omnivbench}. A growing family of tier-3 renderers feeds white-box, semantic, or multi-granularity proxies directly through the native reference sequence of a pretrained R2V backbone \citep{chen2026cwm,fang2026solarrenderer,lu2026streamrender,liu2026anygamerenderer,cvm2026codevideomodel,li2026cocodeworld,he2026gamewm,wang2026cwm2}.

How far this architectural convergence goes depends on whether one looks at user interfaces or internal mechanisms. On the product and benchmark side, structural proxies and appearance references increasingly share a single multi-reference interface. Across research prototypes, however, implementations remain split: 14 of the 54 tier-3 systems in our master table route structure through the MiniMax-H3 reference sequence---every one released from late August 2026 onward---whereas the other 40 use input or feature fusion (18), parallel control paths such as ControlNet-style branches or adapters (13), other in-context token layouts (4), cross-attention (3), training-free latent inversion (1), or undisclosed pathways (1) (Figure~\ref{fig:evolution}b; Section~\ref{sec:injection-sites}). The recent cluster around reference-sequence conditioning thus reflects both genuine interface unification and the practical appeal of one strong open R2V backbone.

Because tier~3 places the tightest demands on conditional adherence and introduces distinct systems bottlenecks, it anchors our technical chapters (Figure~\ref{fig:roadmap}). Each chapter covers tiers~0--2 briefly, as context and as the source of appearance conditioning, without a standalone review of R2V generation.

\subsection{How we got here}
\label{sec:lineage}

\input{figures/metro}

Figure~\ref{fig:evolution} traces the four research threads that feed into modern generative renderers. Each line is a historical lineage, not a tier: geometry conditioning and appearance customization converge at tier~3, while LLM scene authoring and interactive world models supply upstream scene programs and causal streaming runtimes. The terminal on the right samples tier-3 systems released between August and late November 2026. Its clip-level renderers take structure from code, programmable proxies, 3D scaffolds, engine buffers, or simulators \citep{chen2026cwm,cvm2026codevideomodel,wang2026videocoder,fang2026solarrenderer,liu2026anygamerenderer,li2026cocodeworld,zhang2026gencine,azer2026bodybridge,xu2026proxy2world,huang2026worldweave,lu2026neuralsrender,zeng2026rgbxnext}. Its streamed and stateful renderers are driven by game engines and live structure streams \citep{zhang2026matrixgame4,lu2026streamrender,huang2026edenlive,li2026fightwm,he2026gamewm,wang2026cwm2,wang2026contextrenderer,lin2026memorenderer}, by coding agents and rule harnesses \citep{wu2026wizard,fang2026coder,chan2026statefulharness,huang2026pwm,wu2026boxworld,chi2026agentgarten,liu2026mallea,liao2026streamingcwm}, or by explicit 3D state such as 3DGS maps, meshes, and occupancy grids \citep{yu2026gsexplorer,shin2026m2r,zhang2026playgen2}. Below them, implicit end-to-end world models first released in the same window mark the contrasting route \citep{yin2026evoke,zhang2026echowm,qian2026matrixgame35,huang2026solarwm,chen2026hynomas,deepmind2026genie4}. Even the strongest of these borrows reasoning from outside the generator, as Genie~4 does with Gemini~3.8 Flash (Chapter~\ref{sec:other-path}) \citep{deepmind2026genie4}.

Mapping geometric or semantic buffers into photorealistic imagery has deep roots in computer vision and graphics. Paired image and video translation \citep{isola2017pix2pix,wang2018pix2pixhd,park2019spade,wang2018vid2vid,chan2019everybody,wang2019fewshotvid2vid}, 3D-guided world-consistent video synthesis \citep{mallya2020wcvid2vid}, and neural shading or photorealism enhancement over G-buffers \citep{nalbach2017deepshading,thies2019deferred,richter2021epe} all learned to translate structured intermediate passes into RGB frames. Within this geometry lineage, vid2vid \citep{wang2018vid2vid} established temporally coherent video synthesis from semantic and pose sequences, while Generative Rendering \citep{cai2024generativerendering} brought the paradigm to pretrained diffusion priors by using mesh correspondences to turn animated low-fidelity assets into coherent video. Subsequent video diffusion adapters generalized spatial, 3D-tracking, and intrinsic conditioning across pretrained backbones \citep{zhang2023controlnet,esser2023gen1,wang2023videocomposer,gu2025das,liang2025diffusionrenderer,jiang2025vace,nvidia2025cosmostransfer1,huang2025x2video,zheng2026versecrafter}. Renderers trained on AAA game buffers followed, and NVIDIA's DLSS~5 brought a real-time neural rendering model to commercial game graphics, shipping with NBA~2K27 in September 2026 \citep{huang2026gwr,nvidia2026dlss5,nvidia2026dlss5nba2k27}. Late in 2025 the lineage forked toward streaming: FrameDiffuser conditions each new frame on engine G-buffers and the previous output \citep{beisswenger2025framediffuser}, and real-time renderers driven by physics and game engines followed \citep{liu2026realwonder,lin2026alayaflash}. What sets the 2026 wave apart is scale and system role: multi-billion-parameter video priors, interfaces flexible enough to accept coarse proxies from diverse engines, SLAM-updated 3DGS worlds, shared two-player 3D worlds, or coding agents \citep{huang2026worldweave,yu2026gsexplorer,li2026cocodeworld,fang2026solarrenderer}, explicit subordination of visual memory to external state, and few-step causal streaming at interactive frame rates.

The appearance lineage developed independently around subject customization. Building on subject-driven image personalization and lightweight image-prompt adapters \citep{ruiz2023dreambooth,ye2023ipadapter}, early tier-1 video models conditioned text-to-video generators on one or a few reference photos to preserve character or object identity \citep{jiang2024videobooth,wu2025customcrafter,yuan2024consisid,li2024personalvideo,wei2024dreamvideo2}, arriving alongside commercial features such as Vidu's character-to-video launch in July 2024 \citep{scmp2024vidu} and recently extending to training-free causal streaming anchors \citep{ok2026customforcing}. Multi-concept binding \citep{liang2025movieweaver} and cross-context subject-to-video datasets and benchmarks followed \citep{yuan2025opens2v,chen2025phantomdata}, enabling tier-2 frameworks that compose multiple visual references and text instructions in one pass, often coordinated by a multimodal large language model (MLLM) \citep{liu2025phantom,fei2025skyreelsa2,hu2025hunyuancustom,jiang2025omnihuman15,deng2025magref,deng2025cinema,li2026bindweave,zhang2025kaleido,klingteam2025klingomni}, while audio-driven models added speech as a reference stream \citep{gao2025wans2v}. From late 2025 these capabilities became native to foundation models and products: Veo~3.1 accepted up to three reference images (October 2025), Kling~3.0 Omni and Seedance~2.0 extended references to subject elements and video clips in February 2026, and by late July 2026 MiniMax-H3 placed text, reference videos, and audio in one attention sequence while Seedance~2.5 accepted up to 30 images and 10 video and audio clips each, including clay renders \citep{google2026veoreference,kling2026omni,byteplus2026seedance20,minimax2026h3,bytedance2026seedance25}.

Two further threads complete the picture. Along the text-and-code line, language models moved early from writing prompts to generating spatial layouts and scene scripts: in 2023, LLM-grounded Video Diffusion and VideoDirectorGPT produced bounding-box trajectories for layout-conditioned synthesis \citep{lian2023lvd,lin2023videodirectorgpt}, and GPT4Motion used GPT-4 to author Blender physics scripts whose simulated passes guided Stable Diffusion \citep{lv2023gpt4motion}, followed in 2024--2026 by agentic Blender and physics-code pipelines \citep{he2024kubrick,yang2024scenecraft,qian2024scenecopilot,bai2025moregen,wang2026chronoagentic}. Recent 2026 coding-agent systems go further in two ways. Some use generated Blender or Three.js code as editable full-scene previsualizations, now also trained with multi-turn reinforcement learning and benchmarked systematically \citep{li2026videococo,cvm2026codevideomodel,wang2026videocoder,chen2026vibeprevis}, and related code-centric paradigms and benchmarks render educational, scientific, and symbolic SVG visuals directly from executable code \citep{chen2025code2video,zhu2025paper2video,lin2025vcode,chen2026code2videocompass,diao2026vibevideobench}. Others maintain and update an executable world state across successive turns \citep{chen2026cwm,fang2026coder,wang2026storyengine,liu2026mallea,chan2026statefulharness,wang2026cwm2}. Agents are also getting asset tools of their own: MeshAxiom generates low-poly meshes at a requested face count that an agent can inspect, repair, and assemble in scene programs \citep{yu2026meshaxiom}. Meanwhile, action-conditioned video world models \citep{kim2020gamegan,bruce2024genie,valevski2025gamengen,decart2024oasis,deepmind2025genie3,li2025gamecraft,he2025matrixgame2,sun2025worldplay,robbyant2026lingbot,wang2026matrixgame3,alibaba2026happyoyster,zhu2026sanawm,huang2026solarwm,nvidia2026cosmos3,gao2026lingbot2} developed the causal autoregressive training, adversarial post-training, and few-step distillation recipes \citep{yin2025causvid,huang2025selfforcing,lin2025aapt,yang2025longlive,zhu2026causalforcing,zheng2026causalrcm,gu2026anyflow,li2026forgewm,zhao2026maskforcing} that now power tier-3b streaming renderers \citep{lin2026alayaflash,zhang2026matrixgame4,he2026gamewm,wang2026cwm2}, even though their underlying premise---holding world state implicitly inside the generator---represents the competing paradigm examined in Chapter~\ref{sec:other-path}.

\subsection{Why now, why a generative renderer, and what is new}
\label{sec:why-now}

Three practical limitations of standalone video generators drive the current push toward external specifications (Table~\ref{tab:why-now}; Chapter~\ref{sec:domains}): brittle physical interactions, weak object persistence over long horizons, and the compute and labor cost of regenerating clips until a random sample works. Counterfactual and geometric probes reinforce how deep these gaps remain: standalone world models miss millimeter-scale physical boundaries \citep{luo2026fliptest}, plan-conditioned driving generators reproduce at most roughly a third of true scene response \citep{feng2026drivingcamera}, and 14 of 15 open interactive world models deform static scenes and stall or drift on composed routes, with only an explicit-3D-cache model preserving rigidity \citep{wang2026strideworld}. Offloading scene logic addresses all three bottlenecks directly. Simulators and programs enforce consistent mechanics, explicit state keeps off-screen entities alive, and re-rendering a trajectory revised in the specification replaces trial and error over random seeds.

\begin{table}[!htb]
\centering\footnotesize
\caption{\textbf{Why now, why generative rendering endures, and what is new.} Current model bottlenecks explain the timing of the shift, asset-light generative completion explains its staying power relative to classical rasterization, and stateful real-time execution separates 2026 systems from 2023 control workflows.}
\label{tab:why-now}
\setlength{\tabcolsep}{3pt}
\renewcommand{\arraystretch}{1.22}
\begin{tabularx}{\linewidth}{@{}L{34mm}YL{13mm}@{}}
\toprule
\cmphead{Factor / advance} & \cmphead{Mechanism and representative evidence} & \cmphead{Section}\\
\midrule
\cmpgroup{3}{Why now: bottlenecks of standalone video generators}
Physical consistency & Generating an editable Blender scene before video restyling raises PhyGenBench from 0.475 to 0.558 \citep{li2026videococo} & Ch.~\ref{sec:domains}\\
Long-horizon memory & Proxy-conditioned models beat camera-only world models on entity placement in 38/40 PROWBench scenes, though long rollouts remain challenging \citep{huang2026prowbench} & Ch.~\ref{sec:domains},~\ref{sec:streaming}\\
Iteration cost & Revising an explicit trajectory or layout and re-rendering replaces repeated random resampling & Ch.~\ref{sec:domains}\\
\cmpgroup{3}{Why it endures alongside classical rasterization}
Coarse proxies + prior completion & Untextured boxes or simulated strands bypass full asset modeling, rigging, and lighting while priors synthesize cloth, hair, and illumination \citep{lin2025controlhair} & Sec.~\ref{sec:paradigm-open}\\
\cmpgroup{3}{What distinguishes 2026 renderers from 2023 pipelines}
Persistent scene state & Programs and game engines maintain and update world state across successive renderer calls \citep{chen2026cwm,liu2026mallea,zhang2026matrixgame4} & Ch.~\ref{sec:interfaces},~\ref{sec:streaming}\\
Native clay references & Frontier commercial video models accept untextured clay renders directly in their reference interface \citep{bytedance2026seedance25} & Ch.~\ref{sec:interfaces}\\
Causal real-time streaming & Distilled renderers consume live state chunks at interactive frame rates \citep{zhang2026matrixgame4} & Ch.~\ref{sec:streaming}\\
\bottomrule
\end{tabularx}
\end{table}

Because base models will continue to improve on physics and memory, these bottlenecks explain why external specifications are spreading now better than why they should endure. From a computer graphics perspective, the question is why an explicitly specified 3D scene---or a Blender script written by a coding agent---is not simply rasterized or path-traced. The key advantage is that a generative renderer operates on coarse, inexpensive proxies, whereas rasterization needs finished production assets. Benchmarks of agentic 3D reconstruction show that forcing coding agents to author detailed meshes instead of primitive proxies degrades camera and dynamic accuracy \citep{wang2026cinerecon,chen2026vibeprevis}. With a generative renderer downstream, an untextured block-out or capsule can stand in for a character, bypassing detailed sculpting, UV texturing, rigging, secondary cloth or hair setup, and manual lighting, while the video prior synthesizes realistic surfaces, secondary motion, and illumination around an editable layout. ControlHair illustrates this split on physical materials, combining simulated hair motion with diffused strand appearance \citep{lin2025controlhair}. Even in interactive games---where polished 3D environments can be amortized across long play sessions (Section~\ref{sec:paradigm-open})---GameWM keeps rules, hit timing, and coarse capsule kinematics in the engine and lets the video model turn one shared game mechanic into diverse character-specific interactions from a 2D character sheet and skill text, so no character needs rigging, hand animation, or pre-animated frames \citep{he2026gamewm}.

Basic proxy-to-video pipelines are not new. By 2023, community workflows were already driving AnimateDiff with per-frame ControlNet depth or edge maps exported from 3D scenes \citep{guo2023animatediff,zhang2023controlnet,kosinkadink2023animatediffevolved,kosinkadink2023advancedcontrolnet}, LLMs were scripting box layouts and Blender physics \citep{lian2023lvd,lv2023gpt4motion}, and VACE later unified spatial control videos and reference images within a single model \citep{jiang2025vace}. What distinguishes 2026 systems (bottom of Table~\ref{tab:why-now}) is the transition from one-off static control passes to stateful, native, and interactive rendering: upstream programs and engines persist and update scene state across renderer calls, frontier commercial models support clay renders natively as reference inputs, and distilled causal renderers stream frames in real time.

\subsection{Relation to existing surveys}
\label{sec:related-surveys}

Among recent reviews, \emph{Video Generation Meets Agent Harness} \citep{fan2026harness} comes closest to our topic: its Section~4.3 (``Explicit World State and Generative Rendering'') already outlines the system-level case for external state, including proxy-detail trade-offs, engine-specific training, frame rate versus responsiveness, and paired-data alignment. Building on this system-level observation, we complement adjacent agentic reviews from the rendering side of the interface. Fan et al.~\citep{fan2026harness} examine the surrounding agent runtime and recursive self-improvement loop, and Huang et al.~\citep{huang2026agenticvisual} classify upstream controller autonomy from passive conditioning to experience-adaptive control. We study what happens inside the video model once an external specification arrives: which content factors it constrains, with what precision and state authority, and how the renderer is architected, trained, distilled, streamed, and evaluated to honor that contract. Neighboring surveys map the broader landscape around this interface. Wu et al.~\citep{wu2026videoworldsurvey} organize video foundation models across the full cycle of reading, writing, sharing, and interacting with an underlying world. The visual-world-simulation roadmap advocates implicit end-to-end world models with internal rendering \citep{yue2025roadmap}, embodied world-action surveys separate visual world forecasting from action policies \citep{shen2026wamsurvey}, and earlier graphics reports on neural rendering surveyed learned shading modules prior to foundation video models \citep{tewari2020neuralrendering,tewari2022advances}. Table~\ref{tab:surveys} summarizes how these and related surveys complement our focus. Individual method papers have likewise begun framing pretrained video models as renderers \citep{chen2026dar,hou2026worlddraft}, and we develop that framing into a unified taxonomy and engineering synthesis.

\begin{table}[!htb]
\centering\footnotesize
\caption{\textbf{Positioning relative to neighboring surveys and roadmaps.} Marks give each survey's primary scope: \grmark\ primary focus, \gropt\ partial or brief coverage, \grcross\ outside primary focus.}
\label{tab:surveys}
\setlength{\tabcolsep}{2.6pt}
\renewcommand{\arraystretch}{1.06}
\begin{tabularx}{\linewidth}{@{}YL{32mm}cccccc@{}}
\toprule
\cmphead{Survey / roadmap} & \cmphead{Primary lens} &
\makecell{\cmphead{Ext.}\\[-1pt]\cmphead{state}} &
\makecell{\cmphead{Video}\\[-1pt]\cmphead{priors}} &
\makecell{\cmphead{Cond.}\\[-1pt]\cmphead{arch.}} &
\makecell{\cmphead{Select.}\\[-1pt]\cmphead{reading}} &
\makecell{\cmphead{Causal}\\[-1pt]\cmphead{stream.}} &
\makecell{\cmphead{Adher.}\\[-1pt]\cmphead{eval.}} \\
\midrule
\cmpgroup{8}{Agentic \& harness views}
Agent Harness \citep{fan2026harness} & Agent runtime & \grmark & \grmark & \gropt & \gropt & \gropt & \gropt \\
Agentic Visual Gen.\ \citep{huang2026agenticvisual} & Controller autonomy & \gropt & \grmark & \gropt & \grcross & \grcross & \gropt \\
Agentic World Modeling \citep{chu2026agenticworld,yang2026quovadis} & Agent world proxies & \gropt & \gropt & \grcross & \grcross & \grcross & \gropt \\
\cmpgroup{8}{Video world-model views}
Visual World Roadmap \citep{yue2025roadmap,zhu2024issora} & Implicit video WMs & \grcross & \grmark & \grcross & \grcross & \gropt & \gropt \\
Video World Centrism \citep{wu2026videoworldsurvey} & World--video cycle & \gropt & \grmark & \gropt & \grcross & \gropt & \gropt \\
Interactive \& Action WMs \citep{liu2026interactivewmsurvey,yu2025igvsurvey,shen2026wamsurvey} & Action / embodied & \grcross & \grmark & \gropt & \grcross & \grmark & \gropt \\
From Pixels to States \citep{li2026pixelstostates,wang2026gen2sim} & Explicit game state & \grmark & \gropt & \grcross & \grcross & \gropt & \gropt \\
Mechanistic Video WMs \citep{wang2026mechanistic} & Internal state probing & \grcross & \grmark & \grcross & \gropt & \grcross & \gropt \\
\cmpgroup{8}{Control, backbones \& graphics / 3D}
Controllable Video Gen.\ \citep{ma2025controllablesurvey} & Control modalities & \gropt & \grmark & \grmark & \gropt & \grcross & \gropt \\
Video Foundations \& Post-Tr.\ \citep{hu2026videofoundations,li2026posttrainsurvey} & Backbones \& RL & \grcross & \grmark & \gropt & \grcross & \grmark & \grcross \\
Neural Rendering STARs \citep{tewari2020neuralrendering,tewari2022advances} & Graphics shading & \grmark & \grcross & \grmark & \grcross & \gropt & \grcross \\
3D \& 4D World Modeling \citep{kong2025survey4d} & Native 3D/4D worlds & \grmark & \gropt & \grcross & \grcross & \grcross & \gropt \\
\midrule
\rowcolor{grteal!10!white}\textbf{This survey} & \textbf{Generative rendering} & \grmark & \grmark & \grmark & \grmark & \grmark & \grmark \\
\bottomrule
\end{tabularx}
\end{table}

\subsection{Contributions}
\label{sec:contributions}

\begin{itemize}[itemsep=1pt,topsep=2pt]
  \item A factor-level \textbf{specification ladder} for conditional video generation ordered by coverage, precision, and state authority, defining tier~3 by upstream scene construction, splitting clip-level (3a) from causally streamed (3b) regimes, and distinguishing the graphics-derived geometry lineage from R2V customization (Chapter~\ref{sec:framework}, Figure~\ref{fig:ladder}).
  \item An analysis of \textbf{why external specification is gaining ground now} (physical consistency, long-horizon memory, iteration cost), \textbf{why generative completion of coarse proxies remains useful alongside classical rasterization}, and what differentiates 2026 stateful and real-time renderers from 2023 control workflows (Section~\ref{sec:why-now}, Chapter~\ref{sec:domains}).
  \item A \textbf{renderer-centered review} focused on tier~3---covering source-to-injection interfaces and map-versus-clay trade-offs, selective reading of rough proxies, control-preserving training and distillation, streaming memory and latency at tier~3b, and adherence evaluation (Chapters~\ref{sec:interfaces}--\ref{sec:evaluation})---backed by a verified bibliography and a system master table (Appendix~\ref{app:master}).
  \item A direct comparison with \textbf{implicit end-to-end video world models} (Chapter~\ref{sec:other-path}), together with concrete empirical criteria under which external specifications would become unnecessary (Section~\ref{sec:when-e2e}).
\end{itemize}

\subsection{Organization}
\label{sec:organization}

\begin{figure}[H]
\centering
\includegraphics[width=\linewidth]{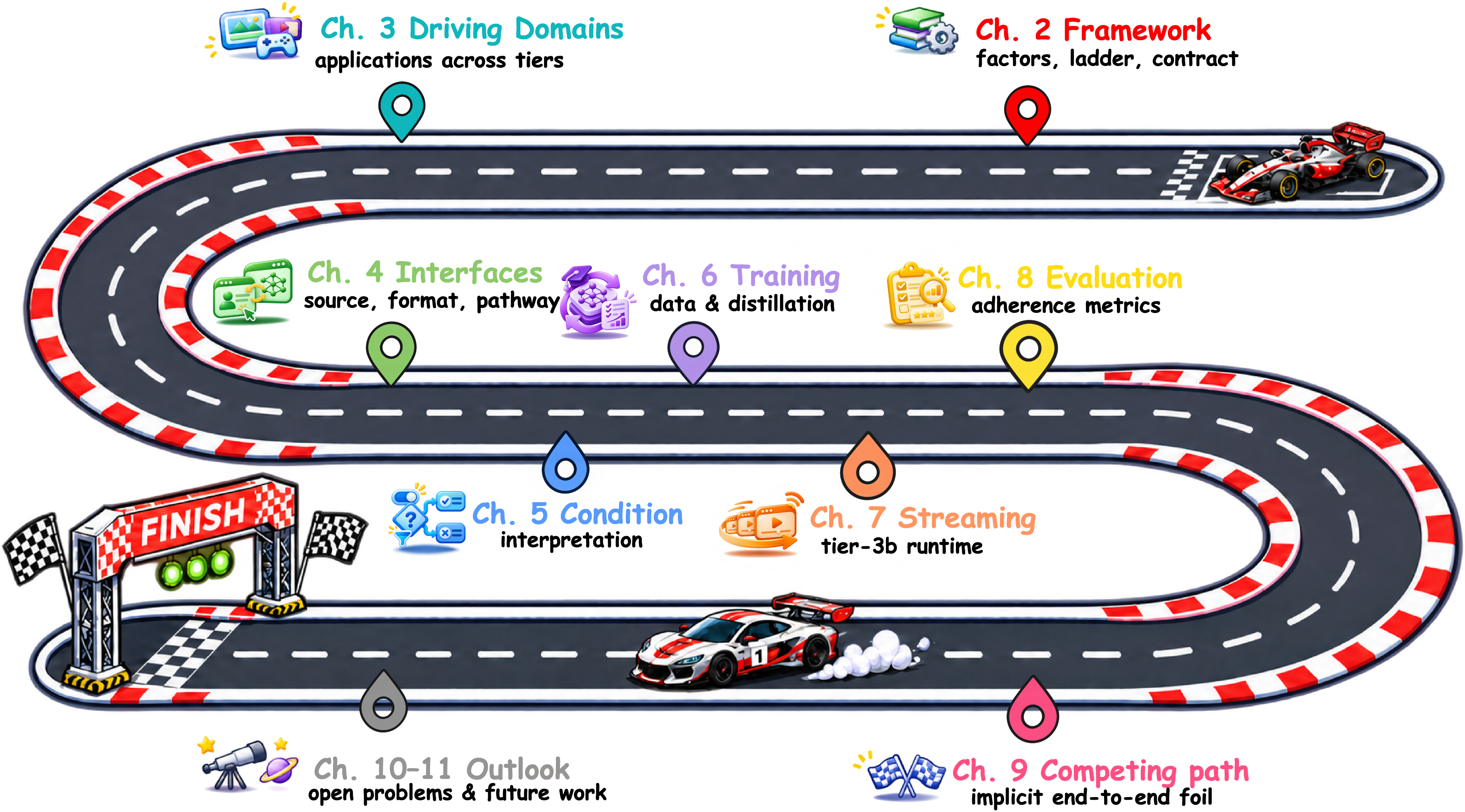}
\caption{\textbf{Roadmap of the survey.} The track starts from the framework (Chapter~\ref{sec:framework}) and the domains that drive it (Chapter~\ref{sec:domains}), follows a tier-3 specification through the renderer (Chapters~\ref{sec:interfaces}--\ref{sec:evaluation}), and passes the competing end-to-end path (Chapter~\ref{sec:other-path}) before the open problems and outlook (Chapters~\ref{sec:challenges}--\ref{sec:conclusion}).}
\label{fig:roadmap}
\end{figure}

Figure~\ref{fig:roadmap} outlines the structure of the paper, following an external specification from its upstream construction through the renderer pipeline to adherence evaluation and open challenges. Every result we quote is as reported in the cited work, and none was re-measured, so numbers obtained on different hardware, data, or benchmarks are not directly comparable. The experiments and checks proposed in Chapters~\ref{sec:training}, \ref{sec:evaluation}, and~\ref{sec:challenges} were not run for this survey.

\section{Definition and Framework}
\label{sec:framework}
\label{sec:background}

\subsection{An operational, per-factor definition}
\label{sec:per-factor}
\label{sec:formulation}

Generating a video entails decisions across several distinct content factors (Table~\ref{tab:factors}). To avoid an all-or-nothing label, we define ``generative renderer'' factor by factor: a video model acts as a \emph{renderer for a given factor} whenever that factor is specified explicitly outside the generator prior to sampling. For example, a character portrait fixes identity and wardrobe, a voice sample fixes vocal timbre, a physics rollout fixes object trajectories, a timestamped caption fixes event timing, and an untextured white-box pass fixes layout, coarse geometry, and camera framing. The subset of factors settled upstream then determines how far a system acts as a renderer. We group these eight factors into an \emph{appearance specification} (who appears, how they look and sound, and how the shot is lit and graded) and a \emph{spatiotemporal specification} (scene geometry, motion, camera movement, and event timing).

\begin{table}[!htb]
\centering\footnotesize
\caption{\textbf{Content factors of a video specification.} Factor icons follow the tier palette across all tables: gold for appearance, plum for spatiotemporal structure, teal for text, and coral for multimodal compositions.}
\label{tab:factors}
\setlength{\tabcolsep}{3pt}
\renewcommand{\arraystretch}{1.2}
\begin{tabularx}{\linewidth}{@{}L{34mm}L{50mm}Y@{}}
\toprule
\cmphead{Factor} & \cmphead{What it specifies} & \cmphead{Typical upstream input}\\
\midrule
\cmpgroup{3}{Appearance specification}
\gri{identity}\ Identity & Which specific characters or objects appear & Subject reference portrait\\
\gri{look}\ Appearance & Wardrobe, surface materials, and scene look & Reference images; G-buffer albedos\\
\gri{sound}\ Speech and sound & Dialogue, vocal timbre, and sound effects & Voice sample or synchronized audio track\\
\gri{style}\ Style and lighting & Illumination, color grade, and visual style & Style frame; environment map\\
\cmpgroup{3}{Spatiotemporal specification}
\gri{geometry}\ Layout and geometry & 3D placement, shape, and occlusion & White-box render; 3D boxes; depth / normals\\
\gri{motion}\ Motion & Articulated pose and object trajectories & Skeleton sequence; physics rollout\\
\gri{camera}\ Camera & Viewpoint trajectory and framing & Camera extrinsics / intrinsics; clay render\\
\gri{events}\ Events and timing & Discrete state transitions and shot timing & Timestamped script or state update\\
\bottomrule
\end{tabularx}
\end{table}

Defining rendering per factor avoids artificial boundary disputes. A subject-driven generator conditioned on a single portrait still invents motion, camera work, and background, so calling the entire model a renderer would stretch the term. At the factor level, it renders subject appearance and generates the dynamics. The same lens maps onto the ladder of Section~\ref{sec:ladder}. Text prompts describe factors loosely, and R2V pipelines anchor identity, look, and occasionally voice or motion patterns. Structural proxies fix layout, geometry, motion, and camera, and full G-buffers also specify surface materials.

\subsection{Where the model ends}
\label{sec:boundary}

Modern pipelines increasingly package upstream planning and video synthesis inside a single product: OmniHuman-1.5 uses a multimodal large language model (MLLM) to plan gestures before synthesis \citep{jiang2025omnihuman15}, and Kling-Avatar first generates an intermediate multimodal ``blueprint'' \citep{ding2025klingavatar}. Classifying such systems requires a clear rule for where external specification ends and internal generation begins.

We draw this boundary by \emph{inspectability prior to sampling}: a component counts as external specification whenever it settles a content factor in an explicit, inspectable intermediate representation---such as rewritten text, reference assets, spatial layouts, trajectories, or executable program state---before the video generator samples frames. Packaging and training regime do not move this boundary. A planner remains upstream even if it ships inside the same commercial product or is trained jointly with the denoiser, whereas uninspectable latent planning tokens that evolve only inside the diffusion transformer remain internal to the generator \citep{wang2026mechanistic}. Under this rule, MLLM directors that emit readable shot scripts or spatial blueprints \citep{jiang2025omnihuman15,ding2025klingavatar} and coding agents that output Blender or Three.js drafts \citep{li2026videococo,cvm2026codevideomodel} act as upstream specifiers, and the downstream video model is the renderer that executes them.

\subsection{The specification ladder}
\label{sec:ladder}

External specifications vary along three dimensions. \emph{Coverage} asks which of the eight content factors from Section~\ref{sec:per-factor}---four appearance factors ($A$: identity, appearance, voice, style) and four spatiotemporal structure factors ($S$: layout, motion, camera, events)---an input addresses. \emph{Precision} asks how tightly each factor is constrained: left \emph{open} to the generator, \emph{described} in words, \emph{exemplified} by a reference asset that the output should resemble without pixel-level alignment, or \emph{aligned} frame by frame with the output video, as in a clay render or skeleton sequence. \emph{Authority} asks which component serves as the source of truth over time. Prompts and reference bundles act as soft guidance that a generator interprets and may override, whereas at tier~3 an external engine, program, or simulator maintains the authoritative state of what exists and happens, either for a single clip or across an interactive session (Section~\ref{sec:truth-memory}).

\begin{figure}[!htb]
\centering
\includegraphics[width=\linewidth]{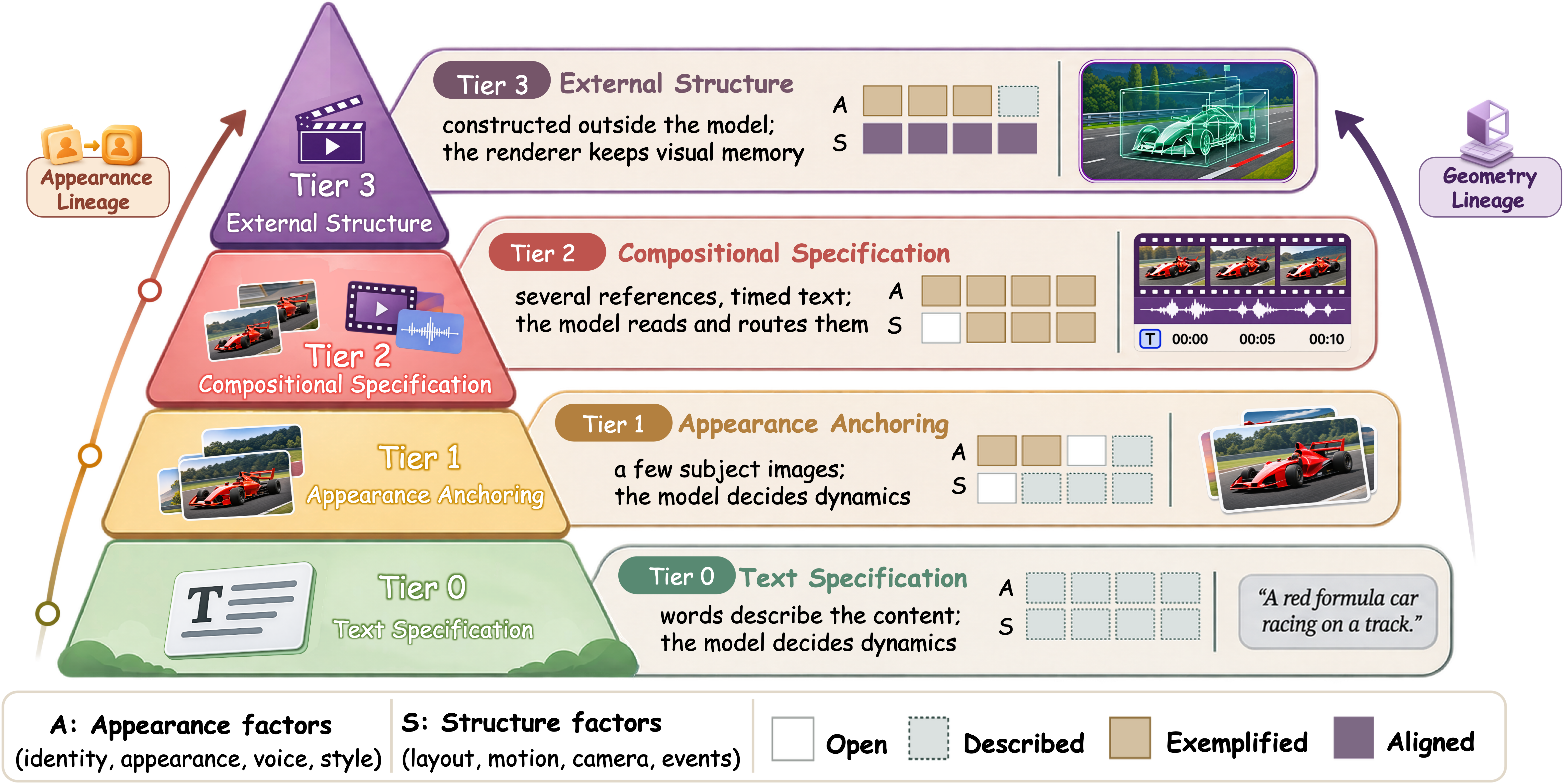}
\caption{\textbf{The specification ladder.} Inputs step up from text prompts (tier~0) and subject images (tier~1) to multimodal compositions (tier~2) and externally constructed structure (tier~3). The $2\times 4$ cells give factor precision for appearance ($A$) and structure ($S$). Flanking arrows trace the appearance lineage through tiers~0--2 into tier~3 and the geometry lineage directly from computer graphics into tier~3. Table~\ref{tab:ladder} gives the rules and the 3a/3b split.}
\label{fig:ladder}
\end{figure}

Figure~\ref{fig:ladder} shows how factor coverage and constraint precision step up across the four tiers, together with the two historical lineages that feed into them. At tier~0 (\emph{text specification}), words loosely describe both appearance and dynamics and leave concrete execution to the generator. At tier~1 (\emph{appearance anchoring}), subject reference images exemplify identity and visual appearance, while layout and dynamics stay largely open or text-described. At tier~2 (\emph{compositional specification}), bundles of images, video clips, audio tracks, and timed text exemplify appearance factors and guide motion, camera, or event timing, leaving the video model to read, disentangle, and route each condition into a coherent shot. At tier~3 (\emph{external structure}), frame-aligned structure constructed outside the model fixes all four spatiotemporal factors while appearance references supply visual look, and the renderer preserves surface consistency through visual memory when chunks stream over time. The flanking arrows in Figure~\ref{fig:ladder} show that the \emph{appearance lineage} climbs through tiers~0--2 into tier~3's appearance slot, whereas the \emph{geometry lineage} enters tier~3 directly from computer graphics and bypasses tiers~1--2.

\begin{table}[!htb]
\centering\footnotesize
\caption{\textbf{Tier classification rules along the specification ladder.} Each tier is defined by condition provenance, constraint precision, specification timing, and state authority. The pre-fixed (tier~3a) versus streamed (tier~3b) split is orthogonal to inference speed (Section~\ref{sec:ladder}). Table~\ref{tab:master} catalogs representative systems across tiers~1--3b.}
\label{tab:ladder}
\setlength{\tabcolsep}{3pt}
\renewcommand{\arraystretch}{1.35}
\begin{tabularx}{\linewidth}{@{}L{10mm}Y L{26mm}L{27mm}L{33mm}@{}}
\toprule
& \multicolumn{2}{c}{\cmphead{What is specified?}} & \multicolumn{2}{c}{\cmphead{When, and by whom?}}\\
\cmidrule(lr){2-3}\cmidrule(l){4-5}
\cmphead{Tier} & \cmphead{Condition} & \cmphead{Precision} & \cmphead{Timing} & \cmphead{Authority}\\
\midrule
\rowcolor{grgold!9!white}\multicolumn{5}{@{}l}{\strut\sffamily\bfseries\color{grgold}Described or referenced content}\\
\grkey{grteal}{T0} & \gri{text}\ Text prompt & Described & Input-dependent & Generator interprets \\[3pt]
\grkey{grgold}{T1} & \gri{image}\ Subject images + text & Exemplified & Input-dependent & Generator interprets \\[3pt]
\grkey{grcoral}{T2} & \gri{compose}\ Composed references;\newline\hspace*{5.3mm}recorded controls & Exemplified / aligned$^{a}$ & Input-dependent & Generator interprets supplied references \\[3pt]
\cmpgroup{5}{Externally constructed structure}
\grkey{grplum}{T3a} & \gri{proxy}\ Constructed structure & Aligned & \gri{fixed}\ \textbf{Pre-fixed}\newline before sampling & External clip specification \\[3pt]
\grkey{grplum}{T3b} & \gri{proxy}\ Constructed structure & Aligned & \gri{stream}\ \textbf{Streamed}\newline during generation & External evolving state \\
\bottomrule
\end{tabularx}
\par\vspace{1mm}
{\raggedright\scriptsize $^{a}$Pose or depth extracted from recordings can be frame-aligned and still belongs to tier~2. Timing does not define tiers~0--2, and the fixed/streamed distinction applies to constructed structure at tier~3. Tiers classify specifications, not output quality.\par}
\end{table}

Table~\ref{tab:ladder} turns these dimensions into concrete classification rules and settles the main boundary cases. Entry into tier~3 is governed by \emph{provenance}: frame-aligned structure must be constructed upstream---by an artist, program, game engine, or simulator---so that the underlying scene can be edited and re-rendered. Pose sequences or depth maps extracted from existing footage can look identical as tensors and be frame-aligned, yet they replay motion from a fixed recording with no editable external world behind it, so they remain at tier~2 (extending the canonical compositional bundle shown in Figure~\ref{fig:ladder}).

Within tier~3, \emph{specification timing and causality} separate two operating modes. At tier~3a (\emph{pre-fixed clip}), the structural inputs $S_{1:T}$ for all $T$ steps of the clip are finalized before sampling begins and cannot change mid-rollout. This mode covers clay previsualizations, commercial clay-reference modes, and pre-fixed programmatic clips such as VideoCoCo and Code World Model (CWM) \citep{li2026videococo,chen2026cwm}. At tier~3b (\emph{causal evolving state}), structural chunks arrive online from a persistent upstream state that user or agent actions can modify during generation, as in Matrix-Game~4.0 and Wizard \citep{zhang2026matrixgame4,wu2026wizard}. The renderer then has no access to the structural chunks $S\chunk{>k}$ that follow the current chunk~$k$ (formalized in Section~\ref{sec:obligations}) and faces strict visual-memory, intervention, and latency constraints. The 3a/3b split is orthogonal to wall-clock frame rate: distilling a pre-fixed clip renderer to run faster than real time leaves it at tier~3a (no causal loop with an evolving state), whereas a causally streamed or multi-turn stateful renderer that runs well below real time (e.g., FrameDiffuser or Streaming CWM) still operates at tier~3b. Chapters~\ref{sec:interfaces}--\ref{sec:training} address challenges shared across tier~3, and Chapter~\ref{sec:streaming} examines the interactive runtime of tier~3b.

\begin{insight}[breakable=false]{Clarifying the boundaries of the ladder}
\begin{enumerate}[leftmargin=*,itemsep=2pt,topsep=1pt]
  \item \textbf{Coverage or alignment alone does not imply tier~3.} A multimodal bundle of images, clips, audio, and timed captions can touch every factor, and depth or pose estimated from real video is frame-aligned. Tier~3 also requires the structure to be editable and constructed upstream.
  \item \textbf{Tiers classify specifications, not historical stages.} Structural rendering grew out of computer graphics and video translation (Section~\ref{sec:lineage}), and tier-3 systems now adopt the R2V pathways of tiers~1--2 to supply appearance.
  \item \textbf{Systems are placed by their received inputs, not by application domain.} An avatar driven only by a portrait and speech audio sits at tier~2, whereas one driven by explicit 3D facial or body parameters from an engine sits at tier~3. Likewise, Cosmos-Transfer sits at tier~3a when conditioned on simulator depth and at tier~2 with depth estimated from captured video.
  \item \textbf{Higher tiers are not inherently better.} Climbing the ladder trades ease of prompting for explicit scene authoring. Projects that need consistent characters without persistent 3D state are often best served at tiers~1--2. Tier~3 pays off when spatial relationships, physical outcomes, or interactive state must persist, be edited, or be verified.
\end{enumerate}
\end{insight}

Workflows move to richer specifications when simpler inputs break down (Table~\ref{tab:ladder}): text prompts drop attributes and leave geometry open, single portraits are copied together with their pose and background, and multi-reference bundles tangle attributes or leak unwanted actors from motion clips. Tier~3 resolves these ambiguities but introduces failure modes of its own, which Chapters~\ref{sec:interfaces}--\ref{sec:streaming} examine. Throughout the survey, we use ``reference route'' as shorthand for tiers~1--2 and ``structure route'' for tier~3. More generally, the ``renderer route'' denotes any pipeline in which a video model renders an externally constructed specification, and Chapter~\ref{sec:other-path} contrasts it with the end-to-end route.

\subsection{The condition determination matrix}
\label{sec:matrix}

At every tier, effective conditioning is selective. Table~\ref{tab:condmatrix} maps common conditioning signals to the factors they are meant to govern. An identity portrait should specify facial features and clothing but leave the photo's pose, studio lighting, and background open. A motion reference clip should convey choreography or camera movement while keeping its original actors out of the shot. An untextured white-box pass should dictate layout, occlusion, and camera motion, not flat gray shading or placeholder keyframing.

\begin{table}[!htb]
\centering\footnotesize
\caption{\textbf{Condition determination matrix.} Marks give the intended conditioning contract: \grmark\ primary factor; \gropt\ task-dependent factor; \gropen\ outside the intended transfer.}
\label{tab:condmatrix}
\setlength{\tabcolsep}{4pt}
\renewcommand{\arraystretch}{1.42}
\begin{tabularx}{\linewidth}{@{}L{38mm} *{8}{>{\centering\arraybackslash}X}@{}}
\toprule
& \multicolumn{4}{c}{\cmphead{Appearance specification}} & \multicolumn{4}{c}{\cmphead{Spatiotemporal specification}} \\
\cmidrule(lr){2-5}\cmidrule(l){6-9}
\cmphead{Condition} & \makecell{\gri{identity}\\ID} & \makecell{\gri{look}\\Look} & \makecell{\gri{sound}\\Audio} & \makecell{\gri{style}\\Style} & \makecell{\gri{geometry}\\Geom.} & \makecell{\gri{motion}\\Motion} & \makecell{\gri{camera}\\Camera} & \makecell{\gri{events}\\Events} \\
\midrule
\cmpgroup{9}{Appearance and performance references}
Identity image & \grmark & \grmark & \gropen & \gropen & \gropen & \gropen & \gropen & \gropen \\
Reference video & \gropen & \gropen & \gropen & \gropt & \gropen & \gropt & \gropt & \gropen \\
Audio & \gropen & \gropen & \grmark & \gropen & \gropen & \gropen & \gropen & \gropen \\
\cmpgroup{9}{Spatial and motion specifications}
White-box render & \gropen & \gropen & \gropen & \gropen & \grmark & \grmark$^{a}$ & \grmark & \gropen \\
G-buffers & \gropen & \grmark$^{b}$ & \gropen & \gropen & \grmark & \gropen & \gropen & \gropen \\
Semantic map / boxes & \gropen & \gropen & \gropen & \gropen & \grmark & \gropen & \gropen & \gropen \\
Skeleton / body mesh & \gropen & \gropen & \gropen & \gropen & \gropen & \grmark & \gropen & \gropen \\
Simulated trajectory & \gropen & \gropen & \gropen & \gropen & \gropen & \grmark & \gropen & \gropen \\
\cmpgroup{9}{Timed instructions}
Timed event text & \gropen & \gropen & \gropen & \gropen & \gropen & \gropen & \gropen & \grmark \\
\bottomrule
\end{tabularx}
\par\vspace{1mm}
{\raggedright\scriptsize Look covers surface appearance and materials, Style covers lighting and grading, and Geom.\ covers layout and occlusion. $^a$Intended trajectory and timing, excluding stiff placeholder keyframing. $^b$Surface attributes supplied in the buffers.\par}
\end{table}

\subsection{When conditions overreach}
\label{sec:same-problem}

\begin{figure}[t]
\centering
\includegraphics[width=\linewidth]{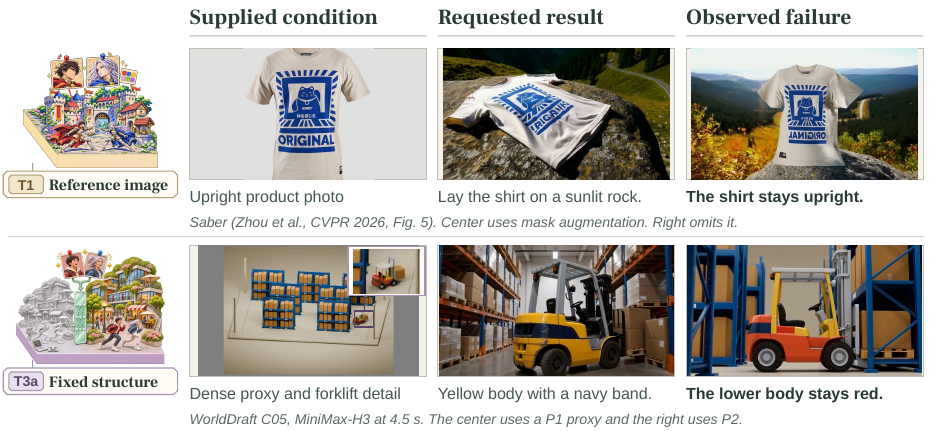}
\caption{\textbf{Two examples of condition overreach.}
At tier~1, the shirt reference specifies its design. Without mask augmentation, Saber also copies its upright presentation \citep[Fig.~5]{zhou2025zeroshotr2v}.
At tier~3a, the forklift proxy specifies geometry and motion, while the prompt calls for a yellow body with a navy band. Both MiniMax-H3 frames show WorldDraft case C05 at the same instant with conflicting proxy colors. The coarser simulation proxy yields a yellow body, whereas the denser previsualization proxy leaves red on the lower body \citep{hou2026worlddraft}.}
\label{fig:overreach}
\end{figure}

Many seemingly unrelated artifacts across conditional video generation stem from breaking that selective contract: a condition spills into factors it was never meant to control. At tier~1, over-conditioning on a reference photo produces rigid copy-paste outputs, and at tier~2, cross-entity leakage swaps garments or faces between characters. At tier~3, structural inputs can leak either incidental surface appearance or unnatural placeholder motion. Figure~\ref{fig:overreach} illustrates pose copying at tier~1 and color leakage at tier~3a. Early structure-conditioned models and zero-shot foundation backbones frequently copy the flat shading or conflicting colors of a draft, and on WorldDraft conflicting draft colors still persist in 27--64\% of source-color probes across its 12 models \citep{hou2026worlddraft}. Paired fine-tuning largely curbs gray-surface leakage on neutral proxies, and the dominant failure shifts toward verbatim copies of stiff keyframing or faceted low-poly silhouettes (Section~\ref{sec:understanding}). Techniques that limit overreach, such as restricting structural guidance to early denoising steps, injecting localized first-frame visual cues \citep{hou2026worlddraft}, or spatially masking attention, recur throughout Chapters~\ref{sec:interfaces} and~\ref{sec:architectures} and are summarized in Appendix~\ref{app:families}.

\begin{insight}[breakable=false]{The precision--completion trade-off: finer proxies are not monotonically better}
A finer proxy fixes structure more precisely but leaves less for the renderer to complete, and it carries more of its own appearance into the output. We call this the \emph{precision--completion trade-off}. Recent tier-3 systems and benchmarks point to three regimes of proxy granularity:
\begin{enumerate}[leftmargin=*,itemsep=1.5pt,topsep=1pt]
  \item \textbf{Dense engine buffers} (G-buffers, intrinsic channels, full meshes \citep{liang2025diffusionrenderer,lin2026alayaflash,nvidia2026dlss5}) pin surface geometry and motion closely, but shift full asset and animation authoring back upstream.
  \item \textbf{Mid-fidelity previsualizations and explicit skeletons} sit in an error-prone middle regime. In zero-shot or prompt-conflicting settings, dense synthetic shading latches onto cross-attention and degrades text-specified appearance binding (in all 10 open-weight models and 11 of the 12 models evaluated on WorldDraft \citep{hou2026worlddraft}). Even frontier multi-reference generators trade completion for preservation as proxy detail rises from block-outs to detailed meshes (+1.1 to +6.7 Preserve vs.\ $-$4.8 to $-$7.9 Complete across five models on ProxyGenBench, e.g., +2.1 vs.\ $-$6.0 for Seedance~2.5 and +2.9 vs.\ $-$7.2 for Kling~4.0 \citep{tang2026proxygenbench}). In fine-tuned renderers, rigid placeholder limb keyframes and low-poly meshes similarly overconstrain the prior into stiff articulation and blocky silhouettes \citep{huang2026prowbench,li2026cocodeworld}.
  \item \textbf{Coarse semantic and mechanic proxies}---such as oriented boxes, root-driven mannequins, or capsule hit schedules paired with character sheets \citep{wu2026boxworld,wang2026cwm2,he2026gamewm}---fix trajectories, contact timing, and causal outcomes, leaving natural limb motion and secondary dynamics to the video prior. Pairing coarse and fine proxies of one event in training lets structural detail be chosen per interaction \citep{wang2026cwm2}.
\end{enumerate}
\end{insight}

\subsection{World state versus visual memory}
\label{sec:truth-memory}

\begin{figure}[!htb]
\centering
\includegraphics[width=\linewidth]{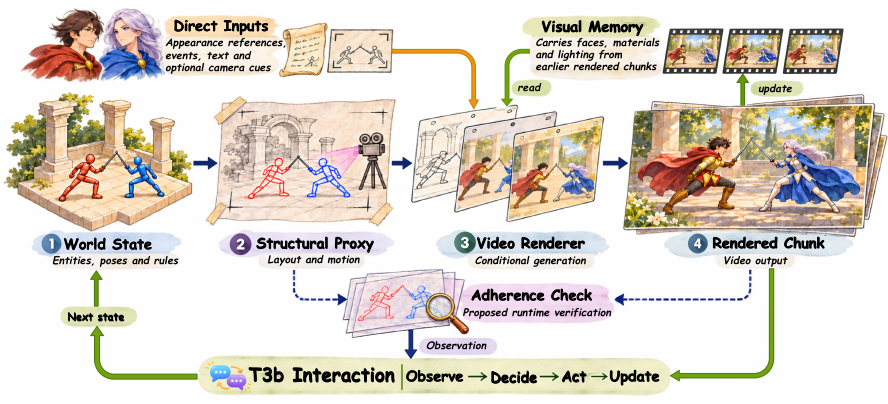}
\caption{\textbf{System architecture of an externally specified generative renderer.} An engine, simulator, or program maintains authoritative state $s_t$ and compiles it into structural proxy $P_t$. The renderer reads the proxy with appearance references, text or event cues, and optional camera inputs, and its output frames update visual memory $m_k$. Dashed arrows compare the proxy and output in a proposed runtime adherence check (Chapter~\ref{sec:challenges}).}
\label{fig:architecture}
\end{figure}

Whereas Section~\ref{sec:same-problem} concerns an external condition spilling into unconstrained visual details, streaming rendering introduces the converse risk from inside the generator: cached visual history overriding an updated external state. At tier~3, ground truth over what exists in the scene and how it evolves resides in an upstream system, which advances state through an explicit transition rule $\dyn$ and projects it into a visual proxy:
\begin{equation}
  s_{t+1} = \dyn(s_t, a_t), \qquad P_{t+1} = \compiler(s_{t+1}, C_{t+1}),
  \label{eq:world}
\end{equation}
where $s_t$ stores entities, poses, persistent IDs, rules, and hidden variables, $a_t$ denotes user or agent actions, $C_t$ specifies the camera, and $\compiler$ compiles the visually relevant state into proxy $P_t$ (Figure~\ref{fig:architecture}).

Although the video model does not own $s_t$, it maintains \emph{visual memory}---via reference tokens, attention sinks, rolling KV caches, or retrieved frames---to keep fine textures, faces, and lighting consistent over time. The two roles should stay separate: world state governs \emph{existence and dynamics}, whereas visual memory governs \emph{surface appearance}. Cached frames must never revive an entity that $s_t$ has removed or pull a knocked-down fighter back to his feet, nor should $s_t$ have to specify every fabric fold or specular highlight. Recent interactive renderers build this separation into their memory mechanisms. Matrix-Game~4.0 recomputes history KV caches without structural control signals, so cached tokens carry appearance but no outdated geometry \citep{zhang2026matrixgame4}. Wizard masks cached tokens from a character's prior form after an agent triggers a transformation \citep{wu2026wizard}, and Programmable World Model ties each external object to a dedicated identity slot \citep{huang2026pwm}. Mallea maintains an explicit object texture memory indexed by program-defined white-box entities and refreshes entries when materials change \citep{liu2026mallea}. An analogous division appears in multi-shot tier-2 pipelines, where character sheets fix how the cast looks while the shot list decides who enters each frame.

\subsection{Formalization and the renderer's obligations}
\label{sec:obligations}

Formally, a generative renderer is a conditional generator over video chunks coupled with a bounded memory update (Table~\ref{tab:notation}):
\begin{equation}
  Y\chunk{k} \sim \Rtheta\big(S\chunk{k},\, \mathcal{R},\, c\chunk{k},\, m_k\big), \qquad m_{k+1} = \mathcal{M}\big(m_k, Y\chunk{k}\big),
  \label{eq:renderer}
\end{equation}
where $\Rtheta$ generates chunk $Y\chunk{k}$, $S\chunk{k}$ denotes the structural input for chunk $k$ (empty at tiers~0--1, extracted from recordings at tier~2, and constructed upstream at tier~3), $\mathcal{R}$ collects image, video, and audio references, $c\chunk{k}$ provides text or timed event descriptions, and $m_k$ is the visual memory updated by $\mathcal{M}$. Pre-fixed tier-3a clip rendering corresponds to a single chunk with empty $m_0$.

\begin{table}[!htb]
\centering\footnotesize
\caption{\textbf{Notation for external world state and conditional video rendering.} Chapter-specific symbols such as $L_g$, $T_{\mathrm{ITP}}$, $T_{\mathrm{chunk}}$, and $\Delta$ are defined where they are first used.}
\label{tab:notation}
\setlength{\tabcolsep}{3pt}
\renewcommand{\arraystretch}{1.25}
\begin{tabularx}{\linewidth}{@{}L{37mm}Y@{}}
\toprule
\cmphead{Symbol} & \cmphead{Meaning} \\
\midrule
$t,\ k$ & World-state step and output-chunk index, respectively \\
$s_t,\ a_t,\ C_t$ & Authoritative external state, action, and camera at step $t$ \\
$F,\ \mathcal{P},\ P_t$ & State transition function, proxy compiler, and compiled proxy \\
$S^{(k)},\ \mathcal{R},\ c^{(k)}$ & Structural inputs, multimodal references, and text for chunk $k$ \\
$\mathcal{C}=(S,\mathcal{R},c)$ & Combined external specification supplied to the renderer \\
$Y^{(k)},\ R_\theta$ & Rendered video chunk and conditional generator \\
$m_k,\ \mathcal{M}$ & Bounded visual memory and its update rule \\
$D(\mathcal{C}),\ \bar D(\mathcal{C})$ & Specified content factors and unconstrained complement \\
$\Phi_f,\ \mathcal{A}_f(\mathcal{C})$ & Factor measurement operator and acceptable value set \\
$d_f,\ \epsilon_f$ & Factor-level discrepancy metric and tolerance \\
\bottomrule
\end{tabularx}
\par\vspace{0.7mm}
{\raggedright\scriptsize Provenance separates recorded structure $S$ (tier~2) from externally constructed structure $S$ (tier~3). At tier~3, $S^{(k)}$ packages the proxies $P_t$ within chunk $k$, and $S^{(>k)}$ denotes future structural chunks. The generator's prior over unconstrained factors is $p_{\mathrm{prior}}$. Camera $C_t$ is distinct from the full specification $\mathcal{C}$, and neither $t$ nor $k$ counts diffusion denoising steps.\par}
\end{table}

Under tier~3b streaming, realized future conditions $S\chunk{>k}$ are unavailable when generating chunk $k$, and any internal prediction of future motion carries no authority to override subsequent upstream states. Let $D(\mathcal{C})$ denote the subset of factors governed by $\mathcal{C}=(S,\mathcal{R},c)$, $\obsfn_f$ a measurement operator for factor $f$ (such as a face embedding for identity, a depth or point-track estimator for geometry, or a lip-sync scorer for speech), and $\mathcal{A}_f(\mathcal{C})$ the set of acceptable values---allowing, for instance, a portrait to fix identity without prescribing a single pose. With a factor-level discrepancy $d_f$ extended to sets as $d_f(z,\mathcal{V})=\inf_{v\in\mathcal{V}}d_f(z,v)$, an ideal renderer satisfies
\begin{equation}
  d_f\big(\obsfn_f(Y), \mathcal{A}_f(\mathcal{C})\big) \le \epsilon_f \;\; \forall f\in D(\mathcal{C}), \qquad
  Y\big|_{\bar D(\mathcal{C})} \sim p_{\mathrm{prior}}\big(\cdot \mid \mathcal{C}, m\big),
  \label{eq:contract}
\end{equation}
while avoiding leakage from properties of $\mathcal{C}$ outside the intended transfer (Table~\ref{tab:condmatrix}). The first condition keeps every specified factor within tolerance $\epsilon_f$, and the second leaves the unconstrained factors $\bar D(\mathcal{C})$ to the generator's prior. Equation~\eqref{eq:contract} is not a direct training loss. It captures the evaluation logic behind metrics such as proxy point-track error \citep{fang2026solarrenderer} and factor-grounded checklists for reference-conditioned generation \citep{li2026omnivbench}, and it yields three requirements used throughout later chapters: \emph{condition fidelity} (respecting all specified factors), \emph{temporal fidelity} (keeping unconstrained details coherent across chunks without peeking ahead), and \emph{interactive fidelity} (reflecting upstream state edits promptly and accurately).

\subsection{Backbones and native pathways}
\label{sec:backbones}

Nearly all renderers in our core corpus adapt pretrained latent video diffusion or flow-matching models \citep{ho2022vdm,blattmann2023alignlatents,lipman2023flowmatching} built on diffusion transformers \citep{peebles2023dit}. Current tier-3 research concentrates heavily on two open backbone families (Table~\ref{tab:backbones} in Appendix~\ref{app:presentation-details}): Wan \citep{wan2025wan}, whose Fun-Control checkpoints expose dedicated spatial control latents \citep{alibabapai2025wan22fun}, and MiniMax-H3, a 33B single-stream transformer whose Ref2VA variant places text, reference videos, audio, and the tokens of the generated video into one shared full-attention sequence \citep{minimax2026h3,fang2026solarrenderer}. As Chapter~\ref{sec:architectures} discusses, the conditioning interface a base model exposes natively accounts for much of the architectural variation across recent renderers. PlayGen2 is an instructive exception: a compact renderer trained from scratch that cross-attends to depth and semantic projections of a learned explicit state alongside RGB history \citep{zhang2026playgen2}.

Multi-reference backbones at tiers~1--2 follow two corresponding patterns. Closed commercial platforms (Veo~3.1, Kling~3.0 Omni, Seedance~2.0 and~2.5) and unified models such as Kling-Omni and MiniMax-H3 expose native omni-reference interfaces that place interleaved images, video clips, audio, and text into one shared attention context \citep{google2026veoreference,kling2026omni,byteplus2026seedance20,bytedance2026seedance25,klingteam2025klingomni,minimax2026h3}. Open modular frameworks instead attach reference conditioning to text-to-video backbones through VAE reference tokens, dedicated visual encoders, or MLLM connectors that route multiple subjects to their intended roles \citep{jiang2025vace,liu2025phantom,fei2025skyreelsa2,deng2025cinema,li2026bindweave,zhang2025kaleido}.

\subsection{Scope}
\label{sec:scope}

\begin{itemize}[leftmargin=*,itemsep=2pt,topsep=1pt]
  \item \textbf{Core scope (tier~3).} Systems that synthesize video from externally constructed, frame-aligned structure, including learned-state renderers that project an explicit state into such structure \citep{lee2026dexplicit,zhang2026playgen2}; methods adapting pretrained backbones to coarse spatial proxies or engine buffers; causal streaming runtimes for live state updates; and benchmarks of structural or programmatic adherence.
  \item \textbf{Selective context (tiers~0--2 and adjacent paradigms).} Subject- and multi-reference generation (tiers~1--2) as the source of appearance conditioning; captioning and prompt rewriting (tier~0) as the earliest upstream specification (Section~\ref{sec:prompts}); recording-derived control such as pose-driven animation \citep{cheng2025wananimate}; camera re-rendering of captured videos---which shares the term \emph{generative rendering} \citep{ren2025gen3c,bai2025recammaster,huang2025spacetimepilot,park2026flashrender,zhu2026demiurge} and overlaps with trajectory redirection \citep{yu2025trajectorycrafter}; unified video-and-4DGS world generators \citep{zhang2026aeon}; and hybrid world models whose learned network advances an explicit state before rendering \citep{meng2026marionette,lin2026stateplay,alayaworld2026}.
  \item \textbf{Out of primary scope.} Unconditional or text-only video synthesis, high-level agent planning decoupled from rendering interfaces, and purely implicit action-conditioned world models (covered only as a foil in Chapter~\ref{sec:other-path}). Short-drama production workflows are analyzed only in Chapter~\ref{sec:domains}.
\end{itemize}

\begin{takeaway}[breakable=false]
\begin{itemize}[leftmargin=*,itemsep=1pt,topsep=0pt]
  \item A video model acts as a renderer for each content factor settled explicitly upstream, and the specification ladder orders inputs by factor coverage, precision, and state authority.
  \item Tier~3 requires editable structure constructed upstream, not extracted from footage. Its split into pre-fixed clips (3a) and causal streams from evolving state (3b) is orthogonal to inference speed.
  \item Across all tiers, characteristic artifacts, such as copied stiff placeholder motion at tier~3, arise when conditioning signals overreach into factors they were not meant to govern.
  \item Upstream systems hold ground truth over what exists and happens, whereas the renderer maintains visual memory only to keep surface appearance consistent.
\end{itemize}
\end{takeaway}

\section[Driving Domains]{Who Decides What Happens Next When Video Models Become Renderers?}
\label{sec:domains}

\begin{figure}[t]
\centering
\includegraphics[width=\linewidth]{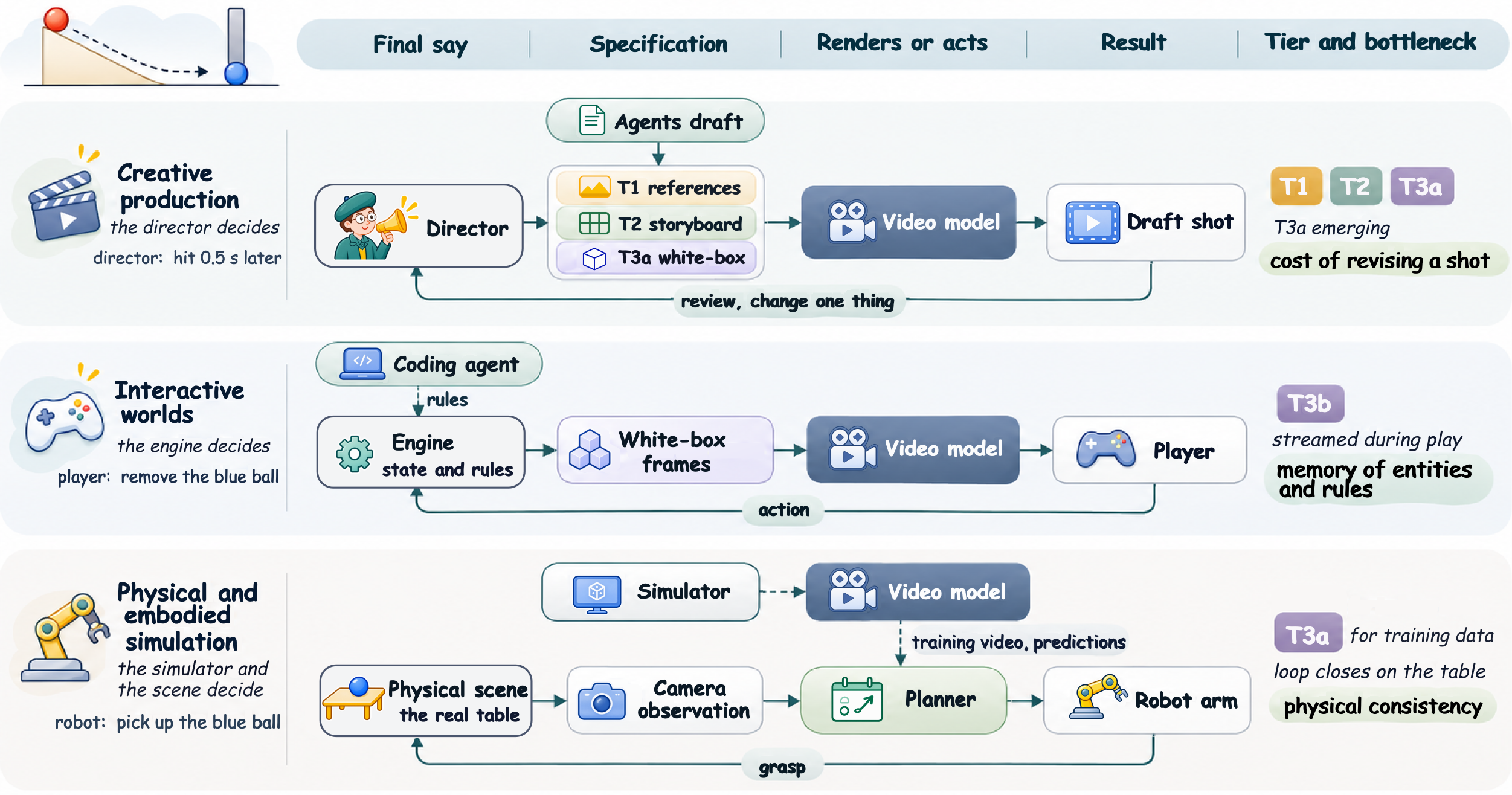}
\caption{\textbf{One shot, three decision loops.} Rows are the chapter's three families, each with its change to the ramp shot, and columns are the roles in each loop, which closes beneath its row. Agents (rounded) plan from outside the loop, except in robot control, where a planner replaces the video model, which supplies training video and predictions from outside. Tiers refer to the ladder of Figure~\ref{fig:ladder}.}
\label{fig:domain-loops}
\end{figure}

Consider a shot in which a red ball rolls down a ramp and knocks aside a blue ball blocking the exit. A text description leaves the video model to decide how steep the ramp is, where the two balls meet, and what the collision looks like. Now add three different requirements to this shot: a director wants the impact to occur half a second later, a player wants to remove the blue ball before the collision, and a robot must reach out and pick it up. In all three cases the blue ball leaves its original position, but what determines that outcome changes with the task. The director needs to reshoot the same event with one change, the game must compute the consequences of an intervention, and the robot must detect whether the gripper has closed on the ball or on empty space.

Each requirement hands the decision to a different party, and this chapter follows that division (Figure~\ref{fig:domain-loops}). In creative production the director decides, together with agents acting on the director's behalf (Section~\ref{sec:dom-commercial}). In interactive worlds an engine or program holds the state and decides what follows an action (Section~\ref{sec:dom-games}). In physical and embodied simulation a simulator decides the trajectory, and in robot control the physical scene has the final say (Section~\ref{sec:dom-embodied}). Across the three, planning is increasingly done by agents that write their decisions down as a script, a 3D scene, or a program, and the video model's role narrows from inventing the event to rendering what they write. Each family feels one of the three problems of Section~\ref{sec:why-now} most acutely: the cost of revising a shot, the memory of entities and rules, and physical consistency, respectively. Each has also climbed to a different tier of the ladder (Figure~\ref{fig:ladder}). Section~\ref{sec:dom-synthesis} summarizes what each family asks of the renderer, and Chapter~\ref{sec:other-path} asks whether these decisions should leave the model.

\subsection{Creative production: the director decides}
\label{sec:dom-commercial}
\label{sec:dom-avatar}

Many videos satisfy the description ``two balls collide.'' A steeper ramp, a faster red ball, or camera movement that emphasizes the impact are all choices the creator has left unspecified. The problem changes once the director has seen a first draft and asks to move only the blue ball slightly to the right, so that the impact comes half a second later, while keeping the rest of the setup. Both versions may look realistic in isolation, yet viewers see what the displacement changes only if the release point, the ramp, and the camera stay fixed. Generating a sample requires less information than making a targeted revision to the same scene, which is why creative production feels the cost of revising a shot most directly.

\paragraph{References fix the cast.} The first thing a production holds fixed is the cast: each character must keep the same face, wardrobe, and voice across cuts, which a text prompt describes but does not pin down (Table~\ref{tab:ladder}). Reference-to-video interfaces answer this need. Movie Weaver binds several concepts in one generation~\citep{liang2025movieweaver}, and by 2026 multi-subject references had become native inputs of Veo~3.1, Vidu, Kling~3.0 Omni, and Seedance (Section~\ref{sec:lineage})~\citep{google2026veoreference,vidu2026reference,kling2026omni,bytedance2026seedance25}. Production tools keep the remaining decisions with the director: in Google's Flow, a person selects the references and decides when to join shots~\citep{hume2025flow}. Controlled comparisons show both what references add and what they cost. With the same Wan2.2 backbone, starting each shot from a reference keyframe raises MSVBench cross-shot consistency from 2.15 to 2.86~\citep{shi2026msvbench}, and on EntityBench a per-entity reference memory keeps faces more consistent across shots than multi-shot generators driven by text~\citep{he2026entitybench}. In exchange, the text-only model scores higher on physical plausibility in the same MSVBench comparison, and on MuSS the reference-driven Phantom copies its reference outright in 18.5\% of clips~\citep{zhang2026muss}.

\paragraph{Agents and explicit scenes fix the blocking.} References fix how characters look, while continuity also depends on what they do and who sees it. In a short drama about a secret handover, a close-up of the handover and a separate shot of a bystander may each work well, yet together they can show a character who should stay uninformed witnessing everything. DramaChain Bench, developed by Tencent Hunyuan and collaborators, finds this in a full script-to-clip pipeline: annotators rate the single shots of one episode 3.23--4.00 on a five-point scale, but the same footage only 1.67 as a sequence, because actions, character portrayals, and the arrangement of scenes and props do not match across cuts~\citep{shi2026dramachain}. Productions therefore delegate these decisions to agents and, at the top of the ladder, fix them in an explicit scene. One Sentence, One Drama records the characters, key props, and start and end states of each shot and arranges the characters in a shared 3D scene before generation, and in its ablations removing this 3D first-frame step mainly degrades the continuity of character positions and layouts~\citep{shi2026onesentenceonedrama}. World Narrative Model lets agents build editable scene, action, and camera previsualizations that the director adjusts before rendering, which places the workflow at tier~3a~\citep{chen2026worldnarrative}. In VOL-Agent, adding Blender white-box renders to the references of MiniMax-H3 raises its Gemini-judged score from 3.745 to 4.149~\citep{yang2026volagent}. The agents still fall short on long briefs: on VAHBench, the completeness of delivered episodes falls from 0.647 for the shortest brief to 0.284 for the longest~\citep{zhang2026vahbench}.

\paragraph{Digital humans plan the performance upstream.} The same pattern holds within a single performance. A portrait and an audio track fix who speaks and what they say, which places a talking head such as VASA-1 at tier~2~\citep{xu2024vasa1}, but the audio leaves open whether a character who calls out a name faces the camera or turns toward the person being called. OmniHuman-1.5 therefore adds a multimodal large language model (MLLM) that plans actions and expressions for each segment before the video generator renders them, and removing this planning raises motion unnaturalness in paired human judgments from 0.37 to 0.58~\citep{jiang2025omnihuman15}. Kling-Avatar turns speech, reference images, and instructions into a storyline that is first rendered as a blueprint video, whose keyframes then anchor sub-clips generated in parallel~\citep{ding2025klingavatar}, and TalkingMachines places an audio LLM upstream of a real-time avatar generator~\citep{low2025talkingmachines}. Because these planners fix the performance in an explicit, inspectable form before the video model samples, the boundary rule of Section~\ref{sec:boundary} counts them as external specifications even when they ship in the same product.

\paragraph{Short drama has begun to climb to tier~3.} Most short-form and commercial work still stops at tiers~1--2, since regenerating a clip costs little when no 3D state must persist between shots. Tier~3 pays off when blocking, contact, or camera trajectories must hold exactly, as in the revision of the ramp shot. World Narrative Model cites production houses that need 20--50 generations on average for one usable shot. Its white-box frames condition Seedance~2.0, and in its user study the attempts per shot fall from 18.6 to 5.1 for novices and from 9.4 to 3.2 for professionals~\citep{chen2026worldnarrative}. Video models now accept such drafts directly: Seedance~2.5 lets users build a scene's structure, poses, motion paths, and camera angles from untextured 3D models, and Kling~4.0 takes a white-box video as a reference for motion and spatial information~\citep{bytedance2026seedance25,kling2026kling4}. Drafts are also getting cheaper: MAVE reconstructs an editable 3D block-out from an existing film shot at an average API cost of \$0.054~\citep{chang2026mave}, and a short-drama practitioner interviewed for PrevizWhiz names generating in 3D and then transferring the result as the next best approach~\citep{hu2026previzwhiz}.

\subsection{Interactive worlds: the engine decides}
\label{sec:dom-games}
\label{sec:dom-wm}

A correct collision covers only one possible player choice. If the player can remove the blue ball beforehand and then turn the camera elsewhere, the system must track a fact that is invisible in the current frame but changes subsequent motion. End-to-end video world models keep such facts implicitly in pixels and context, and memory is where they fail. On CombatStateBench, Programmable World Model, whose renderer follows an engine-held state, reaches 98\% state accuracy, against 8\% for LingBot-World~2.0, which receives state changes only through prompts~\citep{huang2026pwm}. BoxWorld succeeds on 97.3\% of counterfactual pairs against at most 16.2\% for its baselines, which include end-to-end world models~\citep{wu2026boxworld}, and on PROWBench proxy-conditioned models place entities better than camera-conditioned world models in 38 of 40 scenes~\citep{huang2026prowbench}. Part of the gap lies before memory, in actions that never happen: in 41 of 43 baseline clips on MIST the requested change is never executed, and rewriting the instruction alone improves the same generator on WRBench~\citep{jin2026mist,lu2026wrbench}. These benchmarks are designed around external state, which favors the renderer route, so the size of the gap should be read with that in mind.

\paragraph{Engines leave only the rendering open.} Game engines already hold layout, rules, and state. Matrix-Game~4.0 names four problems of video-only game worlds (no continuous external correction, accumulating errors, uncompressed frame-based memory, and limited gameplay mechanics) and responds by keeping rules in code and state in an engine while a causal video model renders low-poly frames~\citep{zhang2026matrixgame4}. Magpie separates an Unreal Engine game from an independent render server that receives a text prompt and a first frame at initialization and afterwards only white-box frames and camera poses, never actions or game state~\citep{zhan2026magpie}. AlayaRenderer-Flash renders five engine G-buffers in real time with a text-controlled style that can change during streaming~\citep{lin2026alayaflash}, and AnyGameRenderer re-renders crude footage of agent-made games~\citep{liu2026anygamerenderer}. Adoption points the same way: DLSS~5, a real-time neural rendering model that infuses game frames with photoreal lighting and materials~\citep{nvidia2026dlss5}, shipped with NBA~2K27 in September 2026~\citep{nvidia2026dlss5nba2k27}. Since engines, levels, and game logic exist before any video model is attached, the renderer adds appearance to a world whose structure is already paid for.

\paragraph{Streaming separates tier~3a from~3b.} In Code World Model (CWM), a coding agent intervenes when a new goal arises or the rules must change, a running program updates positions, collisions, and timers, and a compiler converts the state in view into coarse, frame-aligned images that condition the generator~\citep{chen2026cwm}. In its qualitative experiments a complete proxy sequence is recorded under player control and then rendered, so the conditioning is fixed before generation begins and CWM sits at tier~3a. Matrix-Game~4.0 instead streams engine frames to the renderer while the player drives, which places it at tier~3b. Its chase mode shows why the engine must keep what a frame does not show: the player must stay close to a target vehicle for five seconds, so two drives with nearly identical current frames can end differently depending on a timer that only the engine holds~\citep{zhang2026matrixgame4}. External state does not remove the memory problem altogether, since a renderer can still drop an entity that the engine keeps (Section~\ref{sec:costs}). Identity is the hard part: on OPIS, eight generators score 85.6--93.5 on whether objects are present but only 28.1--36.9 on whether each is the same object as before, and identity falls further as scenes hold more objects~\citep{wang2026opis}.

\subsection{Physical and embodied simulation: the simulator and the scene decide}
\label{sec:dom-embodied}
\label{sec:dom-physics}

Physical consistency is where standalone generators fail most visibly. In a controlled 2D physics testbed, Kang et al.\ find that video diffusion models trained from scratch fail to abstract the underlying rule out of distribution and mimic the closest training example~\citep{kang2025physicallaw}. For robots, visual quality is also a poor guide to usefulness. On Dream.exe, Veo~3.1 reaches only 3.3\% binary task success at Level~1, and physical plausibility ratings are uncorrelated with success~\citep{zhao2026dreamexe}. On WorldArena, a visual-quality score that correlates with human ratings at $r=0.825$ correlates with action-planning utility at only $r=0.360$~\citep{shang2026worldarena}. Generated futures also fail as input to a fixed inverse-dynamics model~\citep{zhao2026aoe}{} and predict policy success only moderately when used as evaluators~\citep{zhang2026worldfailbench}. Even a perfect prior would not supply the initial conditions of a particular event, a point Chapter~\ref{sec:other-path} develops.

\paragraph{Simulators and coding agents supply the conditions.} Simulators compute the physics before rendering. PhysGen simulates rigid-body dynamics from a single image and renders the result, and WonderPlay conditions a video generator on coarse 3D dynamics from a physics solver. Human raters judge both clearly more physically plausible than their baselines~\citep{liu2024physgen,li2025wonderplay}. Coding agents make the specification executable and editable. VideoCoCo writes a Blender program whose clay draft a video editor refines, raising the PhyGenBench score from 0.475 for its OmniWeaving baseline to 0.558~\citep{li2026videococo}, and Video-Coder trains the agent to revise layouts and timing from execution errors and rendered previews~\citep{wang2026videocoder}.

Agents also choose the conditioning itself. VideoGen-Agent trains an 8B policy that, for each shot, can retrieve a portrait to establish identity or, for a collision, run a simulator and pass the resulting optical flow to the video generator~\citep{li2026videogenagent}, and Coda-DaVinci decides for each task whether to build a proxy and adapts its granularity to each entity~\citep{ji2026codadavinci}. This planning transfers across tools and generators. Upgrading VideoGen-Agent's generation tools without retraining the agent raises its VABench score from 75.6 to 86.1~\citep{li2026videogenagent}, and NEWTON's planner, tools, and verifier raise the joint physical and semantic pass rate on the same 100 prompts by 8.4 points for LTX-Video-2B and 6.7 points for Veo~3.1~\citep{feng2026newton}.

\paragraph{For robots, the renderer closes the gap to real footage.} Here the simulator supplies the scene and the renderer adds realism. Augmenting real demonstrations with Cosmos-Transfer2.5 lets a pick-and-place policy succeed in 24 of 30 trials across the training setting and nine unseen variations, against 1 of 30 without augmentation~\citep{nvidia2025cosmostransfer25}, although in RoboVIP's tests the same augmentation lowers a diffusion policy's success in an open scene while raising it in a cluttered one~\citep{wang2026robovip}. Rendering simulator trajectories into photorealistic multi-view video lifts RoboRender's policies from 10\% to 71\% average success on eight real tasks~\citep{huang2026roborender}. SimPWM renders a simulated robot whose arm follows the proxy more closely than in end-to-end models, and simulating the objects as well cuts missed pick-ups from 54\% to 38\%~\citep{liao2026simpwm}. Driving pipelines such as SimGen and Cosmos-Drive-Dreams render simulator layouts, maps, and 3D boxes into video~\citep{zhou2024simgen,ren2025cosmosdrivedreams}, and with Seedance~2.0 fixed, TrafficImag's conditioning interface more than doubles success on counterfactual roadside scenes over direct prompting~\citep{li2026trafficimag}. In each case the renderer mainly adds appearance. In Code as Worlds, re-rendering simulator output with a video model halves the distance to the distribution of real video while trajectory error stays about the same~\citep{wang2026codeasworlds}, so the renderer's value depends on how faithfully the conditions describe the scene. The tier follows the source of the structure, as the Cosmos-Transfer example in Section~\ref{sec:ladder} shows.

\paragraph{In robot control, the scene has the final say.} Once a game engine registers a successful pickup, it can make the blue ball move with the gripper in the next frame. A real gripper closing on the ball may merely touch its edge, and a predicted video may show the ball rising with the hand while the next step still has to observe whether it has left the tabletop. A rendered or predicted future is therefore one input to the next action, alongside task planning and execution feedback. World action models such as DreamZero predict video and actions jointly~\citep{ye2026dreamzero} and use the predicted video in two ways. As a training signal it can be dropped at inference: Fast-WAM generates no future at test time, yet removing video co-training lowers its RoboTwin success from 91.8\% to 83.8\%~\citep{yuan2026fastwam}, although it reaches only 45.0\% on 15 new tasks~\citep{qiu2026vid2wam}. As a runtime specification it must be corrected by observation: when LingBot-VA acts on stale predicted frames, its long-horizon success falls from 85.6\% to 32.9\%~\citep{li2026lingbotva}. Robot-use agents drive the robot through code from camera feedback and revise their programs after a failure~\citep{chu2026openrua,jia2026agentaspolicy,yuan2026unirobotagent}, and Chapter~\ref{sec:other-path} compares where these designs place planning, while Section~\ref{sec:paradigm-open} returns to such agents.

\subsection{What the domains ask of the renderer}
\label{sec:dom-synthesis}

Every domain starts with text (Section~\ref{sec:prompts}) and climbs when text fails, and the party that decides shapes what the renderer must do. In creative production the director, or agents acting for the director, fix the cast, the performance, and sometimes the blocking. The renderer must preserve what the references and drafts fix, leave everything else open to revision, and keep the physical plausibility that current reference models trade for consistency. Routing each reference to the right entity and following a draft without copying its placeholders~\citep{hou2026worlddraft} are the subjects of Chapters~\ref{sec:interfaces} and~\ref{sec:architectures}. In interactive worlds an engine or program decides, and the renderer must accept structure chunk by chunk as the state changes, keep its visual memory consistent with that state, and respond within the latency of play (Chapter~\ref{sec:streaming}). In physical simulation a simulator decides the trajectory, and the video is useful only if it follows that trajectory, which must be measured against the simulator's record (Chapter~\ref{sec:evaluation}). Robots must further separate predictions that train a policy from predictions that the policy acts on. All three need training data that pairs an external specification with realistic appearance (Chapter~\ref{sec:training}).

Returning to the ramp, the director works from a shot that can be edited and re-rendered, the game keeps the removal of the blue ball in an engine, and the robot needs a simulator for training data and an observation of the real table for control. The tier each domain reaches reflects what must persist and who has the authority to decide it, and it sets how far the video model's role has narrowed. Games have gone furthest, since a render server can receive only white-box frames and camera poses after initialization. Simulation fixes the trajectory and leaves the model with appearance and the gap to real footage. Most creative work still leaves layout, motion, and camera to the model around a cast fixed by references, and short drama has only begun to fix them in white-box renders. How much of each decision could move back into a stronger end-to-end model, and what keeping it outside costs, is the subject of Chapter~\ref{sec:other-path}.

\section{Renderer Interfaces: References and Structure}
\label{sec:interfaces}

\begin{figure}[t]
\centering
\includegraphics[width=\linewidth]{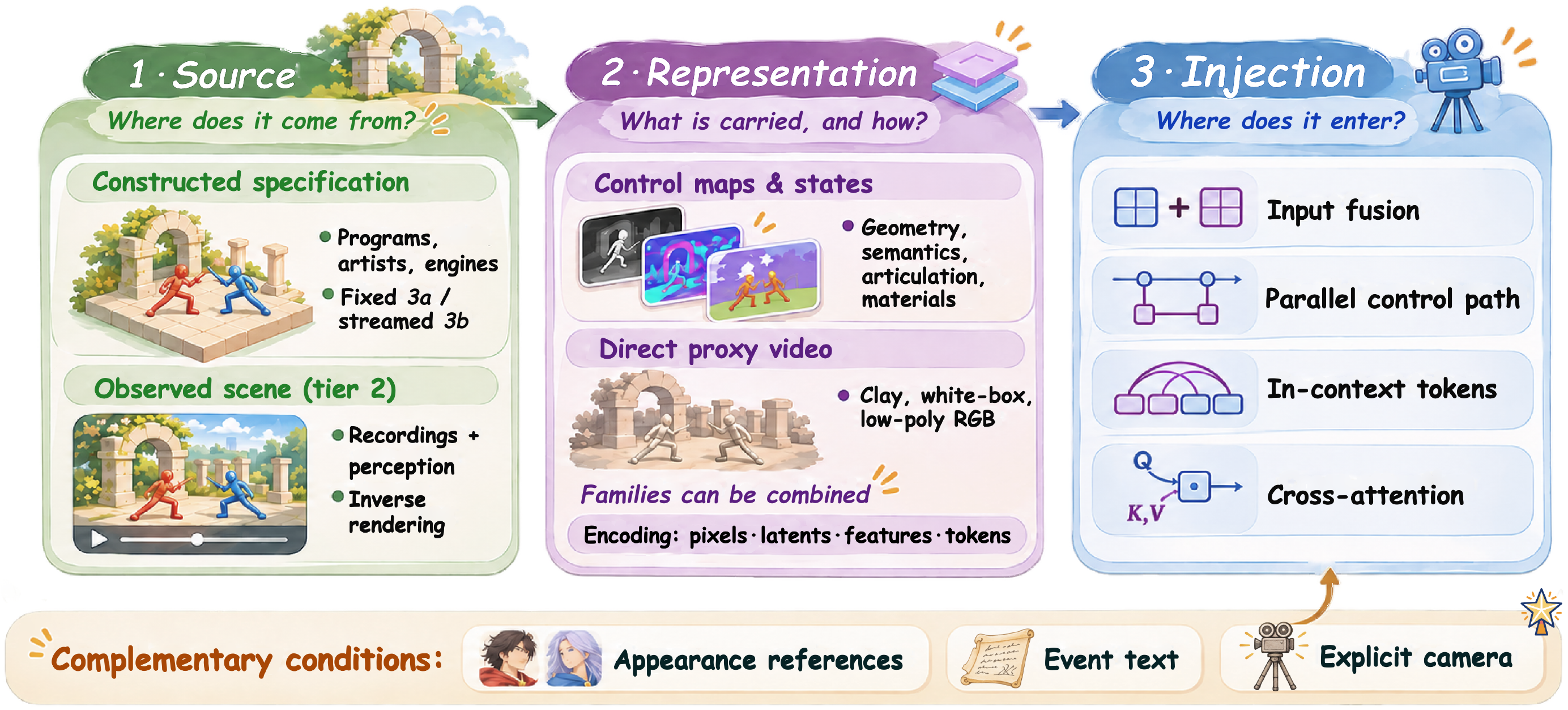}
\caption{\textbf{From specification source to renderer input.} Provenance, representation content, encoding, and injection pathway are separate choices, so arrows connect stages, not individual rows: neither maps nor proxy videos imply a particular pathway. Appearance references, event text, and camera conditions complement the structural input. Chapter~\ref{sec:architectures} continues with binding and interpretation.}
\label{fig:interface-pipeline}
\end{figure}

An interface translates an externally specified scene into conditions a video model can consume. Its design determines what the upstream system must supply, which factors the conditions constrain, and what remains for the model to complete. We follow this translation through three stages: the \emph{source} of a specification, its \emph{representation}, and its \emph{injection pathway} (Figure~\ref{fig:interface-pipeline}). Content and encoding are two properties of the representation: what information it carries and how it is packaged. Both are distinct from the source and from the injection pathway, since the same depth map can be estimated or rendered, and either a map or a clay video can enter through a reference pathway. Constructed structure is our main case, but appearance references and other complementary conditions remain part of the interface.

\subsection{Sources: from observations to constructed specifications}
\label{sec:interface-axes}

At inference, a specification originates from an artist's animation, an agent-authored program, an engine or simulator, or a recording processed by perception models. These sources differ in what can be edited before rendering: a program can revise an entity's trajectory and regenerate its condition, whereas a depth estimator applied to a recording describes motion that has already occurred. The convention of Section~\ref{sec:ladder} accordingly places structure extracted from a recording at tier~2 and frame-aligned structure constructed externally at tier~3, so a representation name alone does not identify a tier.

In Code World Model (CWM), the inference source differs from the supervision source: an agent maintains executable state and a lightweight compiler renders a proxy from it, whereas aligned training conditions are constructed from recorded gameplay state \citep{chen2026cwm}. DiffusionRenderer supports another source: its inverse renderer estimates geometry and material buffers from images or videos, which its forward renderer then renders under supplied illumination \citep{liang2025diffusionrenderer}. An interface survey should record the \emph{inference source} separately from the supervision source: training on estimated depth does not imply that deployment requires a recorded video, and engine-derived training data alone do not establish generalization to another engine.

Time supplies a second distinction: the structure of a clip is either fixed before generation (tier~3a) or arrives from a state that external actions update during generation (tier~3b). This split concerns when the specification can change and is independent of rendering speed. An offline renderer may consume conditions recorded from an interactive engine, and generating a fixed clip faster than playback does not establish an interactive control loop. Table~\ref{tab:interface-pipelines} records this temporal form, which is distinct from wall-clock throughput or interactive latency (Chapter~\ref{sec:streaming}).

\subsection{Representations: what is specified and what remains open}
\label{sec:families}

\begin{figure}[t]
\centering
\includegraphics[width=\linewidth]{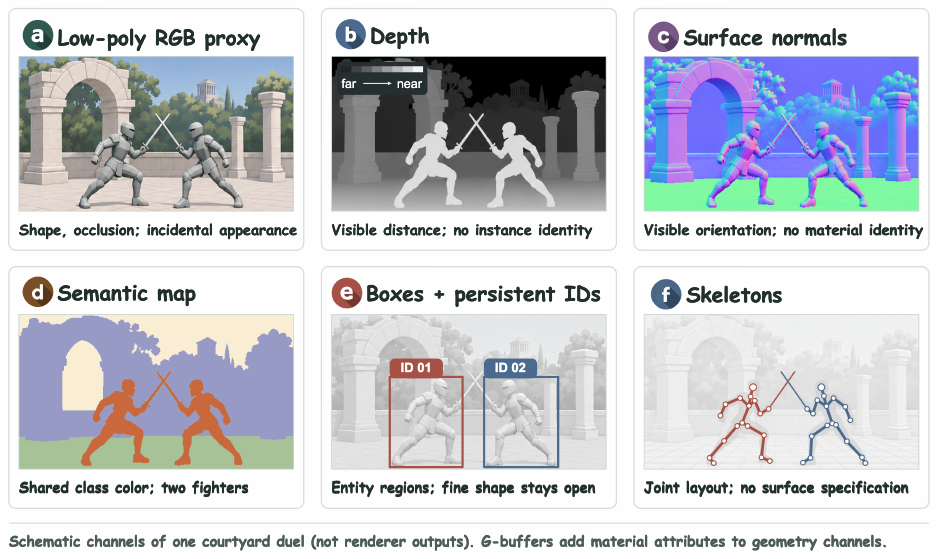}
\caption{\textbf{Six schematic descriptions of the same projected duel.} (a) Low-poly RGB proxy, (b) depth, (c) normals, (d) semantic classes, (e) boxes with persistent IDs, and (f) skeletons. Shared class labels do not distinguish the fighters, boxes leave fine shape open, and joints do not specify surfaces.}
\label{fig:structural}
\end{figure}

Figure~\ref{fig:structural} shows one scene in several representations. The families below are defined by information content, independently of the encoder or injection module, and they overlap: a system can combine geometry, identity, and motion in one condition.

\paragraph{Geometry and semantic maps.}
Depth and normals constrain visible geometry, and edges constrain projected boundaries but need not distinguish a geometric contour from a texture boundary. Semantic maps additionally attach class labels to regions. None of these signals alone supplies a complete identity or material specification. StreamRender-H3 illustrates the ambiguity of class-level semantics: rival cars share a semantic color, so their individual appearance has to come from references and visual context \citep{lu2026streamrender}. CWM packs geometry and semantics together into a depth and semantic-ID proxy \citep{chen2026cwm}.

\paragraph{Entity states and articulated motion.}
Boxes with persistent identifiers expose existence, location, and object-level attributes while leaving detailed surfaces open. Programmable World Model rasterizes identity, semantic, and direction information into aligned maps, and BoxWorld represents objects through boxes, attributes, and changing status \citep{huang2026pwm,wu2026boxworld}. Skeletons specify joints and articulation, while a parametric body adds a surface approximation \citep{hu2023animateanyone,zhu2024champ}. A pose signal by itself does not identify clothing, accessories, or the full geometry that determines their occlusion. Entity identity and skeletal motion are consequently complementary quantities, even when both are rendered into pixels.

\paragraph{Appearance-bearing proxies.}
Clay, white-box, and low-poly videos expose projected shape, occlusion, motion, and camera changes together. Their silhouettes convey object cues absent from an isolated depth or edge channel, but they also carry a crude appearance that the output need not reproduce. Matrix-Game~4.0 exports low-poly engine frames, Magpie uses white-box frames, and AnyGameRenderer accepts several forms of crude gameplay imagery \citep{zhang2026matrixgame4,zhan2026magpie,liu2026anygamerenderer}. The specification is only as precise as the proxy: a box standing for a person fixes a region and trajectory, not the person's final silhouette.

\paragraph{Material buffers.}
G-buffers add surface attributes to geometry. DiffusionRenderer uses normals and depth together with base color, roughness, and metallicity, and supplies illumination separately \citep{liang2025diffusionrenderer}. This makes material and lighting edits addressable, unlike an RGB proxy in which their effects are mixed. Buffers exported by an engine require the upstream scene to provide the corresponding attributes, whereas buffers estimated from footage make the uncertainty in those attributes part of the interface.

\paragraph{Encoding the same information.}
The network need not receive these quantities as raw maps. Raster frames can be VAE-encoded, dense features can replace pixels, and entity states can become tokens or rasterized embeddings. Coarse-to-Real and EdenLive use learned visual representations, while BoxWorld exposes object conditions as tokens \citep{gomeznogales2026c2r,huang2026edenlive,wu2026boxworld}. Composite encodings can also share one raster: Wizard packs scene and character information into a proxy while supplying character references separately \citep{wu2026wizard}. Thus \emph{geometry}, \emph{RGB video}, and \emph{reference tokens} lie on three different axes, describing content, an encoding format, and an injection pathway, respectively.

\subsection{Injection: connecting representations to the generator}
\label{sec:interface-pathways}

Table~\ref{tab:interface-pipelines} follows representative configurations end to end, from the source and representation to the injection pathway that reads them. The pathways themselves (input fusion, parallel control paths, in-context tokens, and cross-attention) are compared in Section~\ref{sec:injection-sites} and Figure~\ref{fig:injection}, together with correspondence and entity binding (Section~\ref{sec:masks}) and the interpretation of each condition's role and precision (Section~\ref{sec:understanding}).

\begin{table}[p]
\centering\fontsize{7.1}{8.1}\selectfont
\caption{\textbf{Representative conditioning interfaces and injection pathways across tiers and tier-3 renderers.} Structural carriers are \gri{depth}\ depth, \gri{semantics}\ semantics, \gri{gbuffer}\ G-buffers, \gri{proxy}\ rendered proxy RGB, and \gri{boxes}\ boxes/handles; appearance references are \gri{image}\ image, \gri{video}\ video, and \gri{audio}\ audio (plum/gold = listed in the evaluated setup, pale = absent). Entries combine the interface view of Chapter~\ref{sec:interfaces} with the injection-pathway view of Chapter~\ref{sec:architectures} (Figure~\ref{fig:injection}). All 54 tier-3 systems are recorded in Table~\ref{tab:master}.}
\label{tab:interface-pipelines}
\setlength{\tabcolsep}{2.2pt}
\renewcommand{\arraystretch}{1.10}
\begin{tabularx}{\linewidth}{@{}L{34mm}L{16.8mm}L{14.5mm}c c Y L{20.5mm}@{}}
\toprule
& & \multicolumn{3}{c}{\cmphead{External specification}} & \multicolumn{2}{c}{\cmphead{Rendering}}\\
\cmidrule(lr){3-5}\cmidrule(l){6-7}
\cmphead{Method} & \cmphead{Backbone} & \cmphead{Source} & \cmphead{Structure} & \cmphead{Refs.} & \cmphead{Injection} & \cmphead{Time / steps}\\
\midrule
\cmpgroup{7}{General conditioning interfaces (cross-tier baselines \& commercial platforms)}
\cmpmethod{AnimateDiff + ControlNet}{guo2023animatediff,kosinkadink2023animatediffevolved} & SD 1.5 & Workflow & {\scriptsize Config.-dep.} & \cmprefs{0}{0}{0} & Control branch & Clip / window \\
\cmpmethod{VACE}{jiang2025vace} & Wan2.1 & Supplied & {\scriptsize Frames / masks} & \cmprefs{1}{0}{0} & Context adapter & Clip \\
\cmpmethod{Cosmos-Transfer1}{nvidia2025cosmostransfer1} & Cosmos & Built / rec. & \cmpinputs{1}{1}{0}{0}{0} & \cmprefs{0}{0}{0} & Modality branches & Clip \\
\cmpmethod{Seedance 2.5}{bytedance2026seedance25} & Proprietary & Supplied & \cmpinputs{0}{0}{0}{1}{0} & \cmprefs{1}{1}{1} & \grnr & Clip / extend \\
\cmpgroup{7}{Tier 3a: Externally constructed structure, fixed per clip}
\cmpmethod{Diffusion as Shader}{gu2025das} & CogVideoX & Built & \cmpinputs{0}{0}{0}{0}{1} & \cmprefs{1}{0}{0} & Channel concat. & Clip / 50 \\
\cmpmethod{DiffusionRenderer}{liang2025diffusionrenderer} & SVD & Built / est. & \cmpinputs{0}{0}{1}{0}{0} & \cmprefs{0}{0}{0} & Fusion + x-attn. & Clip / multi \\
\cmpmethod{VerseCrafter}{zheng2026versecrafter} & Wan2.1-14B & Built / est. & \cmpinputs{1}{0}{0}{1}{0} & \cmprefs{0}{0}{0} & GeoAdapter & Clip / 50 \\
\cmpmethod{RealMaster}{cohenbar2026realmaster} & Wan2.2-14B & Engine & \cmpinputs{0}{0}{0}{1}{0} & \cmprefs{0}{0}{0} & IC-LoRA concat. & Clip \\
\cmpmethod{ProxyUp}{zhou2026proxyup} & Wan2.2 & Built / rec. & \cmpinputs{0}{0}{0}{1}{0} & \cmprefs{0}{0}{0} & Latent inv.\ (train-free) & Clip / 32 \\
\cmpmethod{DAR}{chen2026dar} & Wan2.2-5B & Built & \cmpinputs{0}{0}{1}{0}{0} & \cmprefs{1}{0}{0} & Cam.\ branch + LoRA & Clip / 50 \\
\cmpmethod{RGBX-Next}{zeng2026rgbxnext} & Wan2.1 & Built / est. & \cmpinputs{0}{0}{1}{0}{0} & \cmprefs{0}{0}{0} & Typed seq.\ concat. & Clip / 20 \\
\cmpmethod{Code World Model}{chen2026cwm} & MiniMax-H3 & Built & \cmpinputs{1}{1}{0}{0}{0} & \cmprefs{1}{0}{0} & H3 ref.\ + LoRA & Overlap / 20 \\
\cmpmethod{WorldWeave}{huang2026worldweave} & MiniMax-H3 & Built & \cmpinputs{1}{0}{0}{0}{0} & \cmprefs{1}{0}{0} & Depth adapter & Trajectory \\
\cmpmethod{Code Video Model}{cvm2026codevideomodel} & MiniMax-H3 & Built & \cmpinputs{0}{0}{0}{1}{0} & \cmprefs{1}{0}{0} & Early-step ref.\ (train-free) & Clip / 20 \\
\cmpmethod{BodyBridge}{azer2026bodybridge} & Cosmos & Built & \cmpinputs{1}{1}{0}{0}{0} & \cmprefs{0}{0}{0} & Body branch & Clip \\
\cmpmethod{SolarRenderer}{fang2026solarrenderer} & MiniMax-H3 & Built & \cmpinputs{1}{1}{0}{1}{1} & \cmprefs{1}{0}{0} & H3 ref., shared RoPE & Clip, stream / 4 \\
\cmpmethod{NeuralSRender}{lu2026neuralsrender} & Wan2.2-5B & Built & \cmpinputs{0}{0}{1}{0}{0} & \cmprefs{0}{0}{0} & Projector + LoRA & Clip \\
\cmpmethod{AnyGameRenderer}{liu2026anygamerenderer} & MiniMax-H3 & Built / eng. & \cmpinputs{0}{0}{0}{1}{0} & \cmprefs{1}{0}{0} & H3 ref.\ + LoRA & Clip / 20 \\
\cmpmethod{CoCode-World}{li2026cocodeworld} & MiniMax-H3 & Engine & \cmpinputs{0}{0}{0}{1}{0} & \cmprefs{1}{0}{0} & 2-view ref.\ + LoRA & 2-player / 50, 8 \\
\cmpgroup{7}{Tier 3b: Streamed, causal, and stateful multi-turn renderers}
\cmpmethod{FrameDiffuser}{beisswenger2025framediffuser} & SD 1.5 & Engine & \cmpinputs{0}{0}{1}{0}{0} & \cmprefs{1}{0}{0} & ControlNet + LoRA & Frame-AR / 10 \\
\cmpmethod{RealWonder}{liu2026realwonder} & Wan2.1 & Simulator & \cmpinputs{0}{0}{0}{1}{0} & \cmprefs{1}{0}{0} & Flow concat.\ + LoRA & Chunk-AR / 4 \\
\cmpmethod{AlayaRenderer-Flash}{lin2026alayaflash} & Wan2.1 & Engine & \cmpinputs{0}{0}{1}{0}{0} & \cmprefs{0}{0}{0} & Channel concat. & Chunk-AR / 4 \\
\cmpmethod{Magpie}{zhan2026magpie} & Wan2.2-5B & Engine & \cmpinputs{0}{0}{0}{1}{0} & \cmprefs{1}{0}{0} & History x-attn. & Chunk-AR / 3 \\
\cmpmethod{Programmable WM}{huang2026pwm} & LingBot-W. & Built & \cmpinputs{0}{1}{0}{0}{1} & \cmprefs{1}{0}{0} & ControlNet branch & Chunk-AR \\
\cmpmethod{CoDeR}{fang2026coder} & MiniMax-H3 & Built & \cmpinputs{1}{0}{0}{1}{0} & \cmprefs{1}{0}{0} & Branch + LoRA & Multi-turn \\
\cmpmethod{Mallea}{liu2026mallea} & \grnr & Built & \cmpinputs{1}{0}{0}{1}{0} & \cmprefs{1}{0}{0} & \grnr & Sequential \\
\cmpmethod{AgentGarten}{chi2026agentgarten} & Cosmos 3 & Built / est. & \cmpinputs{1}{0}{0}{0}{0} & \cmprefs{1}{0}{0} & In-context, RoPE & Block-AR / 4 \\
\cmpmethod{EdenLive}{huang2026edenlive} & Wan 5B/14B & Built & \cmpinputs{0}{0}{0}{1}{0} & \cmprefs{1}{0}{0} & Feature concat. & Chunk-AR / 4 \\
\cmpmethod{Stateful Harness}{chan2026statefulharness} & MiniMax-H3 & Built & \cmpinputs{0}{0}{0}{1}{0} & \cmprefs{1}{0}{0} & Frozen H3 ref. & Multi-turn \\
\cmpmethod{Matrix-Game 4.0}{zhang2026matrixgame4} & Wan2.2-Fun & Engine & \cmpinputs{0}{0}{0}{1}{0} & \cmprefs{1}{0}{0} & 148-ch.\ concat. & Chunk-AR / 1--2 \\
\cmpmethod{UniWorld}{zhang2026uniworld} & MiniMax-H3 & Built / est. & \cmpinputs{1}{0}{0}{0}{0} & \cmprefs{1}{0}{0} & ControlNet-Union & Window-AR / 8 \\
\cmpmethod{BoxWorld}{wu2026boxworld} & LongLive & Built & \cmpinputs{0}{0}{0}{0}{1} & \cmprefs{0}{0}{0} & Gated masked x-attn. & Frame-AR / 4 \\
\cmpmethod{Wizard}{wu2026wizard} & Wan2.2-5B & Built & \cmpinputs{1}{0}{0}{1}{0} & \cmprefs{1}{0}{0} & Concat.\ + masks & Chunk-AR / 2 \\
\cmpmethod{Fight World Model}{li2026fightwm} & Wan2.2-5B & Engine & \cmpinputs{0}{1}{0}{0}{1} & \cmprefs{1}{0}{0} & Gated token concat. & Segment-AR \\
\cmpmethod{StreamRender-H3}{lu2026streamrender} & MiniMax-H3 & Engine & \cmpinputs{0}{1}{0}{0}{0} & \cmprefs{1}{0}{0} & H3 ref.\ video & Chunk-AR / 2 \\
\cmpmethod{GSExplorer}{yu2026gsexplorer} & Wan2.1 & 3DGS & \cmpinputs{1}{0}{0}{1}{0} & \cmprefs{0}{0}{0} & Adapter + rays & Step-AR+SLAM \\
\cmpmethod{PlayGen2}{zhang2026playgen2} & Scratch DiT & Learned & \cmpinputs{1}{1}{0}{0}{0} & \cmprefs{0}{0}{0} & Scene/hist.\ x-attn. & Frame-AR / 8 \\
\cmpmethod{GameWM}{he2026gamewm} & H3 / Wan2.2 & Engine & \cmpinputs{1}{1}{0}{1}{0} & \cmprefs{1}{0}{0} & H3 ref.\ / prefix & Clip, stream / 4 \\
\cmpmethod{Code World Model 2.0}{wang2026cwm2} & MiniMax-H3 & Built / eng. & \cmpinputs{1}{1}{0}{1}{1} & \cmprefs{1}{0}{0} & H3 ref., shared RoPE & Clip, stream / 4 \\
\cmpmethod{ContextRenderer}{wang2026contextrenderer} & H3 / Wan & Built / eng. & \cmpinputs{1}{1}{0}{1}{0} & \cmprefs{1}{0}{0} & Shared-RoPE seq. & Chunk-AR / 30--50 \\
\cmpmethod{M2R}{shin2026m2r} & Cosmos 3 & Built / rec. & \cmpinputs{0}{0}{0}{1}{1} & \cmprefs{1}{0}{0} & Additive patch embed. & Chunk-AR / 2 \\
\cmpmethod{MemoRenderer}{lin2026memorenderer} & Wan2.1 1.3B & Built / eng. & \cmpinputs{0}{1}{1}{0}{0} & \cmprefs{1}{0}{0} & Channel concat. & Chunk-AR / 4 \\
\bottomrule
\end{tabularx}
\par\vspace{0.7mm}{\raggedright\scriptsize
Built = authored, programmed, or simulated; rec./est. = recovered from recordings; eng. = engine; AR = autoregressive; NR = undisclosed; WM = world model. The icon strip omits text, RGB history, and camera rays.\par}
\end{table}

The signal type does not fix the pathway. SolarRenderer reads structural videos as in-context tokens through MiniMax-H3's native reference pathway \citep{fang2026solarrenderer}, whereas Matrix-Game~4.0 concatenates its low-poly proxy with the generated latent along channels \citep{zhang2026matrixgame4}. Conversely, VACE packages both control videos and appearance references into a Video Condition Unit, with masks distinguishing regions to preserve from those to regenerate, and its context adapter inserts the resulting information into the backbone \citep{jiang2025vace}. A unified user-facing format can therefore coexist with specialized internal processing.

\subsection{References: a short lineage and complementary appearance inputs}
\label{sec:ref-interfaces}
\label{sec:side-channels}

\paragraph{From prompts to composable workflows.}
Text specifies desired content without a frame-aligned geometric realization. Community workflows made additional controls composable: AnimateDiff supplies temporal generation, ControlNet supplies spatial conditioning, and ComfyUI integrations expose combinations of such components \citep{guo2023animatediff,zhang2023controlnet,kosinkadink2023animatediffevolved,kosinkadink2023advancedcontrolnet}. Personalized checkpoints and LoRAs add appearance learned from examples, so these workflows let users compose spatial controls and customized appearance within one video generation pipeline. The workflow system, the spatial interface, and parameter adaptation play different roles here and are not successive tiers by themselves.

\paragraph{Identity and composition.}
At tier~1, subject images anchor identity and appearance while motion and scene composition remain partly open. CustomCrafter and PersonalVideo study how to preserve these generative capabilities during subject customization \citep{wu2025customcrafter,li2024personalvideo}. DreamVideo-2 separates the roles of a subject image and a bounding-box sequence \citep{wei2024dreamvideo2}, so only its appearance component is an identity anchor, and the provenance of the supplied trajectory matters for where the full configuration sits on the ladder.

At tier~2, the interface also has to associate references with subjects and requested factors. Movie Weaver exposes anchors in the prompt for multiple concepts, CINEMA and BindWeave use multimodal interpretation to associate subjects with their roles and relationships, and Kling-Omni accepts text, images, and video context in one framework \citep{liang2025movieweaver,deng2025cinema,li2026bindweave,klingteam2025klingomni}. A video reference can specify a motion or camera pattern without authorizing transfer of its actors and background. Cinematic replacement assigns the same source clip opposite roles: PAI-Actor keeps a film clip's motion, camera, and background while replacing its characters, whereas PAI-Studio keeps the foreground performer and replaces the background from a reference scene, aligning it with the camera motion and relighting the performer \citep{tang2026paiactor,gao2026paistudio}. Likewise, an audio condition that drives timing or articulation differs in role from a voice reference that specifies generated timbre, so each interface should state its supported role, which the file type does not reveal.

OpenS2V-Nexus evaluates subject consistency together with naturalness and text relevance, Phantom-Data separates subject identity from its original context through cross-context pairs, and OmniVBench checks whether intended factors are preserved and correctly assigned \citep{yuan2025opens2v,chen2025phantomdata,li2026omnivbench}. For this chapter, their significance is the interface requirement: a reference needs a declared role, not merely a slot in an upload list. Training and evaluation details belong to Chapters~\ref{sec:training} and~\ref{sec:evaluation}.

\paragraph{Complementing constructed structure.}
At tier~3, these capabilities provide appearance while a constructed condition supplies layout and motion. A first-frame anchor establishes a scene's look, subject images specify individual characters, and text names events and details absent from the proxy. CWM combines a proxy with text and an appearance anchor, Matrix-Game~4.0 combines low-poly control, dynamic captions, a first frame, and spatial-memory frames, and GameWM pairs a coarse capsule or buffer proxy with an opening scene frame, a three-view character sheet, and skill descriptions so that one engine mechanic renders in character-specific ways \citep{chen2026cwm,zhang2026matrixgame4,he2026gamewm}. An explicit camera channel is useful when the projection alone does not express the intended control, as in Programmable World Model \citep{huang2026pwm}. These channels should be described by the factors they contribute, including whether they refer to a whole scene, an entity, or a time interval.

\subsection{Exported control maps versus direct proxy videos}
\label{sec:maps-vs-proxies}

Exported maps and direct proxy videos divide information processing differently between the upstream system and the renderer. Exporting control maps makes selected quantities explicit: depth describes distance, normals describe orientation, and a semantic map assigns classes. It also makes omissions explicit, because a depth map lacks material identity and an edge map can omit smooth surfaces while keeping unwanted texture boundaries. Combining modalities can recover complementary information, as the modality and weighting comparisons in Cosmos-Transfer1 illustrate \citep{nvidia2025cosmostransfer1}. Extraction from footage adds estimator errors, whereas export from an engine requires access to the corresponding scene quantities.

A direct clay video keeps projected geometry, occlusion, and visible scene cues together. It reuses an upstream renderer's ordinary video output, so no separate exporter is needed for each control modality. The cost is interpretive: rough shapes and simple shading coexist with the structure that should be followed, and the receiving model has to determine which features encode the intended scene and which are incidental to the proxy. Direct video input therefore reduces some interface engineering, but does not remove the work of creating assets, specifying motion, or adapting a model to the input distribution.

A map can use a reference pathway and a clay video can use input fusion (Section~\ref{sec:injection-sites}), so the choice between them does not fix the architecture. Reusing a pretrained injection pathway reduces architecture changes, but the model may still need adaptation before it obeys new structural inputs. A fair comparison varies the \emph{representation} and the \emph{injection} separately under a common task and comparable training, whereas published cross-system results confound both with the backbone and data.

\paragraph{A brief failure case: appearance leakage.}
\label{sec:leakage}
An early and visible failure of proxy-video rendering is to reproduce the proxy's crude appearance instead of just its intended structure. SolarRenderer reports that the unadapted reference backbone does not reliably follow structural inputs, Code Video Model discusses copying the flat look of a Three.js proxy, and WorldDraft documents substantial source-color leakage when draft shaders conflict with the prompt (Sections~\ref{sec:same-problem} and~\ref{sec:three-kinds}) \citep{fang2026solarrenderer,cvm2026codevideomodel,hou2026worlddraft}. WorldDraft-Primer partially mitigates this leakage at test time by drawing non-intrusive peripheral brackets and localized attribute cues onto the first draft frame. These cases motivate separating the desired appearance from the structural input. Leakage is one instance of a broader interpretation problem: deciding which rough shapes or motions to preserve or refine. Chapter~\ref{sec:architectures} discusses this problem together with conditioning schedules and other remedies (see also Appendix~\ref{app:families}).

\subsection{Sufficiency, transfer, and the limits of convergence}
\label{sec:sufficiency}

\begin{figure}[t]
\centering
\includegraphics[width=0.90\linewidth]{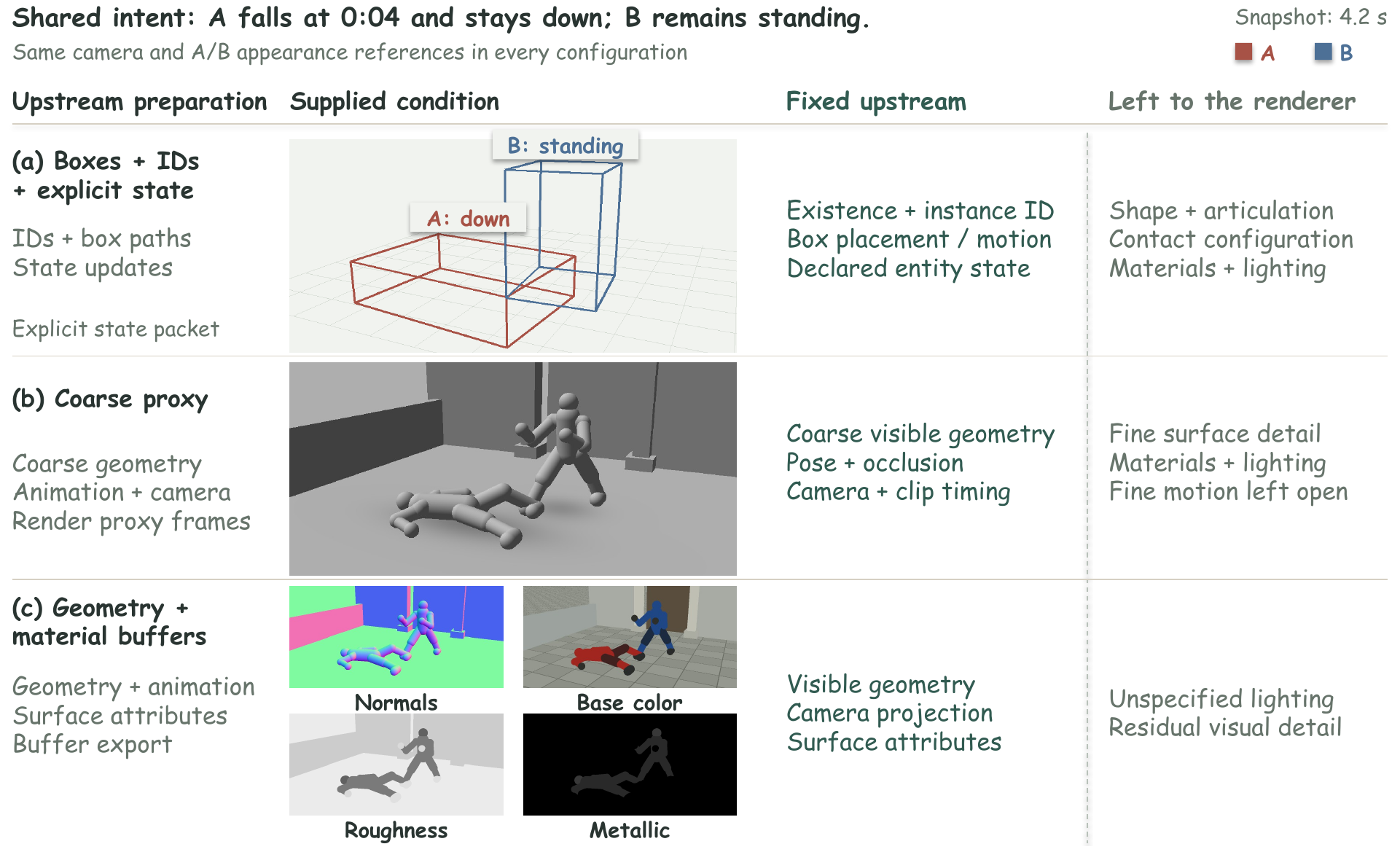}
\caption{\textbf{Upstream preparation and generative completion for three illustrative interface configurations.} Event, camera, and appearance references are held fixed, and only the 4.2\,s keyframe is shown. (a)~Boxes carry IDs and explicit state, so ``down'' is supplied, not inferred from box shape. (b)~A coarse proxy supplies geometry and animation at the authored precision. (c)~Buffers additionally supply material attributes, shown as selected passes. Fields describe intended contracts, and the images are analytic scene renders.}
\label{fig:designspace}
\label{fig:interface-tradeoffs}
\end{figure}

An interface is sufficient relative to a task. Boxes fix entity-level state but leave contact geometry open, whereas a material-buffer interface additionally requires surface attributes (Figure~\ref{fig:interface-tradeoffs}).

Constructibility matters at inference. An agent often manipulates a few primitives more reliably than a detailed articulated asset, and a simulator may already expose accurate geometry and materials. CWM formulates proxy design as a trade-off between grounding strength and the effort to construct and maintain it \citep{chen2026cwm}, while Code World Model~2.0 (CWM~2.0) trains a single Invoker-Render checkpoint across matched coarse root mannequins and fine articulated bodies within five proxy families so downstream applications can choose structural detail per interaction at runtime \citep{wang2026cwm2}. The useful choice is the cheapest representation that expresses the distinctions the task will test, plus complementary conditions for the remaining factors.

\begin{runningexample}[breakable=false]{Structural interfaces for the 0:04 knockdown}
For the courtyard duel (red fighter~A knocked down at \texttt{0:04} and staying down while B remains standing; Figure~\ref{fig:interface-tradeoffs}), three interfaces expose progressively tighter contracts. \emph{3D boxes with entity IDs and state tags} settle who falls, when, and where with minimal upstream authoring, leaving limb articulation, contact pose, and surface detail to the video prior. \emph{A coarse clay or skeletal proxy} pins joint trajectories and camera framing, trading heavier rigging effort for tighter contact geometry at the risk of stiff placeholder motion. When full 3D assets exist, \emph{full geometry and material buffers} also lock surface normals and base albedo, leaving only shading and fine detail open.
\end{runningexample}

\paragraph{Transfer across representations.}
\label{sec:generalization}
\label{sec:interface-generalization}
A common tensor format does not guarantee a common interpretation. SolarRenderer evaluates transfer to structural representations absent from training using untyped references, whereas RGBX-Next explicitly encodes reference types \citep{fang2026solarrenderer,zeng2026rgbxnext}. The two address different settings, so whether typing helps in general is still open. Supporting an input type and adhering to it on unseen encodings, sources, or engines are separate claims and should be reported separately.

\paragraph{Convergence at the input boundary.}
\label{sec:convergence}
Research systems such as VACE and SolarRenderer put structure and appearance through reusable conditioning interfaces \citep{jiang2025vace,fang2026solarrenderer}. Product documentation provides a separate kind of evidence: Seedance~2.5 lists clay-render references alongside its other reference capabilities \citep{bytedance2026seedance25}. Table~\ref{tab:refinterfaces} records the documented product limits at its stated access date.

\begin{table}[!htb]
\centering\footnotesize
\caption{\textbf{Documented reference interfaces of frontier commercial video models.} Limits follow vendor documentation accessed November 5, 2026, and change across releases.}\label{tab:refinterfaces}
\setlength{\tabcolsep}{3pt}
\renewcommand{\arraystretch}{1.10}
\begin{tabularx}{\linewidth}{@{}L{26mm}Y@{}}
\toprule
\cmphead{Platform / version} & \cmphead{Documented reference capacity and modalities} \\
\midrule
Veo 3.1 & Up to 3 reference images anchoring a single person, character, or product \citep{google2026veoreference} \\
Vidu Q2 / Q1 & 1--7 subject images (up to 3 in Vidu 1.5 / 2.0); image references only \citep{vidu2026reference} \\
Kling 3.0 Omni & Up to 7 images or visual elements, or up to 4 images when paired with 1 reference video \citep{kling2026omni} \\
Seedance 2.0 & 0--9 images, 0--3 videos, and 0--3 audio clips (audio-only or audio+text unsupported) \citep{byteplus2026seedance20} \\
Seedance 2.5 & Up to 30 images, 10 video clips, and 10 audio clips; explicitly supports untextured clay-render references \citep{bytedance2026seedance25} \\
\bottomrule
\end{tabularx}
\end{table}

Research systems and products thus converge on the inputs they accept. Their pathways and structural adherence are a separate question: product pathways are undisclosed, so Table~\ref{tab:interface-pipelines} lists Seedance~2.5's injection as unknown and counts it toward no pathway, and adherence has to be measured as in Chapter~\ref{sec:evaluation}.

\begin{takeaway}[breakable=false]
\begin{itemize}[leftmargin=1.1em,itemsep=1pt,topsep=1pt]
  \item Trace each configuration from inference source to representation and injection, and keep its training-data source separate, since the two can differ.
  \item Control maps make selected factors explicit, whereas proxy videos package more cues together. Neither determines the injection pathway or guarantees adherence.
  \item Combine structure with references and text according to their intended roles, and choose inputs that suffice for the task and that the upstream system can supply.
  \item Accepting an input does not show generalization, and streaming does not imply real time.
\end{itemize}
\end{takeaway}

\section{From Injection to Understanding}
\label{sec:architectures}
\label{sec:injection}

A generative renderer follows an external specification and completes what that specification leaves open. Following has to be selective: a proxy can settle an object's trajectory without settling its surface shape, and an appearance reference can identify a subject without prescribing its pose. Copying either input indiscriminately therefore reduces rendering fidelity. This chapter traces a specification through three operations: making its information available to the backbone, binding it to the intended output, and interpreting the authority and precision of what it depicts.

The distinction matters most at tier~3, where structure is constructed upstream and the renderer has to obey an editable specification while keeping its placeholder geometry, motion, and appearance out of the output. An injection pathway determines whether the renderer can access that structure, correspondence determines where it applies, and condition interpretation determines which of its properties should survive. We first summarize the architectural pathways, then examine binding and denoising schedules as tools for controlling their influence, and finally turn to how a renderer reads each condition's role and precision.

\subsection{Condition injection interfaces}
\label{sec:injection-sites}

\begin{figure}[!htbp]
\centering
\includegraphics[width=\linewidth]{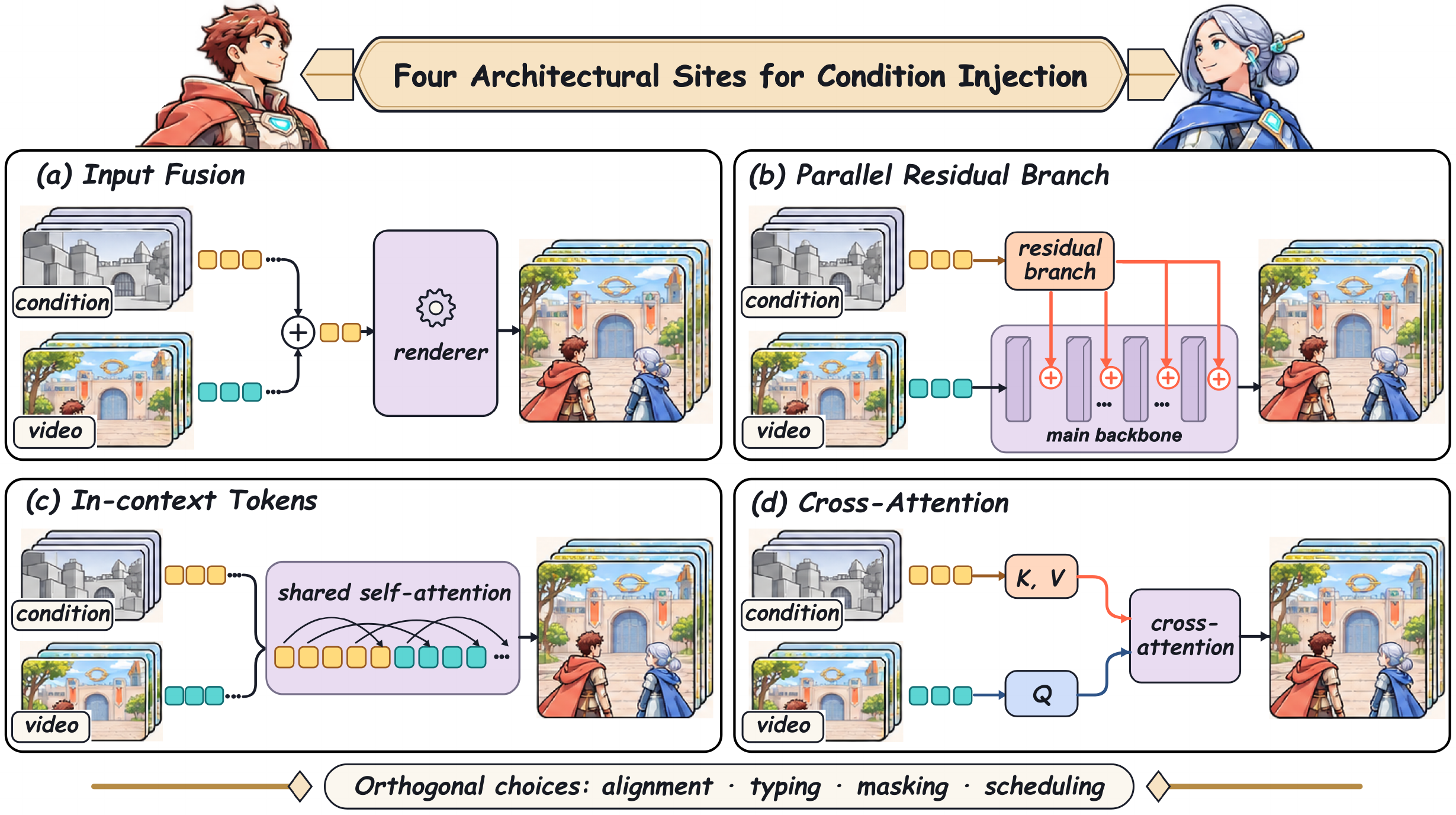}
\caption{\textbf{Four condition injection pathways.} (a) Input fusion combines condition and output-video representations before the backbone. (b) A parallel control path adds condition residuals at intermediate depths. (c) In-context condition and video tokens share self-attention. (d) Cross-attention reads condition keys and values using video queries. Video thumbnails denote output-video features, which are noisy during denoising. Position, source typing, entity masks, and denoising schedules combine with any of the four pathways.}
\label{fig:injection}
\end{figure}

Four injection pathways recur across structural renderers (Figure~\ref{fig:injection}; Table~\ref{tab:interface-pipelines}). They differ in where conditions are processed and how they interact with video features. Since a pathway alone does not specify how a proxy should be interpreted, most systems combine it with position, source, or entity information.

\paragraph{Input fusion.}
\label{sec:concat}
To keep structural control on the output video's spatiotemporal grid, an aligned condition grid is concatenated with, or added to, the noisy-video representation. Matrix-Game~4.0 supplies a low-poly engine proxy through channel concatenation, and AlayaRenderer-Flash similarly supplies physical buffers \citep{zhang2026matrixgame4,lin2026alayaflash}. The representation also filters what transfers: EdenLive concatenates adapted DINOv3 features, whereas Coarse-to-Real adds adapted structural features to the latent grid \citep{huang2026edenlive,gomeznogales2026c2r}. Fusion supplies a local address and compact access, but no fusion operator recovers what the encoder has discarded.

\paragraph{Parallel control paths.}
\label{sec:controlnet}
A condition-specific control path adds residual features at selected backbone layers. ControlNet established this design with a trainable copy connected to a frozen backbone through zero-initialized projections \citep{zhang2023controlnet}. Programmable World Model adapts the pattern to structured spatial control, and Cosmos-Transfer1 combines modality-specific branches with spatiotemporal control weights \citep{huang2026pwm,nvidia2025cosmostransfer1}. A separate path supports heterogeneous buffers and independently weighted conditions at the cost of extra blocks and activations, and its temporal operations determine whether it can run causally.

\paragraph{In-context tokens.}
\label{sec:incontext}
Video and condition tokens share one attention sequence. SolarRenderer uses MiniMax-H3's native reference pathway and assigns aligned proxy and output latent frames shared spatiotemporal coordinates \citep{fang2026solarrenderer}. AgentGarten similarly aligns geometry and RGB tokens and pools geometry tokens to shorten the context \citep{chi2026agentgarten}. The renderer inherits pretrained reference reading at the cost of a longer context. The two sources must also stay distinguishable: SolarRenderer uses different reference and output noise levels, whereas RGBX-Next explicitly types input and output frames \citep{zeng2026rgbxnext}.

\paragraph{Cross-attention.}
\label{sec:xattn}
Video features query a separate condition sequence. This accommodates sparse or variable-length inputs: BoxWorld reads object-state tokens through spatially restricted cross-attention, while Magpie reads white-box proxy information through a history-conditioning sequence \citep{wu2026boxworld,zhan2026magpie}. The same architecture can carry another factor, such as lighting in DiffusionRenderer \citep{liang2025diffusionrenderer}. A separate read interface makes its influence addressable, but object tokens still need binding to their video regions.

The choice of pathway depends on the supplied representation and the backbone's native interface. Dense buffers already aligned with the output suit grid fusion or aligned context, whereas object lists suit token reads with explicit binding. A renderer can combine both: Wizard uses structural input fusion alongside masked character-reference tokens \citep{wu2026wizard}. Tables~\ref{tab:master} and~\ref{tab:archtrain-detail} list system inventories and adaptation recipes.

\FloatBarrier
\subsection{Correspondence and entity binding}
\label{sec:masks}

\begin{figure}[!htbp]
\centering
\includegraphics[width=\linewidth]{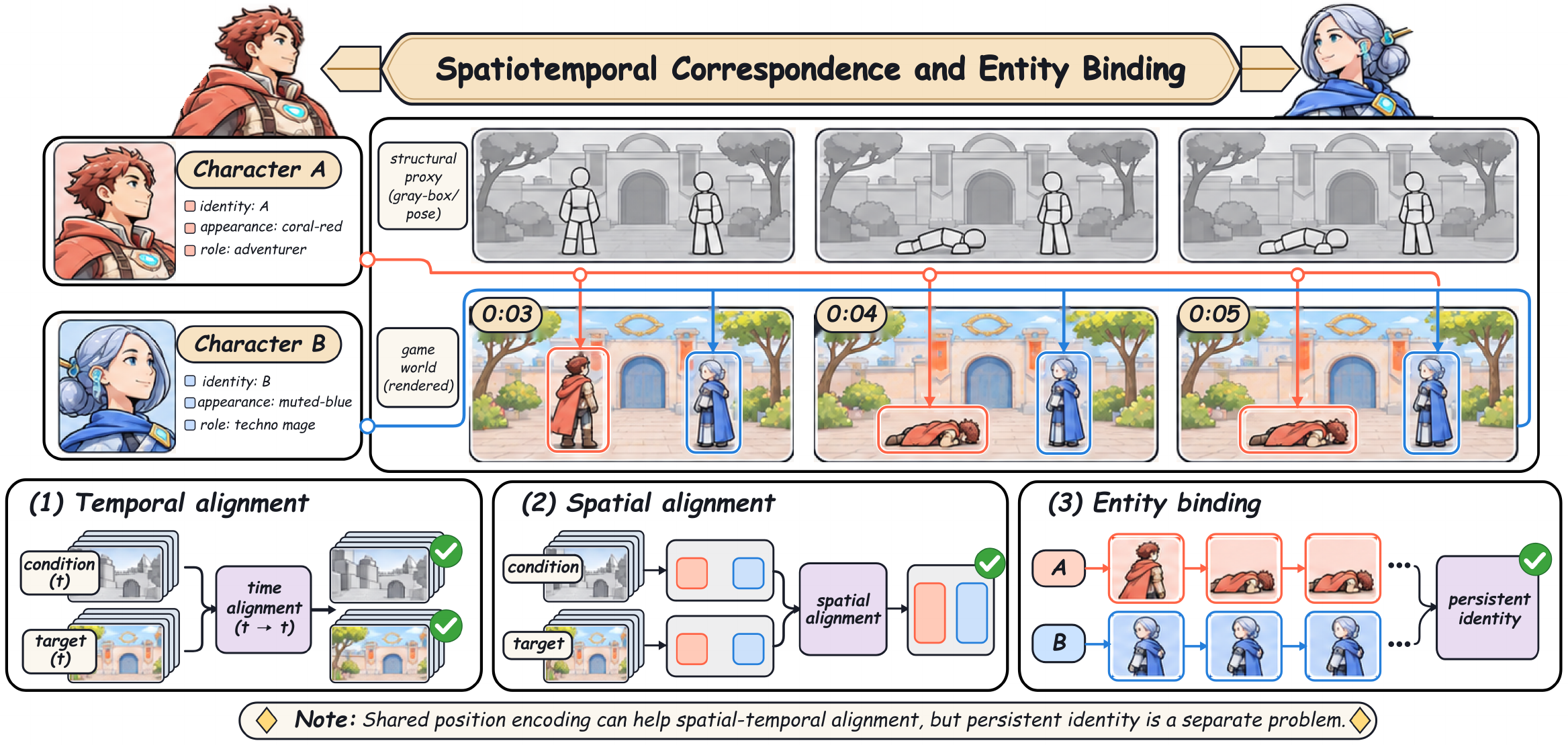}
\caption{\textbf{Spatiotemporal correspondence and entity binding in the courtyard duel.} Proxy and output frames share video timestamps, projected regions localize each subject, and references A and B keep their entity assignments as A falls at 0:04 and remains down at 0:05. Matching frame coordinates supplies correspondence, whereas persistent entity identifiers and routed reference features preserve who occupies each region.}
\label{fig:ch05-binding}
\end{figure}

A condition helps only if its information reaches the correct location, time, and entity, and these are distinct associations. Rasterizing an engine state through the output camera supplies spatial correspondence, and matching structural and output latent-frame coordinates supplies temporal correspondence. Neither operation establishes which appearance reference belongs to which moving object (Figure~\ref{fig:ch05-binding}).

Persistent upstream identifiers expose this association directly. Wizard derives a character region from its animated skeleton and restricts that character's reference influence to the moving region \citep{wu2026wizard}. BoxWorld uses per-frame boxes to restrict video queries to the corresponding object-state tokens \citep{wu2026boxworld}. If $\Omega_i(n)$ is the projected region of entity $i$ in output frame $n$, the entity component of such an attention mask is
\begin{equation}
 M_{n,p;i}=\begin{cases}
  0,&p\in\Omega_i(n),\\
  -\infty,&p\notin\Omega_i(n),
 \end{cases}
 \label{eq:ch05-mask}
\end{equation}
where $p$ indexes an output position. The mask acts on video-to-entity attention logits before normalization, giving an excluded pair zero attention probability. For cross-attention, the allowed keys are condition tokens, whereas in shared self-attention, video and other permitted keys remain in the same normalization. Outside all object regions, an object-only read needs a background key or a zero-update path to keep normalization defined. The region comes from the current specification, while temporal alignment and a causal mask can further restrict access. A region localizes influence, and the admitted features specify appearance or state. Overlapping boxes can admit more than one entity, leaving occlusion and identity ambiguity to the representation and learned attention.

The same binding rule applies across injection pathways. Wizard restricts video tokens' reads of VAE-encoded character-reference tokens within shared self-attention. BoxWorld inserts a separate frame-wise masked cross-attention module: each object's box, persistent attributes, and dynamic status are encoded as grounding tokens, and the attended features enter through a gated residual \citep{wu2026wizard,wu2026boxworld}. The mask supplies the spatial assignment, and the object features supply what is assigned, so a state change can alter an entity's pose or status while the reference that defines its appearance stays in place.

Binding can also be encoded before attention. Programmable World Model rasterizes learned identity-slot embeddings into projected object boxes, making entity identity part of a dense spatial condition \citep{huang2026pwm}. A semantic segmentation map identifies what kind of object occupies a region and can assign two characters the same class label, whereas an identity slot distinguishes which instance it is.

Earlier reference-conditioned video models supply complementary mechanisms. DreamVideo-2 uses a box trajectory to localize a single subject's reference influence, while Movie Weaver connects prompt concepts to ordered reference images through anchor tokens and concept embeddings \citep{wei2024dreamvideo2,liang2025movieweaver}. These establish spatial and semantic associations, respectively. They help a renderer once appearance references are tied to entities already located by the external specification. That assignment has to persist through motion, disappearance, or a state edit, while the reference's source pose and background need not follow.

\subsection{Condition strength across denoising}
\label{sec:noise-schedule}

A condition can describe every frame yet act during only part of sampling. Video time indexes the specified event, whereas the denoising trajectory indexes when the generator reads or emphasizes the condition. Reducing late proxy influence lets the prior refine appearance once the proxy has fixed coarse structure.

Code Video Model provides a direct comparison. With a frozen MiniMax-H3 backbone and 20 sampling steps, its default uses the proxy for the first five steps, then removes it from both the multimodal-encoder context and the VAE reference sequence while keeping text and appearance conditioning \citep{cvm2026codevideomodel}. Activating the proxy for the first five steps scores higher than activating it for the last five, and keeping it for all 20 also scores below the early-only setting (Table~\ref{tab:evidence}). The first comparison isolates timing at an equal number of active steps, whereas the all-step setting also changes exposure duration.

Exposure timing and condition corruption change different information. Code Video Model keeps the proxy clean while varying when its semantic and VAE tokens are available. Adding noise to the proxy instead weakens geometric and motion evidence together with synthetic appearance. Its condition-noising comparison therefore changes what can be read throughout sampling, whereas early removal preserves a clean structural cue in the initial steps. Since the appearance reference stays active in the early-only schedule, the generator can refine an established layout under continuing appearance guidance \citep{cvm2026codevideomodel}.

Noise also enters the interface in other ways. BoxWorld emphasizes high-noise examples when learning grounding and activates its grounding module only above an inference noise threshold of 0.8 \citep{wu2026boxworld}. SolarRenderer's structural guidance changes the teacher target during student post-training, including an ablation restricted to re-noising levels of at least 0.9 \citep{fang2026solarrenderer}. Its near-clean reference timesteps serve another purpose, distinguishing condition tokens from noisy output tokens even when both share positional coordinates. These settings govern learning emphasis, sampling access, teacher guidance, and source identification, so a comparison has to name the varied operation and the condition paths still active.

Reference personalization offers a brief parallel: PersonalVideo delays identity adaptation and CustomCrafter strengthens subject-LoRA influence later in sampling \citep{li2024personalvideo,wu2025customcrafter}. Together with early proxy conditioning, this motivates coordinating structural and appearance influence. The cutoff depends on the sampler and the precision required by the specification: a dense buffer that fixes materials as well as geometry may require a different schedule from a rough block-out.

\begin{table}[!htbp]
\centering\footnotesize
\setlength{\tabcolsep}{3pt}
\renewcommand{\arraystretch}{1.12}
\caption{\textbf{Within-study ablations of injection pathway, spatial binding, and proxy exposure.} Dashes mark metrics outside a study's ablation.}
\label{tab:evidence}
\begin{tabularx}{\linewidth}{@{}L{27mm}Yrrrrrr@{}}
\toprule
Study & Configuration & Control $\uparrow$ & Stability $\uparrow$ & Quality $\uparrow$ & mIoU $\uparrow$ & FVD $\downarrow$ & Overall $\uparrow$ \\
\midrule
SolarRenderer \citep{fang2026solarrenderer} & Native reference path & 48.0 & 91.6 & 59.6 & -- & -- & -- \\
& ControlNet branch & 46.8 & 90.5 & 60.2 & -- & -- & -- \\
\midrule
BoxWorld \citep{wu2026boxworld} & With box mask & -- & -- & -- & 0.572 & 62 & -- \\
& Without box mask & -- & -- & -- & 0.291 & 79 & -- \\
\midrule
Code Video Model \citep{cvm2026codevideomodel} & First 5 steps & -- & -- & -- & -- & -- & 85.82 \\
& Last 5 steps & -- & -- & -- & -- & -- & 74.25 \\
& All 20 steps & -- & -- & -- & -- & -- & 80.94 \\
\bottomrule
\end{tabularx}
\par\smallskip
{\raggedright\footnotesize
\textit{Settings and sources.}
SolarRenderer: MiniMax-H3, mixed proxies \citep[Table~4]{fang2026solarrenderer}.
BoxWorld: LongLive, YouTube-VIS, Stage~3 \citep[Appendix~C.5, Table~6]{wu2026boxworld}.
Code Video Model: frozen MiniMax-H3, 20 sampling steps. Overall is a model-judged mean of structure, style, and quality (0--100) \citep[Table~2]{cvm2026codevideomodel}.\par}
\end{table}

\subsection{Interpreting specification roles and precision}
\label{sec:understanding}

The renderer's central task is to decide what an input is evidence for. A gray proxy depicts geometry, a motion, a surface color, and a lighting arrangement, but only some of those properties are intended constraints. Even geometry can have mixed precision: object placement may be exact while hands and joint articulation are placeholders. Following the input therefore requires a factor assignment together with a reading of how tightly each factor is specified.

\paragraph{Authority is factor-specific.}
Chapter~\ref{sec:framework} expresses adherence through the acceptable values of each specified factor. For an individual condition $x_i$, we make its assignment explicit as
\begin{equation}
 x_i\mapsto\bigl(\mathcal F_i^{+},\mathcal F_i^{-},
          \{\mathcal A_{i,f}\}_{f\in\mathcal F_i^{+}},\Omega_i(n)\bigr),
 \label{eq:ch05-contract}
\end{equation}
where $\mathcal F_i^{+}$ contains its assigned factors, $\mathcal F_i^{-}$ its incidental properties to suppress, $\mathcal A_{i,f}$ the allowed values of an assigned factor, and $\Omega_i(n)$ the relevant entity or region. This refines Equation~\eqref{eq:contract} at the level of a source. A reference image can fix identity while leaving pose open, and another condition can fix that pose. Likewise, a coarse body proxy can fix root translation yet allow a range of consistent limb articulations. The allowed set thus encodes precision: visible proxy features need not all be equally exact.

This assignment explains why stronger conditioning can make a renderer worse. Copying a placeholder walk cycle preserves projected keypoints but defeats the intended realistic motion. Conversely, discarding too much of a coarse proxy can change contact, timing, or which entity acts. The desired completion preserves upstream decisions at their specified precision and fills in the rest from the video prior.

\paragraph{Proxy granularity changes what should transfer.}
Recent renderer studies expose this issue directly. PROWBench reports that following low-poly geometry too closely can reproduce blocky shapes, whereas coarser box proxies weaken entity-level appearance binding \citep{huang2026prowbench}. In CoCode-World, a human-like skeleton driving a non-human beagle produces overly rigid articulation, and the system favors detailed environment geometry with coarser character-motion proxies \citep{li2026cocodeworld}. Both cases distinguish fidelity to an intended scene from literal fidelity to the proxy's construction.

Code World Model~2.0 (CWM~2.0) addresses granularity through paired coarse and articulated proxies of the same RGB event \citep{wang2026cwm2}. In its self-collected corpus, the alternatives share camera parameters, timestamps, entity identities, and the target video. A root-driven mannequin specifies global placement and motion, an articulated body adds joint information, and both enter the same native conditioning pathway. The shared event lets a model learn which scene properties stay fixed across proxy forms. Chapter~\ref{sec:training} covers the training recipes. At the interface, proxy type conveys how much articulation is settled upstream.

WorldDraft separates this granularity question from agreement between source and requested appearance: its drafts vary both structural detail and whether proxy appearance is neutral, aligned with the request, or contradictory \citep{hou2026worlddraft}. Beyond the precision--completion trade-off of Section~\ref{sec:same-problem}, the comparison exposes two separate choices: how precisely to constrain a factor and whether to transfer it from the proxy at all.

\paragraph{Representations can make irrelevant variation easier to ignore.}
To reduce sensitivity to appearance differences, EdenLive fine-tunes a DINOv3 structural encoder on aligned proxy--video pairs, while a first frame and text provide the intended appearance \citep{huang2026edenlive}. Coarse-to-Real instead uses frozen DINOv3 features with a learned temporal adapter and applies a video-consistent color transform only to the control input during training \citep{gomeznogales2026c2r}. Its color-decorrelation ablation shows unwanted appearance transfer when that intervention is removed. These choices move part of selective transfer into the representation, encouraging the structural pathway to keep layout and motion but not every color or texture of the proxy.

AgentGarten addresses a related mismatch between geometry estimated from natural footage and geometry supplied by an engine. Its condition augmentation, which targets estimator-specific cues, includes modality dropout, texture suppression, spatial warps anchored to the first frame, and latent noise \citep{chi2026agentgarten}. Together with Coarse-to-Real's failure on very crude scene geometry, these interventions identify both sides of the problem: incidental evidence should be suppressed, but the spatial information that preserves the requested layout has to remain.

The correspondence itself can also carry information that an appearance-like proxy obscures. DAR conditions on tracking, world position, normals, and camera rays, exposing surface and camera relationships through dedicated geometric channels \citep{chen2026dar}. A learned feature representation and explicit geometric buffers therefore offer different ways to state what should remain stable. Neither replaces the need to specify precision: even an appearance-insensitive feature can encode a stiff placeholder motion, while a geometric buffer can omit an identity distinction needed for binding.

\paragraph{Role descriptions.}
SolarRenderer supplies representation-specific descriptions of what to follow and what to synthesize \citep{fang2026solarrenderer}. For gray block-outs, its instructions assign layout, large geometry, motion, and camera to the structural video while leaving materials, colors, lighting, and fine detail to generation. StreamRender-H3 similarly assigns appearance to a reference image and outlines, positions, motion, and camera to a semantic stream \citep{lu2026streamrender}. The language states the factor assignment, which aligned features and the trained reference pathway carry into the denoiser.

\paragraph{Semantic states and readable plans.}
The reference route shows how a semantic assignment reaches a visual generator. CINEMA jointly encodes images and instructions with Qwen2-VL, maps the hidden states into CogVideoX's conditioning space through AlignerNet, and concatenates VAE reference tokens to keep entity detail \citep{deng2025cinema}. BindWeave projects Qwen2.5-VL hidden states and combines them with T5 prompt features for cross-attention. A second cross-attention stream supplies CLIP image features, while VAE reference features and subject masks occupy padded conditioning slots \citep{li2026bindweave}. Both separate relational semantics from visual detail: their semantic outputs are feature sequences through which the generator associates subjects with instructions, and the VAE paths keep details lost to semantic compression.

OmniHuman-1.5 makes the intermediate decision readable. An Analyzer interprets the reference, speech, and optional instruction, and a Planner turns that analysis into shot-wise actions and expressions. The primary model conditions its multimodal diffusion network on the resulting reasoning text \citep{jiang2025omnihuman15}. Under Section~\ref{sec:boundary}'s inspectability rule, this readable schedule is upstream specification, even inside one product. Hidden-state interfaces communicate an assignment in the generator's feature space, while a readable plan exposes decisions for inspection before sampling.

Tier-3 renderers inherit the reference route's selective conditioning: semantic features associate instructions and subjects, while visual paths preserve the assigned appearance. Structural inputs add an editable specification of where entities are and what happens to them. The engine settles those events, and the renderer interprets the exported conditions and completes their unspecified detail. Moving a plan upstream therefore leaves a concrete understanding task at the rendering interface: execute the intended factor assignment at the precision that the specification supports.

\begin{runningexample}[breakable=false]{Preserve the event, complete the draft}
In the courtyard duel, each appearance reference must remain bound to its own projected body region. The upstream state places the red fighter on the ground at \texttt{0:04} and keeps him there. A coarse proxy can settle that event and body location accurately while providing only a rigid limb arrangement. The renderer should preserve the fall, contact, and continued down state while generating plausible articulation, clothing, and lighting within the specified constraints. Reusing an upright body from visual history would violate state authority, and reproducing the draft's stiff joints would misuse its precision.
\end{runningexample}

The same division applies to both tier-3 settings. Tier~3a receives a constructed sequence fixed before sampling, whereas tier~3b receives structural chunks from an evolving upstream state. In both, the specification remains authoritative over the factors it settles. Visual memory supplies continuity for appearance left open by the current structure, and must yield when an upstream edit changes an entity or event. Chapter~\ref{sec:streaming} develops that runtime problem. Here, condition understanding is assessed through correct factor transfer, appropriate completion of coarse detail, and obedience to current state.

\FloatBarrier
\subsection{Comparative evidence and design implications}
\label{sec:arch-compare}

Table~\ref{tab:evidence} separates three interface decisions. SolarRenderer's native reference path improves control and stability over its ControlNet alternative at slightly lower quality. BoxWorld's mask ablation supports explicit spatial assignment, and Code Video Model's equal-exposure early-versus-late comparison supports scheduling proxy access. These within-study results motivate treating the injection pathway, binding, and timing as separate choices. Broader comparisons appear in Table~\ref{tab:evidence-context}.

Three design choices follow. First, match the pathway to the supplied information: native reference paths read aligned proxy tokens, parallel control paths process heterogeneous buffers, and object lists benefit from entity-to-region binding. Second, state proxy precision, since root trajectories, articulated poses, low-poly surfaces, and material buffers authorize different completions even when all are encoded as video. Third, evaluate adherence alongside the freedom left to generation: reconstructing a proxy more literally can undermine execution of a coarse specification.

Interface comparisons should hold the upstream event and appearance request fixed while varying one choice, such as proxy granularity or spatial binding. Measure the affected factors: trajectories and contact events alongside natural articulation and correct identity. Streaming tests must also include state edits and the history available during generation. Chapter~\ref{sec:evaluation} develops this evaluation framework.

\begin{takeaway}[breakable=false]
\begin{itemize}[leftmargin=1.1em,itemsep=1pt,topsep=1pt]
 \item Injection makes a condition accessible, correspondence binds it to the intended output, and interpretation assigns its role and precision.
 \item Coarse structure should preserve upstream decisions while leaving placeholder articulation, shape, and appearance open to completion.
 \item Compare injection pathways, masks, and schedules through the factors they control, using within-study evidence and the same upstream specification.
\end{itemize}
\end{takeaway}

\section{Training and Data}
\label{sec:training}

Training a generative renderer means preserving externally specified content while completing unspecified details. A plausible continuation can still violate a trajectory, change who falls, or restore a removed entity, and a renderer that copies every placeholder detail of a crude proxy fails in the opposite direction. Training therefore has to teach both adherence and selectivity (Chapter~\ref{sec:architectures}).

\begin{figure}[t]
\centering
\includegraphics[width=\linewidth]{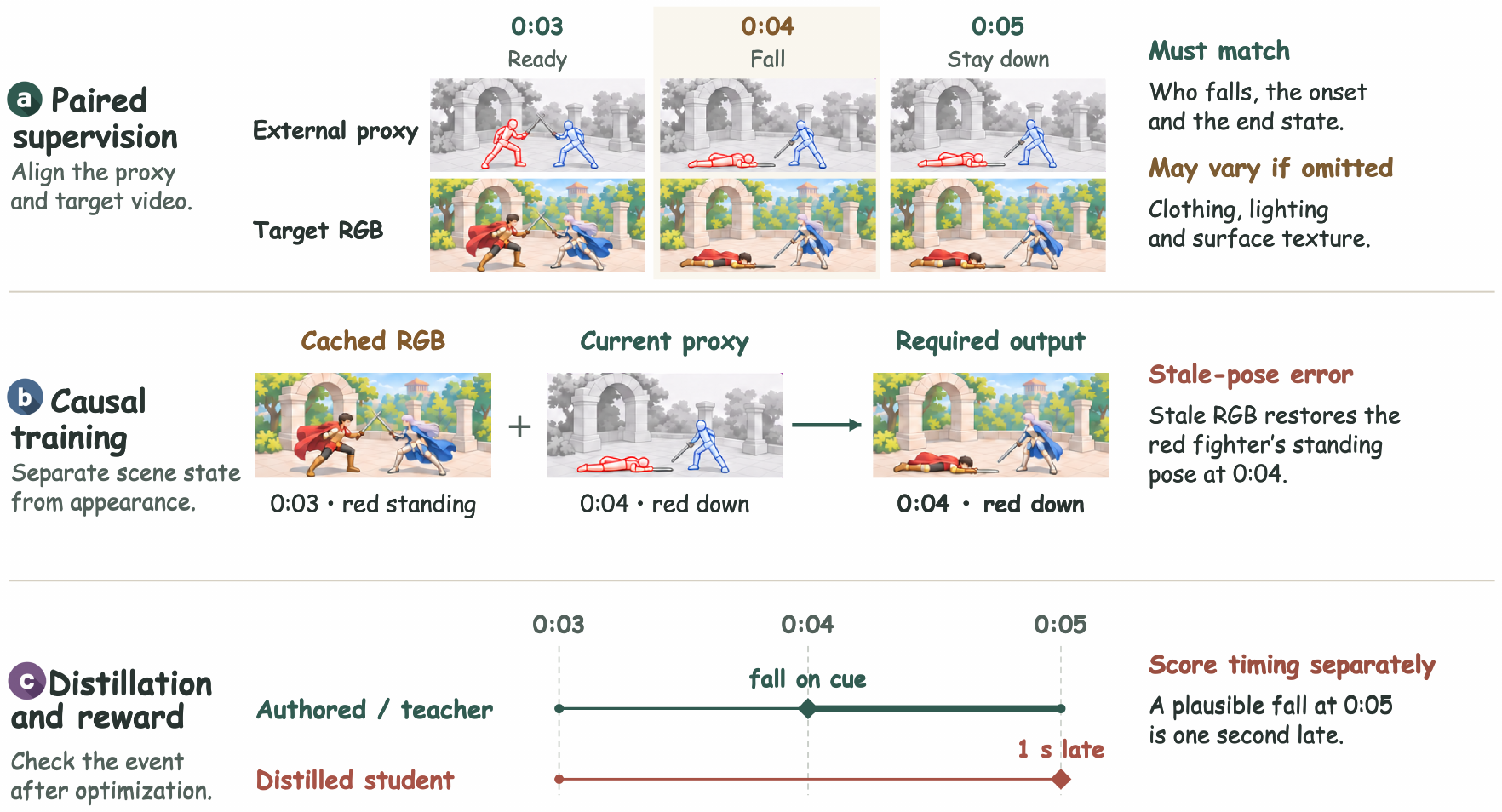}
\caption{\textbf{Training checks for the courtyard renderer.} The authored event requires the red fighter to fall at 0:04 and stay down through 0:05. (a) Paired supervision preserves the event while omitted appearance details vary. (b) Cached RGB supplies appearance cues, while the current proxy determines state. (c) A distilled or reward-tuned student can delay the fall to 0:05 and still score well on a visual-defect reward.}
\label{fig:pipeline}
\end{figure}

Data define condition--target relationships, adaptation teaches their semantics, and causal training maintains control under changing specifications and generated history. These requirements apply to fixed (tier~3a) and streamed (tier~3b) specifications. Distillation and reward feedback are optional paths whose effects on control need their own checks. World-model techniques enter here when they help execute an externally maintained state. Figure~\ref{fig:pipeline} illustrates the control checks on one authored event.

\subsection{Paired supervision and selective adherence}
\label{sec:data}
\label{sec:pairing}

To teach selective adherence, supervision has to reflect the coverage, precision, and authority of a specification (Section~\ref{sec:ladder}). Condition design determines which factors are supplied, pairing and augmentation vary incidental details while keeping specified geometry and timing, and role descriptions explain how to interpret the inputs. The contract in Equation~\eqref{eq:contract} supplies the evaluation criteria, while each system chooses its own training loss.

\paragraph{Where condition--target supervision comes from.}
\emph{Engine-recorded pairs} share a state and camera but cover only the captured engines, assets, and states: Matrix-Game~4.0 records 114k aligned low-poly/high-fidelity clips (1,712 hours) across four UE5 scenes \citep{zhang2026matrixgame4}. \emph{Estimated pairs}, such as AgentGarten's recovered depth and normals, broaden coverage but introduce perception errors and estimator-specific cues \citep{chi2026agentgarten}. Tier~2 refers to transferring a recording's motion at inference, not to training data.

\emph{Generated targets} pair authored proxies with another generator's outputs, as in StreamRender-H3 and EdenLive \citep{lu2026streamrender,huang2026edenlive}. GameWM pairs each interaction-cut proxy with multiple H3-rendered targets and character sheets to diversify visual realizations \citep{he2026gamewm}. Code World Model~2.0 (CWM~2.0) reconstructs gameplay to render matched coarse and fine proxies for the same RGB event \citep{wang2026cwm2}. Generated labels need a validity check: before reusing annotations after appearance edits, Fight World Model checks trajectories, event timing, and health, and re-annotates skill-effect edits that may change the interaction \citep{li2026fightwm}.

\emph{Alternative pairing strategies} move the supervision burden. Coarse-to-Real combines real video with synthetic coarse--fine pairs, and Proxy2World uses posed RGB-D video without authored proxy--RGB training pairs \citep{gomeznogales2026c2r,xu2026proxy2world}. Recent real-video proxy corpora scale editable 3D reconstructions directly from footage. ProxyVerse-15K uses harness distillation to pair 14,923 real clips (112.0 hours across driving, outdoor walking, and indoor egocentric domains, including 1,111 gold-refined test proxies) with object-editable 4D typed-primitive scenes \citep{gong2026proxyverse}. MAVEData-3K reconstructs 3,000 frame-aligned Blender white-box block-out--film pairs via metric observation, agentic modeling, and programmatic verification \citep{chang2026mave}. WorldPrism pairs 20k clips across 11 coarse proxy formats and 150 target styles so ContextRenderer's Cross-Representation Flow Alignment (CRFA) can connect proxy reconstruction and appearance variation through a shared target \citep{wang2026contextrenderer}. C2R\#, a pair-free variant of Coarse-to-Real, learns real-to-coarse prediction from aligned image pairs, then constructs pseudo-coarse controls for real videos \citep{gomeznogales2026pairfree}, which keeps paired supervision only at the image level. Code Video Model is a training-free alternative \citep{cvm2026codevideomodel}.

\paragraph{Teach what to preserve and what to complete.}
4Director pairs depth from recovered rigid-object motion with original video containing non-rigid dynamics \citep{cao2026fourdirector}. Its adapter follows rigid trajectories while the frozen prior supplies omitted limb motion, appearance, and lighting, and users edit object and camera trajectories at deployment. The prior's freedom covers only omitted detail, so explicitly specified joint poses or event times stay authoritative.

\paragraph{Match sources to supervision by alignment reliability.}
Reported corpus sizes differ in unit and construction: SolarRenderer combines eight sources (136k clips / 243 hours), while CWM~2.0 uses approximately 200 unique source hours before windowing (150 self-collected, 50 public) \citep{fang2026solarrenderer,wang2026cwm2}. SolarRenderer keeps WildWorld/OmniWorld clips only for first-frame appearance supervision because their structure is misaligned or incomplete, and CWM~2.0 likewise withholds unreliable public structure. SolarRenderer pre-binds input combinations and prompts during dataset construction: structure plus first frame (67.1\%), structure only (16.7\%), first frame only (13.2\%), and text only (2.9\%). Structurally paired sources also supply samples without structure, so missing structure is not tied to particular game styles. Fixed prompt--input assignments prevent random training-time structure dropout from leaving prompts that describe the omitted condition.

\paragraph{Preserve alignment, weaken irrelevant correlations.}
SolarRenderer checks temporal alignment by requiring motion cross-correlation to peak at zero offset, and spatial alignment by comparing target-edge recall for original versus horizontally mirrored conditions. It rejects information-poor coarse boxes in favor of grayscale depth truncated at 30\,m. In its half-resolution data ablation, alignment matters more than volume: mixing in misaligned WildWorld boxes lowers the structural score from 47.4 to 46.6, whereas keeping only one tenth of the data changes each reported metric by at most 0.2 \citep{fang2026solarrenderer}. SimPWM applies a similar alignment screen in robot manipulation, filtering DROID training pairs to episodes whose rule-based simulation agrees with the real video before fine-tuning MiniMax-H3 \citep{liao2026simpwm}.

Augmentations weaken irrelevant correlations but have to preserve authoritative geometry and timing. AgentGarten perturbs geometry and EdenLive rewrites appearance \citep{chi2026agentgarten,huang2026edenlive}. CWM~2.0 removes foreground masks from background depth/semantics and fills them from neighboring frames before inserting simplified dynamic primitives, suppressing appearance leakage from clothing/hair silhouettes \citep{wang2026cwm2}. C2R\# decodes coarse features to RGB and re-encodes them to restrict hidden target cues \citep{gomeznogales2026pairfree}.

Generated targets also need checks against their conditions. GameWM requires vision-language model (VLM) scores of at least 3 on every applicable axis: camera, motion, spatial relations, style, layout, and identity when a character sheet is supplied. Approximately 72\% of 1,414 recent verdicts pass, with exact engine sources outperforming estimated sources and sparse white-box models \citep{he2026gamewm}.

The reference lineage offers a brief contrast: same-source references correlate identity with pose and background. Phantom-Data's cross-context pairing improves Reward-TA and GPT-4o subject consistency while lowering DINO similarity, motivating joint evaluation of identity and contextual flexibility \citep{chen2025phantomdata}. Saber constructs augmented references dynamically from target videos, which avoids pre-collected R2V triplets but keeps same-source supervision \citep{zhou2025zeroshotr2v}.

\subsection{Adapting video priors to external specifications}
\label{sec:adaptation}

Adaptation has to teach proxy semantics without replacing visual priors with proxy artifacts. Updates range from control branches (FrameDiffuser), through control LoRA (SolarRenderer), to per-game backbone fine-tuning (Matrix-Game~4.0) \citep{beisswenger2025framediffuser,fang2026solarrenderer,zhang2026matrixgame4}. SolarRenderer separates control and acceleration adapters and freezes the control adapter during acceleration training, which keeps it reusable \citep{fang2026solarrenderer}. Matrix-Game~4.0's per-game fine-tuning shows that specialization works, but the number of updated parameters says little about adherence or transfer. Table~\ref{tab:training-control} compares supervision and control mechanisms, and Table~\ref{tab:archtrain} lists the training and runtime choices of causal and stateful renderers.

\paragraph{Caption hygiene must match training-time visibility.}
Beyond input-role semantics (Chapter~\ref{sec:architectures}), annotations should describe only what each training stage can see. CWM~2.0 uses whole-window captions for bidirectional training and for the teacher and fake-score models of distribution matching distillation (DMD), but strictly causal, chunk-timestamped action annotations for teacher forcing, Resampling Forcing, and the student, excluding future actions \citep{wang2026cwm2}. GameWM decodes per-second evidence tables from packed depth--semantics video (DUV) proxies, and a captioner returns JSON observations from which code renders caption text and timestamps \citep{he2026gamewm}. Whether captions should also follow the backbone's pretraining caption style remains open, since no study separates its effect from data quality and condition design.

\paragraph{Complete-clip training as a renderer and a teacher.}
\label{sec:bidirectional}
Complete-clip training coordinates appearance across a fixed specification and supplies a teacher for streamed generation, as in EdenLive and AgentGarten \citep{huang2026edenlive,chi2026agentgarten}. The same sequence recurs outside tier-3 rendering: SolarWM applies bidirectional adaptation, teacher-forced autoregressive initialization, and DMD across Wan2.2, LTX-2.5, and MiniMax-H3 backbones, and PAI-Actor distills a bidirectional 1080p character-replacement model into an autoregressive video-to-video student for longer clips \citep{huang2026solarwm,tang2026paiactor}. The stage is optional: BoxWorld starts from a causal generator and FrameDiffuser generates frame by frame \citep{wu2026boxworld,beisswenger2025framediffuser}. Chapter~\ref{sec:streaming} covers runtime and codecs.

\begin{table}[!htbp]
\centering\scriptsize
\caption{\textbf{Representative training regimes by supervision, factor split, and control mechanism.} Paired video marks whether the core structural-to-video step uses matched video pairs (\grmark\ matched engine/multi-source clips, \gropt\ recovered or predicted from real videos, \grcross\ unpaired trajectories in post-training). Factor icons follow Table~\ref{tab:factors}: plum for structure factors (\gri{geometry}\ geometry, \gri{motion}\ motion, \gri{camera}\ camera, \gri{events}\ events/state) and gold for appearance factors (\gri{look}\ look, \gri{style}\ style/lighting). Known limits: coverage restricted to captured games (Matrix-Game~4.0), qualitative bottleneck evidence (C2R\#), control gains that trade off with stability and first-frame preservation (SolarRenderer), and defect rewards that score only part of an authored scene (DreamTrue).}
\label{tab:training-control}
\setlength{\tabcolsep}{2.4pt}
\renewcommand{\arraystretch}{1.24}
\begin{tabularx}{\linewidth}{@{}L{22mm}L{24.5mm}c L{16mm}L{16.5mm}Y@{}}
\toprule
& & \multicolumn{1}{c}{\cmphead{Paired}} & \multicolumn{2}{c}{\cmphead{Factor split}} & \\
\cmidrule(lr){4-5}
\cmphead{Regime} & \cmphead{Example} & \cmphead{vid.} & \cmphead{Specified} & \cmphead{Left open} & \cmphead{Supervision \& control mechanism} \\
\midrule
\grtag{grplum}{Engine pairs} & \cmpmethod{Matrix-Game~4.0}{zhang2026matrixgame4} & \grmark & \gri{geometry}\gri{motion}\gri{events} & \gri{look}\gri{style} & Recorded low-poly$\rightarrow$HQ pairs; per-game FT, clean-history CF++, rollout distillation \\
\grtag{grblue}{Self-recovered} & \cmpmethod{4Director}{cao2026fourdirector} & \gropt & \gri{motion}\gri{camera} & \gri{look}\gri{style}\gri{motion}$^{a}$ & Recovered rigid-motion depth$\rightarrow$video; adapter on frozen prior (user paths at test) \\
\grtag{grteal}{Image bridge} & \cmpmethod{C2R\#}{gomeznogales2026pairfree} & \gropt & \gri{geometry}\gri{motion} & \gri{look}\gri{style} & Paired images train coarse predictor$\rightarrow$real video; RGB decode--re-encode bottleneck \\
\grtag{grgold}{Perturb + est.} & \cmpmethod{AgentGarten}{chi2026agentgarten} & \grmark & \gri{geometry} & \gri{look}\gri{style} & Sim./est.\ structure$\rightarrow$video; geom.\ perturb., aligned TF, history replay (shortcuts/drift) \\
\grtag{grplum}{Multi-source} & \cmpmethod{SolarRenderer}{fang2026solarrenderer} & \grmark & \gri{geometry}\gri{motion}\gri{camera} & \gri{look}\gri{style} & Multi-source proxies$\rightarrow$clips; alignment checks, structure-guided DM \\
\grtag{grcoral}{Unpaired RL} & \cmpmethod{DreamTrue}{li2026dreamtrue} & \grcross & \gri{motion} & \gri{events}\gri{look} & Rendered robot traj.\ + unpaired perturbed rollouts; defect-reward branch RL \\
\bottomrule
\end{tabularx}
\par\vspace{0.7mm}
{\raggedright\scriptsize $^{a}$Non-rigid motion remains open while rigid-object and camera paths are specified. FT = fine-tuning; CF++ = Causal Forcing++; TF = teacher forcing; DM = distribution matching.\par}
\end{table}

\begin{table}[tp]
\centering\footnotesize
\renewcommand{\yes}{\textcolor{grteal}{\ding{51}}}
\caption{\textbf{Training and runtime choices across causal and stateful renderers.} Symbols refer to the evaluated configuration. Table~\ref{tab:archtrain-detail} and Sections~\ref{sec:adaptation} and~\ref{sec:causal} give implementation details.}
\label{tab:archtrain}
\setlength{\tabcolsep}{3pt}
\renewcommand{\arraystretch}{1.14}
\begin{tabularx}{\linewidth}{@{}L{39mm}L{23mm}L{23mm}cY@{}}
\toprule
& \multicolumn{3}{c}{\cmphead{Training recipe}} & \cmphead{Runtime} \\
\cmidrule(lr){2-4}\cmidrule(l){5-5}
\cmphead{System} & \cmphead{Adaptation} & \cmphead{Temporal recipe} & \cmphead{Distill} & \cmphead{Visual history} \\
\midrule
\cmpgroup{5}{Offline baseline}
\cmpmethod{Code World Model}{chen2026cwm} & LoRA & Offline & \grcross & First frame \\
\cmpgroup{5}{Causal and sequential rendering}
\cmpmethod{FrameDiffuser}{beisswenger2025framediffuser} & Control + LoRA & SC & \grcross & Previous frame \\
\cmpmethod{RealWonder}{liu2026realwonder} & LoRA & AR & \grmark & First frame + sim.\ state \\
\cmpmethod{AlayaRenderer-Flash}{lin2026alayaflash} & Full DiT + codecs & AR & \grmark & Tiered history \\
\cmpmethod{Closing the Loop}{ma2026closingloop} & Training-free & SF (base) & \grmark & Pose-retrieved KV \\
\cmpmethod{Magpie}{zhan2026magpie} & \grnr & AR & \grmark & FOV + recent \\
\cmpmethod{Programmable WM}{huang2026pwm} & Control branch & AR & \grnr & Spatial + anchor \\
\cmpmethod{AgentGarten}{chi2026agentgarten} & Generation tower & TF & \grmark & Bounded KV \\
\cmpmethod{EdenLive}{huang2026edenlive} & Generator & TF & \grmark & Sink + rolling \\
\cmpmethod{SolarRenderer (causal)}{fang2026solarrenderer} & LoRA & TF & \grmark & Window KV \\
\cmpmethod{Matrix-Game 4.0}{zhang2026matrixgame4} & Full model & CF++ & \grmark & Retrieved + recent \\
\cmpmethod{UniWorld}{zhang2026uniworld} & ControlNet-Union & Noise-aligned win. & \grmark & Committed window latents \\
\cmpmethod{BoxWorld}{wu2026boxworld} & Module + LoRA & DF $\rightarrow$ TF & \grmark & LongLive history \\
\cmpmethod{Wizard}{wu2026wizard} & DiT & TF & \grmark & Identity-masked KV \\
\cmpmethod{GSExplorer}{yu2026gsexplorer} & Adapter + DiT & Step-AR & \grcross & Updated 3DGS scene \\
\cmpmethod{StreamRender-H3}{lu2026streamrender} & Fine-tuning & TF $\rightarrow$ RF & \grmark & Sink + recent \\
\cmpmethod{Streaming CWM}{liao2026streamingcwm} & LoRA & DF & \grmark & Window KV \\
\cmpmethod{GameWM}{he2026gamewm} & LoRA / full FT & TF AnyFlow & \grmark & Anchor + sheet + 5-chunk KV \\
\cmpmethod{Code World Model 2.0}{wang2026cwm2} & GFT (full) & ProForcing (TF$\rightarrow$RF) & \grmark & Anchor sink + sliding KV \\
\cmpmethod{ContextRenderer}{wang2026contextrenderer} & DCL + CRFA & Chunk-AR & \grcross & Anchor + recurrent compress. \\
\cmpmethod{M2R}{shin2026m2r} & Video-tower FT & CF++ $\rightarrow$ SF & \grmark & Sink + 1-chunk window + mesh-surface KV \\
\cmpmethod{MemoRenderer}{lin2026memorenderer} & Fine-tuning & TF $\rightarrow$ SGF & \grmark & Sink + instance KV bank (geometry retrieval) \\
\cmpgroup{5}{Learned-state renderers (boundary cases)}
\cmpmethod{DeXplicit}{lee2026dexplicit} & Renderer + dyn. & Causal block & \grmark & Transported 3D + history \\
\cmpmethod{PlayGen2}{zhang2026playgen2} & From scratch & Mixed history & \grcross & Four RGB frames \\
\bottomrule
\end{tabularx}
\par\vspace{0.7mm}
{\raggedright\scriptsize Distill records an explicit few-step distillation stage (\grmark\ reported; \grcross\ absent; NR not reported). TF = teacher forcing; DF = Diffusion Forcing; DCL = Dynamic-Context Learning; CRFA = Cross-Representation Flow Alignment; RF = Resampling Forcing; CF++ = Causal Forcing++ \citep{zhu2026causalforcing}; SC = self-conditioning; SF = Self Forcing; SGF = Self-Gradient Forcing; GFT = Guidance-Free Training; AR = autoregressive; KV = key--value cache; FOV = field of view.\par}
\end{table}

\subsection{Causal training under changing specifications}
\label{sec:causal}

With streamed input, future structure is unavailable, and causal masking alone does not make the current specification override contradictory history: a stable rollout can still depict the wrong state. Training therefore aligns the current conditions and exposes the model to realistic history.

\paragraph{Clean history, noisy current chunk, clean current proxy.}
EdenLive and AgentGarten train with clean and noisy copies: a noisy chunk attends to clean preceding chunks and itself, but not its clean target or future chunks \citep{huang2026edenlive,chi2026agentgarten}. Each copy carries aligned conditions, and the current proxy stays clean and visible \citep{chi2026agentgarten}. The renderer thus learns to denoise uncertain RGB under an authoritative current proxy.

\paragraph{Exposure to imperfect history.}
Teacher forcing trains on perfect history, so the model never sees its own inference errors. BoxWorld uses Diffusion Forcing during grounding, StreamRender-H3 resamples history, and Programmable World Model corrupts or drops history features \citep{wu2026boxworld,lu2026streamrender,huang2026pwm}. FrameDiffuser reports a 5.87\,dB PSNR improvement from self-conditioning with noise injection \citep{beisswenger2025framediffuser}. Responsiveness to changed conditions needs a separate intervention test (Section~\ref{sec:diagnostics}).

\paragraph{Match the history available at deployment.}
Training should reproduce the deployed history's contents, visibility, and relative-position range. Matrix-Game~4.0 excludes control when caching completed chunks, limiting direct reuse of obsolete proxies \citep{zhang2026matrixgame4}, although old state can persist in the generated RGB. EdenLive, Streaming CWM, and StreamRender-H3 bound or reposition history \citep{huang2026edenlive,liao2026streamingcwm,lu2026streamrender}, defining the learner's context distribution. Section~\ref{sec:memory} covers cache construction and runtime trade-offs.

\subsection{Few-step distillation without eroding control}
\label{sec:distillation}

Few-step distribution matching need not preserve trajectories, layouts, or event timing: MotionEcho identifies motion-control degradation, and SolarRenderer reports shifts when generic acceleration and control adapters are composed \citep{rong2025motionecho,fang2026solarrenderer}, so acceleration needs control-specific supervision and evaluation.

\paragraph{Make the teacher emphasize the controlled factors.}
The teacher signal has to make condition dependence explicit. SolarRenderer does so with structure-guided distribution matching, extrapolating a teacher prediction with and without the structural condition,
\begin{equation}
\hat z_0^w = \hat z_0(\mathcal{C}) + (w-1)\bigl(\hat z_0(\mathcal{C})-\hat z_0(\mathcal{C}_\emptyset)\bigr),
\end{equation}
where $\mathcal{C}_\emptyset$ omits structure. Starting from DMAD's pretrained four-step LoRA, ordinary matching lowers overall Elo from 1024 to 820, whereas structure guidance at $w=1.5$ reaches 1156 \citep{fang2026solarrenderer}. StreamRender-H3 likewise emphasizes semantic-video guidance \citep{lu2026streamrender}. CWM~2.0 uses Guidance-Free Training during bidirectional training to sharpen proxy adherence without inference-time classifier-free guidance \citep{wang2026cwm2}.

\paragraph{Distillation recipes differ in how they expose errors.}
Self-Forcing-style DMD exposes students to their own rollouts, as in BoxWorld and EdenLive \citep{huang2025selfforcing,wu2026boxworld,huang2026edenlive}. Mask Forcing perturbs the rollout itself: random spatial and temporal masks place cleaner tokens among noisy rollout inputs, so that DMD also supervises teacher modes the student has not yet covered \citep{zhao2026maskforcing}. AnyFlow distills flow-map transitions over arbitrary intervals and simulates Euler rollouts on-policy, addressing both few-step discretization error and causal exposure bias \citep{gu2026anyflow}. GameWM uses Self-Gradient Forcing after teacher-forced AnyFlow causal initialization \citep{li2026forgewm,he2026gamewm}, and CWM~2.0's ProForcing moves from Resampling-Forcing DMD to continuous long-rollout Self-Forcing DMD \citep{wang2026cwm2}. AgentGarten adds exact history replay and adversarial supervision, whereas AlayaRenderer-Flash uses progressive reduction and mean-flow refinement after DMD instability \citep{chi2026agentgarten,lin2026alayaflash}. As a boundary case, PhysOPSD uses executable simulation code only as training-time privileged context, so its text-conditioned student does not need code at inference \citep{chen2026physopsd}. Table~\ref{tab:archtrain-detail} records the variants, which lack a shared control protocol. Rollouts address the history distribution, while condition-aware teachers address what the student should preserve.

SolarRenderer's guided post-training improves control and quality but reduces stability and first-frame preservation \citep{fang2026solarrenderer}. GameWM reports that smaller four-step causal students can preserve character appearance while losing fine event timing \citep{he2026gamewm}. Condition fidelity and temporal fidelity therefore need separate scores beyond total quality and speed.

\subsection{Post-training for condition fidelity}
\label{sec:posttrain}

This section covers task-reward optimization of the renderer itself, as distinct from guided distillation, adversarial critics, and training a policy or coding agent that uses the renderer.

DreamTrue renders robot trajectories into RGB, depth, and masks, with gripper and camera cues \citep{li2026dreamtrue}. After supervised training, it perturbs trajectories to obtain counterfactual conditions without paired futures. Defect rewards assess embodiment, object consistency, and interaction, and recorded actions also receive PSNR rewards. GDPO combines the advantages, and DiffusionNFT updates the DiT and VACE LoRA branches. Interaction defects fall from 48.12\% to 6.25\% while counterfactual action following is preserved \citep{li2026dreamtrue}. Because robot motion is specified while object responses are predicted, these rewards score only part of an authored scene.

CamVerse uses geometry-reward GRPO for camera control, and ID-Crafter combines subject fidelity with aesthetic and naturalness rewards \citep{wang2025camverse,pan2025idcrafter}. Their different targets motivate stating what each reward measures, what it updates, and what it leaves unchecked.

For authored proxies, RGB similarity can reward unwanted coarse appearance, and identity similarity alone can favor static copying. Reward feedback therefore needs changed-condition tests and independent adherence and leakage checks (Chapter~\ref{sec:evaluation}).

\begin{runningexample}[breakable=false]{Training supervision for the 0:04 knockdown}
Across the training stages in Figure~\ref{fig:pipeline}, the courtyard knockdown requires four distinct safeguards. Paired data and appearance-perturbing augmentations hold the \texttt{0:04} fall and floor contact fixed while varying costume texture and lighting so the model does not copy flat proxy shading (Section~\ref{sec:pairing}). Causal training pairs clean knockdown proxies with imperfect standing-fighter history so cached RGB frames do not keep the red fighter upright (Section~\ref{sec:causal}). Few-step distillation supplies structure-guided teacher signals so step compression does not blur hit timing (Section~\ref{sec:distillation}). Post-training rewards also check the authored schedule, since visual plausibility alone would reward a smooth fall delayed by one second to \texttt{0:05} (Section~\ref{sec:posttrain}).
\end{runningexample}

\subsection{Data and optimization limitations}
\label{sec:train-limits}

\paragraph{Coverage and train--test separation.}
Diverse scenes need not cover interventions such as entity removal, state reversal, or identity changes, so data checks should report appearance diversity, state/event combinations, and condition provenance separately. For estimated or pseudo-paired data, related clips and generated variants should remain within one split, with assets, trajectories, engines, or representations held out according to the claimed transfer. Existing safeguards include Matrix-Game~4.0's splits by complete capture session or multi-machine collection batch, as well as CWM~2.0's cross-source deduplication of the same game world and recording splits (also by scene/map where identifiable), which keep overlapping windows and coarse/fine variants together \citep{wang2026cwm2,zhang2026matrixgame4}.

\paragraph{What the evidence establishes.}
C2R\#'s bottleneck evidence is qualitative, FrameDiffuser's PSNR measures reconstruction, and SolarRenderer's Elo aggregates preferences, so none isolates selective adherence across factors. End-to-end recipe comparisons leave component attribution open. Natural completion can also conflict with execution: C2R\# reports smoothing or retiming abrupt controls \citep{gomeznogales2026pairfree}.

\paragraph{Connect training claims to evaluation.}
The protocol in Section~\ref{sec:protocol} supplies a distinct check for each training choice. Pairing and augmentation require adherence and leakage measurements, history training requires valid state interventions and transition-lag tests, distillation requires before/after factor scores on matched inputs, and reward feedback requires adherence checks independent of the optimized scorer. Generalization claims also need condition sources or representations disjoint from training, and every check should report visual quality and temporal stability.

\begin{takeaway}
\begin{itemize}[leftmargin=1.1em,itemsep=1pt,topsep=2pt]
  \item Data must preserve specified geometry and timing while weakening correlations with irrelevant details of the reference or proxy.
  \item Streamed specifications require training with aligned current conditions and imperfect history that does not override the external state.
  \item Acceleration and reward feedback must be checked for control erosion and side effects, not only for quality or speed gains.
\end{itemize}
\end{takeaway}

\section{Streaming and Interaction}
\label{sec:streaming}

Bidirectional diffusion models denoise an entire clip before emitting its first frame, which rules out live control. Tier-3b renderers instead execute Equation~\eqref{eq:renderer} online as structural chunks arrive from an evolving external state, building on causal streaming techniques first developed for text- and reference-driven generation at tiers~0--2 \citep{yin2025causvid,huang2025selfforcing,yang2025longlive,zhang2026vidus1}. Because the upstream engine or simulator already maintains geometry, physics, and persistent state, a tier-3b renderer does not have to memorize the world. It has to sustain appearance continuity, low input-to-photon latency, and strict adherence to state changes, which the sections below trace through streaming schedules, visual memory, decoding, serving, and interventions.

\subsection{Generation granularity and streaming schedules}
\label{sec:granularity}

\paragraph{Chunk granularity.}
Streaming renderers generate one latent frame or a short chunk per update. Matrix-Game~4.0 denoises a single latent frame (four video frames) per call \citep{zhang2026matrixgame4}, matching frame-level autoregressive designs at tiers~0--2 such as LongLive and FastFrames \citep{yang2025longlive,chou2026fastframes}. EdenLive uses chunks of three latent frames \citep{huang2026edenlive}, AlayaRenderer-Flash and AgentGarten use four \citep{lin2026alayaflash,chi2026agentgarten}, Magpie and Streaming CWM use five (20 and 17 video frames) \citep{zhan2026magpie,liao2026streamingcwm}, and SolarRenderer's causal variant uses at most five \citep{fang2026solarrenderer}. StreamRender-H3 generates two scheduling units of one or two latent frames with bidirectional attention inside each unit \citep{lu2026streamrender}. Programmable World Model denoises bidirectionally within chunks and propagates causally across boundaries \citep{huang2026pwm}, whereas FrameDiffuser and BoxWorld step per frame \citep{beisswenger2025framediffuser,wu2026boxworld}. Granularity sets a three-way trade-off: shorter chunks lower the floor on input-to-photon latency but expose less per-call parallelism (raising GPU launch overhead, as Matrix-Game~4.0 profiles) and need more autoregressive transitions over a fixed horizon, which EdenLive notes widens the drift window \citep{huang2026edenlive}.

\begin{figure}[t]
\centering
\includegraphics[width=\linewidth]{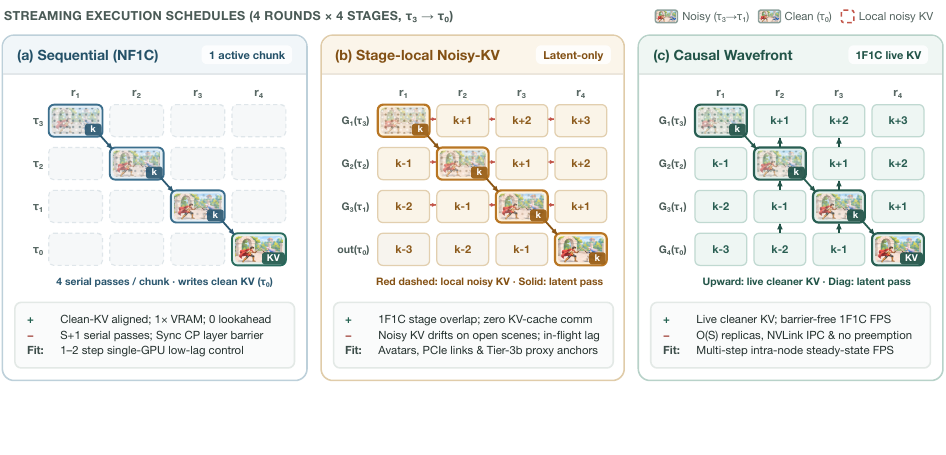}
\caption{\textbf{Three streaming execution schedules} on a shared four-round by four-stage schematic ($\tau_3\!\to\!\tau_0$; teal marks chunk $k$). Sequential chunk-wise generation completes one chunk per round and writes clean KV, stage-local pipelines overlap chunks while keeping same-timestep noisy KV local and passing only latents, and causal wavefront schedules read live KV from cleaner predecessors. Footers summarize input admission and deployment costs.}
\label{fig:streaming-paradigms}
\end{figure}

\paragraph{Three streaming execution schedules.}
Given the chunk size and denoising step count $N$, the schedule determines which chunks run concurrently and which history they read (Figure~\ref{fig:streaming-paradigms}). The three designs differ in cache contents, inter-device traffic, and the number of chunks in flight under live control.
\begin{itemize}
  \item \textbf{Sequential chunk-wise generation.} Complete one chunk before starting the next. Implementations such as Self Forcing, Causal Forcing/++, and LongLive-2.0 run $N$ denoising passes and a clean-context pass to write KV for future chunks, showing that clean-KV sequential rollouts can remain stable over minutes without a noisy multi-chunk window \citep{huang2025selfforcing,zhu2026causalforcing,zhao2026causalforcingpp,chen2026longlive2}. Keeping one active chunk avoids pipeline-fill lookahead and permits a single-device $1\times$-weight implementation, as in Matrix-Game~4.0 \citep{zhang2026matrixgame4}. Its main overhead is the extra clean-context pass---reducible by lighter cache updates or, as in Code World Model~2.0 (CWM~2.0), by fusing the write into the next chunk's computation \citep{wang2026cwm2}---together with per-layer collective barriers when sharding a single chunk across GPUs.
  \item \textbf{Stage-local noisy-KV pipelines.} Assign consecutive denoising steps to different devices so that multiple chunks advance concurrently while passing only latents downstream, as in Live Avatar's Timestep-forcing Pipeline Parallelism (TPP), StreamDiffusionV2, and Block Cascading \citep{huang2025liveavatar,feng2026streamdiffusionv2,bandyopadhyay2025blockcascading}. Limiting inter-device traffic to latents avoids KV-cache communication and yields long-rollout stability in portrait- and audio-conditioned avatars with a largely fixed subject and background \citep{huang2025liveavatar}. On more varied open-ended scenes, stage-local noisy caches are prone to drift and require stronger anchoring---such as tier-3b external proxies---or auxiliary cache correction, while responsiveness to fresh input remains bounded by the chunks already in flight.
  \item \textbf{Causal wavefront schedules.} Stagger denoising across chunks, as in joint-window approaches such as Rolling Forcing \citep{liu2025rollingforcing}, and enforce a chunk-causal dependency so noisier chunks read live KV from cleaner predecessors. Wave Forcing emits one output chunk per round after pipeline fill to maximize steady-state multi-GPU throughput without KV-refining patches, but requires weight replicas, live KV transfers, and an in-flight chunk window that does not yet resolve low-lag live action preemption \citep{jin2026waveforcing}. Section~\ref{sec:systems} compares how these schedules trade off steady-state FPS against interactive responsiveness across GPUs.
\end{itemize}

\subsection{Visual memory}
\label{sec:memory}

The renderer's memory $m_k$ preserves visual appearance across chunks, whereas what exists is decided upstream. Four runtime mechanisms recur, often in combination.
\begin{itemize}
  \item \textbf{Sink plus rolling window and position remapping.} An opening frame or chunk is pinned as an attention sink while recent latents occupy a fixed-capacity window: Wizard keeps one sink and 20 recent latent frames \citep{wu2026wizard}, EdenLive reserves a fixed number of sink frames within a fixed-size cache \citep{huang2026edenlive}, StreamRender-H3 follows LynnReal-Omni's sink-plus-window layout \citep{lu2026streamrender,mao2026lynnreal}, SolarRenderer's causal variant uses a bounded window \citep{fang2026solarrenderer}, and LongLive pairs a frame-level sink with short-window attention \citep{yang2025longlive}. As old frames are evicted, systems bound relative rotary positions via ring KV buffers (Matrix-Game~4.0 \citep{zhang2026matrixgame4}) or explicit RoPE repositioning (Vidu~S1 \citep{zhang2026vidus1}) so long rollouts stay within the position range seen during causal training (Section~\ref{sec:causal}).
  \item \textbf{Multi-level compression and noise-asymmetric caches.} Recent context stays at full resolution while older context is packed more coarsely. AlayaRenderer-Flash maintains three compression levels plus a first-frame anchor \citep{lin2026alayaflash}, and Programmable World Model separates recent, mid-range, and long-range memory \citep{huang2026pwm}, following frame-packing designs \citep{zhang2025framepack,yuan2026helios}. ContextRenderer pairs a first-frame anchor with Recurrent History Compression, which compresses older observations more strongly than recent chunks within a fixed token budget, for minute-long rollouts under changing prompts and subject references \citep{wang2026contextrenderer}. Vidu~S1 and S2 instead separate history by noise level through TwinCache: intermediate backbone steps read a higher-noise cache that propagates coarse motion without amplifying high-frequency artifacts, whereas the final step---or Vidu~S2's one-step 720p Refiner---reads a clean or low-noise cache with persistent references to restore sharp identity details \citep{zhang2026vidus1,zhang2026vidus2}.
  \item \textbf{Geometry- and content-indexed retrieval.} Past observations are retrieved selectively: Matrix-Game~4.0 selects up to three spatial-memory frames by camera pose \citep{zhang2026matrixgame4}, Magpie retrieves by frustum overlap following Context-as-Memory \citep{zhan2026magpie,yu2025contextmemory}, SolarWM H3 + Memory reads the five camera-closest stored latents through an adapter LoRA that composes with the distilled backbone without re-distillation \citep{zhang2026solarwmmemory}, and Programmable World Model reprojects world-space memory \citep{huang2026pwm,mallya2020wcvid2vid}. MemoRenderer matches patches through engine-rendered world and instance-level canonical coordinate maps and stores clean KV of finished chunks in a bounded bank organized by instance, so the bank grows with surface coverage, not video length \citep{lin2026memorenderer}. M2R also stores the renderer's own KV per surface, but on mesh cells defined in each object's frame, so remembered appearance moves with the object; each new token reads at most two tokens from this memory besides its recent window, and peak memory stays below 45\,GiB over an 8{,}001-frame rollout \citep{shin2026m2r}. Eidetic CWM keeps its store outside the renderer: it lifts generated frames into a 3D Gaussian map registered to the executable proxy and renders that map as an appearance reference for later windows along a fixed camera route \citep{tian2026eideticcwm}. LongLive-RAG treats self-generated latents as content-addressable memory trained with a temporal-delta objective to counter irreversible sliding-window drift \citep{hu2026longliverag}.
  \item \textbf{Persistent condition caches and mid-stream recaching.} Static text and reference keys are encoded once: Matrix-Game~4.0 recomputes text KV only when dynamic captions change \citep{zhang2026matrixgame4}, StreamRender-H3 caches the text--reference--sink prefix \citep{lu2026streamrender}, and AlayaRenderer-Flash injects a persistent prompt sink into every self-attention layer \citep{lin2026alayaflash}. When textual or visual instructions change mid-stream, LongLive refreshes cached states under the new prompt via KV-recache \citep{yang2025longlive}, Block Cascading avoids the $\sim$200\,ms recaching stall through cascaded transitions \citep{bandyopadhyay2025blockcascading}, and Vidu~S2 leaves transient reference updates (such as putting on or removing accessories) uncached outside the segment they apply to \citep{zhang2026vidus2}.
\end{itemize}

\paragraph{Memory against the current proxy.}
Training with imperfect or resampled history addresses the context-distribution mismatch analyzed in Section~\ref{sec:causal}. At runtime, the complementary problem is to keep cached tokens from overriding an updated external state when an entity is removed or transformed. Matrix-Game~4.0 re-runs each completed chunk at zero noise without structural control to populate its clean KV cache \citep{zhang2026matrixgame4}, which keeps obsolete proxy channels out of the cache, although old state cues can still persist in cached RGB pixels. Wizard masks cached tokens of superseded character identities \citep{wu2026wizard}. MemoRenderer likewise writes its bank from a clean forward pass, and its CodeMemBench scores consistency only for attributes that should persist and scores attributes a program changes against the updated state \citep{lin2026memorenderer}. Even so, Wizard notes gradual proxy--video divergence over long rollouts \citep{wu2026wizard}, SolarRenderer observes causal color drift \citep{fang2026solarrenderer}, and Reference Forcing shows that rolling KV caches distilled over short windows drift unless region-guided attention re-anchors entities to initial references \citep{zhao2026referenceforcing}.

\begin{insight}[breakable=false]{Visual memory is not world state, and should be indexed by it}
The external system knows which entities exist, where they are, and which identity each carries, while the renderer knows what each looks like. Most current memories are indexed by time (sinks, windows) or by camera pose and visual similarity (retrieval). A renderer whose appearance memory is keyed by the external system's entity identities, as Programmable World Model's identity slots and Wizard's slot-coded skeletons begin to do, could retrieve the right appearance when an entity reappears and drop it when the entity is destroyed, so stale pixels would not override current control. Three recent systems key appearance memory this way. Mallea keeps a texture store outside the renderer, indexed by the coding agent's white-box object identities, and invalidates regions affected by material or damage edits \citep{liu2026mallea}. MemoRenderer keeps the renderer's own clean KV in a bank indexed by engine instance and canonical surface cell \citep{lin2026memorenderer}, and M2R keeps it on mesh surface cells that move with each object \citep{shin2026m2r}. MemoRenderer and M2R report quantitative gains (M2R's object permanence on HSSD homes is 91.5, against 34.7 for AgentGarten), but none of the three describes dropping a destroyed entity's memory.
\end{insight}

\subsection{From streaming codecs to decoder-free pixel rendering}
\label{sec:codecs}

\paragraph{Causal and lightweight streaming codecs.}
Once denoising takes one to four steps, 3D video VAEs dominate memory and runtime. Matrix-Game~4.0 replaces the Wan decoder with TAEHV \citep{zhang2026matrixgame4,bohan2025taehv}, EdenLive and Magpie adopt LightTAE \citep{huang2026edenlive,zhan2026magpie}, and M2R trains a decoder in the Wan2.2 latent space that raises its rate from 19.2 to 41.1\,FPS \citep{shin2026m2r}. AlayaRenderer-Flash distills both a tiny temporal decoder and a shared tiny G-buffer encoder that replaces five VAE passes, lifting throughput from 6.30 to 31.54\,FPS and cutting peak memory from 22.6 to 16.2\,GB \citep{lin2026alayaflash}. SolarRenderer uses a training-free streaming H3 decoder that needs no future latents \citep{fang2026solarrenderer,chen2026h3vae}, and CWM~2.0 pairs a lightweight tiny autoencoder (TAE) for online proxy packets with a tensor-parallel causal RGB decoder, trimming its 768p chunk period from 1770 to 1410\,ms before DiT optimizations \citep{wang2026cwm2}. Aggressive decoder compression can hurt detail: StreamRender-H3 found that a tiny decoder reached only 27\,dB PSNR against the full H3 VAE with visible grass and road flicker, and instead pruned a 1.62B-parameter causal decoder (24 of 36 layers) that decodes two latent frames in 23.8\,ms at 720p on one GB200 \citep{lu2026streamrender}. Vidu~S2 keeps its causal backbone at low resolution and applies a single-step latent super-resolution Refiner to sustain 25--42\,FPS at 720p \citep{zhang2026vidus2}. Across chunk boundaries, AlayaRenderer-Flash carries temporal encoder/decoder features and Magpie inserts inter-chunk bridges to preserve causal continuity \citep{lin2026alayaflash,zhan2026magpie}.

\paragraph{Eliminating the VAE bottleneck.}
FastFrames reports that VAE decoding and KV-cache updates together account for more than half of a profiled autoregressive inference path, and reduces the model-side latency to 36\,ms per generation unit for its 1.3B text-to-video configuration on one B200 \citep{chou2026fastframes}. Temporal $4\times$ VAE compression also bundles multiple frames per latent, so actions and frame-aligned proxies wait for a multi-frame block. Two lines of work remove the VAE decoder or the whole autoencoder. First, pretrained latent DiTs can be lifted to predict pixels directly. Decoding Without a Decoder (DWD) keeps the original denoising head to preserve the sampling trajectory while fine-tuning only the last few DiT blocks with a linear pixel head at the final step, which removes the decoder and reduces Wan video warping error by 23\% \citep{chen2026dwd}. Back to Pixels (PixVid) replaces the Wan2.1 decoder with a lightweight convolutional head that generates every frame directly in pixel space, doubling spatial resolution at the same per-frame token count, improving depth-conditioned alignment under fast motion, and letting each action take effect on the next frame \citep{song2026pixvid}. Second, native latent-free video Transformers---including JVT and U-JiT \citep{zhou2026jvt,vallaeys2026ujit}, extending pixel-space image generators \citep{chen2025pixelflow,wang2025pixnerd,li2025jit,yu2026pixeldit}---train end to end on large pixel patches without a pretrained VAE and support pixel-aligned geometric channels such as RGB plus disparity \citep{zhou2026jvt}. For tier-3b renderers, removing temporal VAE packing and heavy 3D decoding reduces both the decoding time and the chunk-duration latency floor.

\subsection{Latency, throughput, and playout continuity}
\label{sec:latency}

\begin{figure}[t]
\centering
\includegraphics{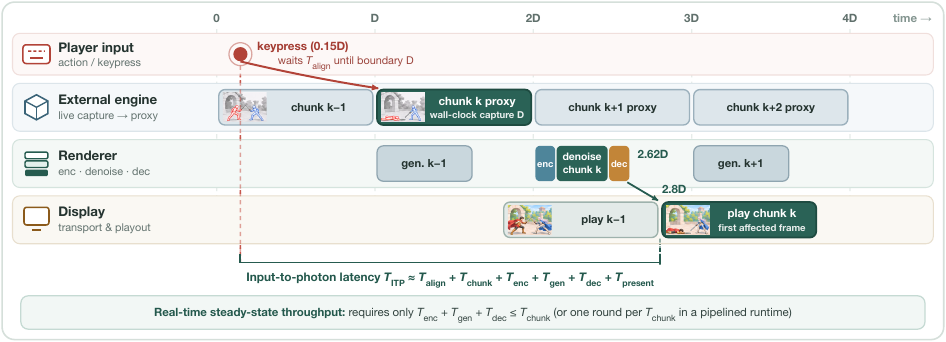}
\caption{\textbf{Schematic input-to-photon timeline for chunked causal rendering} (not drawn to scale; $D$ is the chunk duration $T_{\mathrm{chunk}}$). A keypress at $0.15D$ waits for the next chunk boundary; although engine rasterization takes only milliseconds per frame, collecting chunk $k$'s live proxy frames spans $D$ in wall-clock time ($D$ to $2D$) because future player inputs cannot be simulated ahead of playback. Encoding, denoising, and decoding then finish within $D$ (at $2.62D$) to sustain real-time throughput ($T_{\mathrm{enc}}+T_{\mathrm{gen}}+T_{\mathrm{dec}}\le T_{\mathrm{chunk}}$), and presentation completes at $2.8D$, so $T_{\mathrm{ITP}}$ spans the whole chain.}
\label{fig:latency}
\end{figure}

\paragraph{Throughput versus input-to-photon latency.}
\emph{Steady-state throughput} measures how many frames per second a pipeline emits once full, and \emph{input-to-photon latency} ($T_{\mathrm{ITP}}$) measures the wall-clock delay from a user or agent action to the first displayed pixel reflecting that action. A renderer sustaining 60\,FPS can still take over a second to react. For a chunked causal renderer generating $L$-frame chunks at playback rate $r$ ($T_{\mathrm{chunk}}=L/r$),
\begin{equation}
  T_{\mathrm{ITP}} \;\approx\; T_{\mathrm{align}} + T_{\mathrm{chunk}} + T_{\mathrm{enc}} + T_{\mathrm{gen}} + T_{\mathrm{dec}} + T_{\mathrm{present}},
  \label{eq:latency}
\end{equation}
where $T_{\mathrm{align}}\in[0,T_{\mathrm{chunk}})$ waits for the next chunk boundary, $T_{\mathrm{chunk}}$ collects the chunk's live proxy frames from the engine, and $T_{\mathrm{enc}}$, $T_{\mathrm{gen}}$, $T_{\mathrm{dec}}$, and $T_{\mathrm{present}}$ cover condition encoding, denoising, decoding, and transport/display (Figure~\ref{fig:latency}). Sustaining real-time playback without stalls requires only per-chunk processing to beat the playback clock ($T_{\mathrm{enc}}+T_{\mathrm{gen}}+T_{\mathrm{dec}}\le T_{\mathrm{chunk}}$, or one round per $T_{\mathrm{chunk}}$ in a pipelined runtime), whereas $T_{\mathrm{ITP}}$ sums the entire chain and is lower-bounded by $T_{\mathrm{chunk}}$ whenever the engine cannot simulate future player inputs ahead of time.

Reported systems illustrate this gap (Table~\ref{tab:efficiency}). Magpie sustains 32.2\,FPS compute throughput on one H100, yet recording a 20-frame clay chunk at 24\,FPS already takes 0.83\,s, yielding $\approx$1.55\,s end-to-end response \citep{zhan2026magpie}, and EdenLive's one-chunk lookahead incurs roughly two chunk durations plus transmission \citep{huang2026edenlive}. With the unit shrunk to four video frames (one latent), Matrix-Game~4.0's cumulative optimizations reach 83.4\,FPS and 112\,ms keypress-to-frame latency with one denoising step on one RTX~5090. Within that ablation, adding fused kernels to the one-step configuration cuts latency from 367 to 121\,ms while raising throughput only from 57.7 to 65.8\,FPS \citep{zhang2026matrixgame4}. Framewise FastFrames reaches 36\,ms per frame (28 responses/s) at 1.3B on one B200 and 45\,ms (22 responses/s) at 14B on eight B200s \citep{chou2026fastframes}. Measurement boundaries matter equally. SolarWM H3 Realtime lowers backend action-to-frame time from 6.90 to 0.58\,s at 24.38\,FPS with a streaming H3 decoder, while its browser loop measures 1.15\,s median keypress-to-frame latency \citep{du2026solarwmrealtime,chen2026h3vae}. Wan-Streamer similarly separates $\sim$200\,ms model response on 160\,ms units from $\sim$550\,ms full-duplex interaction latency over a 350\,ms network budget \citep{huang2026wanstreamer}, and Matrix-Game~4.0's two-chunk latencies for third-party systems are analytical estimates, not end-to-end measurements \citep{zhang2026matrixgame4}. Even the same checkpoint varies by protocol and hardware: StreamRender-H3 reports a 218\,ms two-step pass on eight GB200s, whereas EdenLive measures it at 2.56\,FPS on eight H100s \citep{lu2026streamrender,huang2026edenlive}.

\paragraph{Playout slack in online serving.}
In multi-user streaming, fixed average FPS is insufficient as a service-level objective (SLO). Online systems track time-to-first-frame/chunk (TTFF/TTFC), per-frame deadline jitter \citep{feng2026streamdiffusionv2}, and \emph{playout slack}---the buffered playable duration remaining ahead of the client's playout timeline \citep{xia2026slackserve}. Whenever generation falls behind and playout slack hits zero, the viewer experiences a visible stall regardless of long-run throughput.

\begin{table}[t]
\centering\scriptsize
\caption{\textbf{Reported runtime throughput, latency, and memory across streaming renderers.} Rows are not directly comparable across hardware, resolutions, or latency boundaries. $^a$Qualitative output resolution (captured at 1920$\times$1080). $^b$Estimated in Matrix-Game~4.0 as two chunk generation times, not a measured input-to-photon latency. $^c$Measured by EdenLive under precomputed semantic maps. $^d$Per GPU. $^e$Model weights plus allocation increase per GPU, VAE excluded. NR = not reported.}\label{tab:efficiency}
\setlength{\tabcolsep}{2.5pt}
\renewcommand{\arraystretch}{1.16}
\begin{tabularx}{\linewidth}{@{}L{33mm}L{13.5mm}L{16.5mm}L{6.5mm}L{28mm}YL{12mm}@{}}
\toprule
\cmphead{System} & \cmphead{Resolution} & \cmphead{Hardware} & \cmphead{Steps} & \cmphead{Throughput (boundary)} & \cmphead{Latency (definition)} & \cmphead{Memory} \\
\midrule
Matrix-Game 4.0 \citep{zhang2026matrixgame4} & 864$\times$480 & 1$\times$RTX 5090 & 1 / 2 & 83.4 (1-step) / $\approx$57 (2-step) FPS (steady-state model) & 112\,ms keypress-to-frame at 60 FPS game loop (1-step) & 18.2\,GiB \\
\quad same & 864$\times$480 & RTX 5080 / 5070 Ti & 1 & 67 / 58 FPS (fixed prompts) & \grnr & 12.8 / 10.9\,GiB \\
EdenLive 5B \citep{huang2026edenlive} & 832$\times$480 & 1$\times$H100 & 4 & 73.52 FPS (encode + DiT + decode + transfer) & First chunk 826\,ms; input-to-display $\approx$2 chunks & 28.5\,GiB \\
\quad EdenLive 5B / 14B & 704p / 480p & 1 / 8$\times$H100 & 4 & 29.80 / 26.76 FPS (same boundary) & First chunk 1162 / 1714\,ms & 36.8 / 50.8$^d$\,GiB \\
M2R \citep{shin2026m2r} & 1280$\times$704 & 1$\times$GB200 & 2 & 41.1 FPS (FastVAE decoder; 19.2 FPS with the Wan2.2 VAE) & 0.19\,s from an input to the first frame it affects & 33.6\,GiB \\
AgentGarten \citep{chi2026agentgarten} & 832$\times$480 & 1$\times$H100 & 4 & $>$35 FPS (incl.\ encode, decode, transfer) & $\approx$878\,ms$^b$ & \grnr \\
Magpie \citep{zhan2026magpie} & 1280$\times$768$^a$ & 1$\times$H100 & 3 & 32.2 FPS compute (620\,ms / 20-frame chunk) & $\approx$1.55\,s end-to-end (0.83\,s prep + 0.1\,s + 0.62\,s) & $\approx$34\,GB \\
AlayaRenderer-Flash \citep{lin2026alayaflash} & 832$\times$448 & 1$\times$H200 & 4 & 31.54 FPS (encode + DiT + decode); 30 FPS loop & \grnr & 16.2\,GB \\
SolarRenderer \citep{fang2026solarrenderer} & 1344$\times$768 & 1 GPU & 4 & Bidir.\ 158 frames in $\approx$209\,s; causal ``up to 28 FPS'' & \grnr & \grnr \\
MemoRenderer \citep{lin2026memorenderer} & 832$\times$480 & 1$\times$H100 & 4 & 25.95 FPS (condition processing to CPU RGB; TinyVAE) & \grnr & \grnr \\
Wizard \citep{wu2026wizard} & 832$\times$480 & \grnr & 2 & 20 FPS & \grnr & \grnr \\
BoxWorld \citep{wu2026boxworld} & 832$\times$480 & \grnr\ (H100 base) & 4 & 20.7 FPS (matching LongLive \citep{yang2025longlive}) & \grnr & \grnr \\
UniWorld \citep{zhang2026uniworld} & 960$\times$544 & 8$\times$H100 & 8 & 14.47 FPS steady state (DiT only; 14 FPS target) & First window 21.1\,s (DiT only, 345 fr.) & 9.0 + 7.0\,GiB$^e$ \\
RealWonder \citep{liu2026realwonder} & 832$\times$480 & 1$\times$H200 & 4 & 13.2 FPS interactive physics + DiT & 0.73\,s action to outcome; $<$100\,ms/fr.; $\approx$13.5\,s initial 3D recon. & \grnr \\
PlayGen2 \citep{zhang2026playgen2} & 160$\times$120 & MacBook M4 Pro & 4 / 8 & 6.19 / 4.98 FPS serial (Doom state + neural render) & 161 / 201\,ms backend per frame & \grnr \\
StreamRender-H3 \citep{lu2026streamrender} & 1344$\times$768 & 8$\times$GB200 & 2 & 218\,ms two-step DiT per streaming step; VAE decode 23.8\,ms per 2 latent frames (720p, 1$\times$GB200) & $\approx$517\,ms$^b$ (2.56 FPS on 8$\times$H100$^c$) & \grnr \\
Code World Model 2.0 \citep{wang2026cwm2} & 1344$\times$768 & 8 GPUs (Ulysses-8) & 4 & 18.0 FPS steady-state, 1.82$\times$ over 9.9 FPS (TAE + DiT + causal VAE) & 930\,ms steady-state chunk period (vs.\ 1770\,ms) & \grnr \\
GameWM (33B) \citep{he2026gamewm} & 1280$\times$704 & 8$\times$H200 & 4 & 13--18 FPS latent rollout (0.94--1.30\,s / 17-fr.\ chunk) & First chunk 3.1\,s (incl.\ 2.2\,s KV prefill; offline VAE) & \grnr \\
Streaming CWM \citep{liao2026streamingcwm} & 1344$\times$768 & 1$\times$H200 & 4 & 5.1\,s per 0.71\,s chunk (sub-real-time) & $\approx$10.2\,s$^b$ & 123\,GB \\
FrameDiffuser \citep{beisswenger2025framediffuser} & \grnr & 1$\times$RTX 4090 & 10 & $\approx$1 FPS & \grnr & \grnr \\
\bottomrule
\end{tabularx}
\end{table}

\subsection{Streaming serving systems}
\label{sec:systems}

Real-time interactive rendering requires co-designing single-step efficiency, asynchronous Engine--DiT--VAE execution, multi-GPU parallelism, and cluster-level session scheduling.

\paragraph{Step-wise kernels, low-bit quantization, and decoupled module timelines.}
Within each forward pass, Matrix-Game~4.0 captures the DiT as a CUDA graph with FP8 weights, fused Triton kernels, and split-window attention \citep{zhang2026matrixgame4}. TurboDiffusion combines 8-bit SageAttention \citep{zhang2025sageattention}, trainable Sparse-Linear Attention, step distillation, and W8A8 linear quantization for 100--200$\times$ single-GPU speedups powering Vidu~S1 and S2 \citep{zhang2025turbodiffusion,zhang2026vidus1,zhang2026vidus2}. LongLive-2.0 extends quantization to W4A4 NVFP4 compute and NVFP4 KV caches on Blackwell GPUs, cutting memory and sequence-parallel traffic to reach 45.7\,FPS at 5B ($1.84\times$ speedup) \citep{chen2026longlive2}. Across system components, serving stacks decouple simulation, encoding, denoising, and decoding. BoxWorld connects engine and renderer asynchronously through a latest-state buffer \citep{wu2026boxworld}, and EdenLive overlaps simulation and reference encoding with a one-chunk lookahead while stretching the simulation clock to prevent state overrun \citep{huang2026edenlive}. CWM~2.0 fuses clean-history and proxy KV commits into the first denoising step and overlaps next-chunk TAE encoding with current-chunk causal decoding on SGLang-Omni, and together with its TAE proxy encoder and asynchronous CPU delivery these steps cut the steady-state chunk period from 1770 to 930\,ms and raise throughput from 9.9 to 18.0\,FPS on an eight-GPU node at 1344$\times$768 \citep{wang2026cwm2}. Vidu~S2 time-shares GPUs across its VAE encoder, causal backbone, Refiner, and decoder on one timeline so idle backbone GPUs handle encoding and decoding \citep{zhang2026vidus2}.

\paragraph{Multi-GPU parallelism: from forward sharding to cross-chunk pipelines.}
Context parallelism splits the attention workload of a single active chunk across devices, as in StreamRender-H3 and CWM~2.0 \citep{lu2026streamrender,wang2026cwm2}. This reduces per-device computation, but its collectives sit on the per-layer critical path. Short, few-step chunks shrink the computation available to amortize communication, synchronization, and kernel launches, so adding GPUs need not yield proportional FPS gains. Stage-local and causal wavefront schedules instead expose cross-chunk concurrency, with devices advancing different chunks at different stages. Stage-local designs mainly transfer latents, while causal wavefronts also transfer live KV, which can be overlapped with downstream computation when cleaner producers publish it in time. This horizontal filling of otherwise idle stage slots complements vertical optimizations that shorten or remove denoising steps. These gains cost replica memory, KV traffic, stage imbalance, and pipeline fill/drain. The response to a new action also depends on when its condition is accepted and which chunks are already in flight.

\paragraph{Throughput versus interactive responsiveness across schedules.}
Empirical measurements highlight a clear split between maximizing steady-state multi-GPU throughput and minimizing live interactive latency. On the throughput axis, Wave Forcing and Wave Runtime (WaveRT) provide direct evidence for cross-chunk wavefront execution \citep{jin2026waveforcing}: in matched 1.3B, five-step, six-GPU BF16 DiT-only tests, WaveRT's Wave Parallelism reaches 150.09\,DiT FPS, versus 80.60 for Ulysses and 41.19 for Ring ($1.862\times$ the faster context-parallel baseline), without reducing denoising steps per chunk. On eight H200 GPUs, four-step WaveRT also reports 0.609\,s p50 first-chunk latency (comparable to 0.579\,s for single-GPU four-step Causal Forcing) and 0.802\,s p50 prompt-switch response to the first continuation RGB chunk under a resident prefix (versus 0.993\,s for Causal Forcing and 2.888\,s for five-step Rolling Forcing). Yet this strength is primarily an extreme gain in steady-state throughput rather than fully solved real-time interaction: the switching protocol assumes no stale future chunks in flight, excludes history reconstruction and transport/display, and the current runtime does not preempt or re-condition in-flight future stages under arbitrary mid-stream proxy edits. By contrast, single-GPU sequential renderers with one to two steps---such as Matrix-Game~4.0 (112\,ms keypress-to-frame), M2R (0.19\,s input-to-frame), and framewise FastFrames (36\,ms/frame) \citep{zhang2026matrixgame4,shin2026m2r,chou2026fastframes}---avoid replica memory and in-flight lookahead altogether, trading peak multi-GPU FPS for simpler, lower-lag reactive control.

\paragraph{Stream-level and fine-grained stage scheduling.}
The StreamDiffusion series progresses from single-stream batching to SLO-aware multi-GPU orchestration. The original StreamDiffusion batches inputs at staggered denoising steps through Stream Batch and combines this with residual classifier-free guidance, stochastic similarity filtering, and input--output queues for real-time image streams \citep{kodaira2023streamdiffusion}. StreamDiffusionV2 adapts the approach to video diffusion: an SLO-aware batching scheduler adjusts stream batch to meet TTFF and per-frame deadlines, pipeline orchestration spans denoising steps and network layers, a dynamic DiT-block scheduler rebalances measured stage costs, and separate compute and communication CUDA streams overlap transfer with local work \citep{feng2026streamdiffusionv2}. Without TensorRT or quantization, it reports TTFF below 0.5\,s and 58.28/64.52\,FPS for 14B/1.3B models on four H100s, and 31.62/61.57\,FPS with more denoising steps. PhysisServe instead makes individual (denoising step, Transformer block) pairs its fine-grained stages, using virtual ranks and time-sharing to share GPUs across stages and batch tasks from different chunks or requests on the same block \citep{physis2026physisserve}. This lets a single stream meet its SLO with fewer exclusively owned GPUs, while multiple requests share a common GPU pool.

\paragraph{Multi-session cluster scheduling.}
Serving many concurrent interactive streams introduces session-duration heterogeneity, bursty user activity, and competing playout deadlines. SlackServe uses each stream's real-time playout slack as a unified control signal, reallocating GPUs across streams via three-level priority queues, live re-homing, and elastic sequence parallelism while routing per-chunk fidelity configurations along a Pareto frontier. On 16 H100s, it improves continuous play ratio by $1.64\text{--}3.29\times$ and reduces TTFC by $1.61\text{--}9.65\times$ \citep{xia2026slackserve}. TurboServe addresses long-lived interactive sessions with active and idle phases by combining coalesced multi-session chunk batching, GPU--CPU KV suspension/offloading, load-driven autoscaling, and NCCL live session migration. On production streaming traces across up to 64 B300 GPUs, it cuts worst-case per-chunk latency by 37.5\% and GPU cost by 37.2\% \citep{jiang2026turboserve}.

\paragraph{Real-time digital humans and stream editors on the ladder.}
Placed by the conditions they receive, conversational and voice-steered avatars---where speech, text instructions, and portrait or accessory references stream from a user or an upstream LLM+TTS pipeline---belong to tier~2: Live Avatar streams $>10{,}000$-second audio-driven sessions at 45\,FPS (1.21\,s TTFF) \citep{huang2025liveavatar}, TalkingMachines and OmniHuman-1.5 couple speech synchronization with semantic gesture planning \citep{low2025talkingmachines,jiang2025omnihuman15}, Wan-Streamer frames full-duplex interaction as a persistent world plus an audio-visual event stream ($\sim$550\,ms turn-taking latency) \citep{huang2026wanstreamer}, and Vidu~S1 and Vidu~S2-Avatar support live voice redirection and mid-stream reference updates at 42\,FPS (540p) and 25--42\,FPS (720p) \citep{zhang2026vidus1,zhang2026vidus2}. Real-time video-to-video editors such as Vidu~S2-Editing, LiveEdit, and StreamV2V likewise sit at tier~2 because their frame-aligned structure comes from an incoming camera or video recording \citep{zhang2026vidus2,wang2026liveedit,liang2024streamv2v}. By contrast, an avatar driven online by facial blendshapes, skeletal rigs, or meshes from an external game or physics engine operates at tier~3b. Across both tiers, identity portraits are pinned in persistent prefix or sink caches so face and outfit remain anchored over hours, while conversational naturalness hinges on keeping $T_{\mathrm{ITP}}$ (including ASR/LLM/TTS or engine rigging plus rendering) within human turn-taking budgets of roughly half a second.

\subsection{Interventions and condition switching}
\label{sec:interventions}

Interactive rendering is tested most severely by abrupt but valid mid-stream changes, which fall into two operational patterns: \emph{sudden environmental or style shifts} and \emph{user- or agent-triggered state events}. On the environmental side, AlayaRenderer-Flash switches text prompts every five chunks across 637-frame rollouts \citep{lin2026alayaflash}, Wizard inverts scenes or transforms character classes mid-play \citep{wu2026wizard}, and Vidu~S2 swaps outfits, backgrounds, or accessories on the fly \citep{zhang2026vidus2}. On the event-triggered side, Programmable World Model renders combat death events and reveals entities placed behind the initial view under rapid camera turns \citep{huang2026pwm}, BoxWorld executes causal state transitions such as opening a door only after a key is collected \citep{wu2026boxworld}, and Matrix-Game~4.0's dynamic captions announce newly entering objects \citep{zhang2026matrixgame4}.

Evaluating such interventions requires separating three timestamps that single-number benchmarks often conflate: (i) when the updated proxy or condition arrives at the renderer, (ii) when the generated frames first depict the new state, and (iii) when that transition frame reaches the viewer's display. BoxWorld's PairedStateBench probes the second on recorded rollouts---scoring required triggers (92.2\%), forbidden-consequence suppression (90.5\%), counterfactual pair accuracy (97.3\%), and onset-window adherence (91.2\%) \citep{wu2026boxworld}---whereas Equation~\eqref{eq:latency} governs the third. No surveyed paper yet systematically measures \emph{transition lag} (in frames and milliseconds) from proxy arrival to visual state onset as a function of chunk size, pipeline depth, and memory horizon (Chapter~\ref{sec:evaluation}).

\begin{runningexample}[breakable=false]{Interactive intervention in the courtyard}
In the courtyard fight of Chapters~\ref{sec:introduction} and~\ref{sec:training}, suppose the red fighter has stood throughout the opening exchange and falls at \texttt{0:04}---or that a player keypress mid-exchange reverses the outcome so the blue fighter is knocked down instead. Three runtime requirements meet in that moment. First, chunk alignment ($T_{\mathrm{align}}+T_{\mathrm{chunk}}$) determines how soon the engine's updated knockdown proxy enters denoising. Second, once the new proxy arrives, cached RGB history of both fighters standing must supply courtyard lighting and costume continuity without resurrecting the fallen fighter or delaying the fall across chunks (\emph{transition lag}). Third, encoding, denoising, and pixel output must finish within the input-to-photon latency budget (Figure~\ref{fig:latency}) while keeping playout slack positive so the blow lands without a playback stall.
\end{runningexample}

\paragraph{Design implications for tier~3b.}
Because an external engine owns geometry, physics, and persistent state, tier-3b renderers can pair compact few-step backbones with lighter or decoder-free pixel heads to cut both decoding overhead and multi-frame chunk blocking \citep{chen2026dwd,song2026pixvid}. The execution schedule should then match the deployment constraint: single-GPU sequential rollouts minimize memory footprint and in-flight lookahead for reactive control, whereas stage-local and causal wavefront pipelines unlock high steady-state multi-GPU FPS once external anchoring and explicit in-flight condition boundaries---deciding which active chunks belong to the old state and which adopt a new proxy---are handled. All of these choices require joint evaluation under live input at the deployed resolution and frame rate.

\begin{takeaway}
\begin{itemize}[leftmargin=1.1em,itemsep=1pt,topsep=1pt]
  \item Cross-chunk scheduling trades off lookahead lag, memory, and communication beyond per-layer forward sharding: sequential rollouts keep one active chunk on clean KV, stage-local pipelines overlap chunks with latent-only handoffs, and causal wavefronts maximize steady-state multi-GPU FPS with live KV at the cost of replica memory, KV traffic, and unresolved in-flight preemption.
  \item Runtime KV caches preserve appearance via sinks, windows, noise-asymmetric caches, pose or content retrieval, and banks keyed by engine instance and surface coordinates, but must yield immediately when upstream proxies delete, move, or transform entities.
  \item As few-step DiTs shrink, 3D VAEs and multi-frame latent blocks dominate latency and backpressure. Pruned causal VAEs, direct pixel heads (DWD, PixVid), and pixel-space DiTs progressively remove this bottleneck.
  \item Steady-state FPS measures output rate. Input-to-photon latency, transition lag, and playout slack measure response time, how well the transition tracks the proxy, and playback continuity.
\end{itemize}
\end{takeaway}

\section{Evaluation}
\label{sec:evaluation}

\begin{figure}[!hb]
\centering
\includegraphics[width=\linewidth]{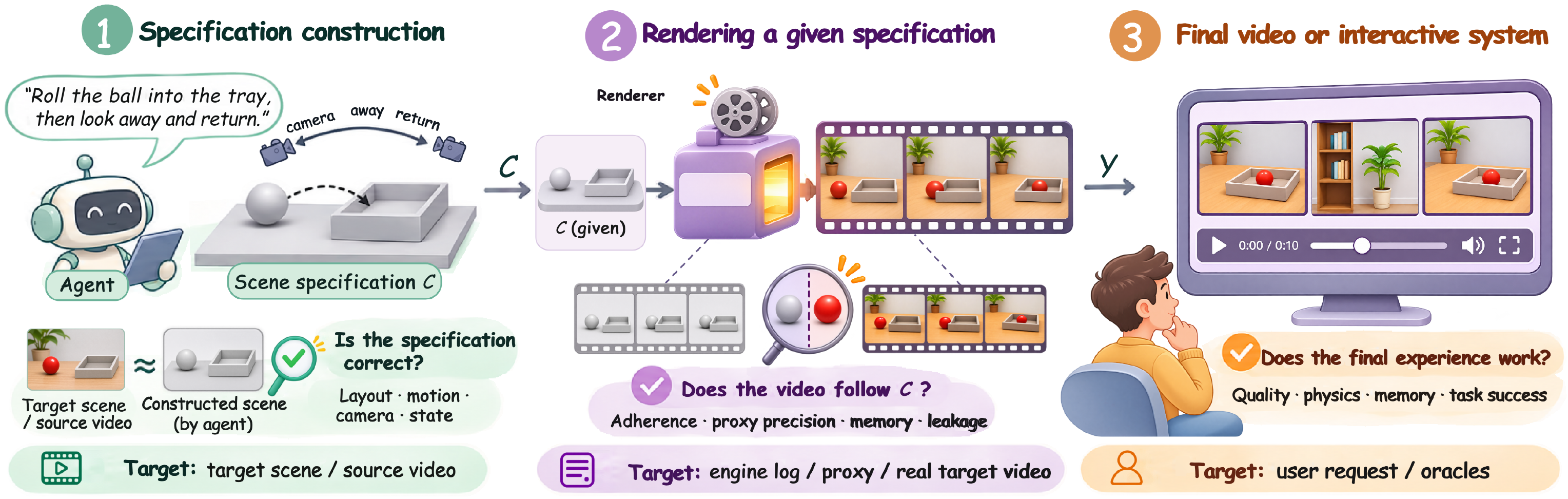}
\caption{\textbf{Evaluation along the pipeline.} Each stage is scored against its own target, independent of the generated video: the constructed scene against the target scene or source video, the rendered video $Y$ against an engine log, proxy, or real target video, and the final experience against the user request or oracles (Table~\ref{tab:benchmark-scope}). Rendering is checked for adherence, sensitivity to proxy precision, memory, and leakage (Sections~\ref{sec:three-kinds} and~\ref{sec:ref-eval}).}
\label{fig:eval-framework}
\end{figure}

A renderer is judged by whether its output realizes the specification it received. Following Equation~\eqref{eq:contract}, evaluation measures every factor in $D(\mathcal{C})$ with a matching extractor and checks that free factors stay coherent with what was already shown and that nothing incidental in the condition leaks into the output. This chapter places these checks along the pipeline (Figure~\ref{fig:eval-framework}), develops three kinds of rendering evaluation, contrasts them with current practice, defines leakage at every tier, and lists open gaps.

\subsection{Pipeline stages and their targets}
\label{sec:evaluation-targets}
\begin{table}[t]
\centering\scriptsize
\caption{\textbf{Benchmarks grouped by the pipeline stage they evaluate.} Icons follow Table~\ref{tab:interface-pipelines}, plus \gri{text} text, \gri{camera} camera path, \gri{stream} action stream, and \gri{motion} pose. Stage-1 output is the built scene, its render, or both. Scale lists the breakdown each paper uses (tasks, tracks, categories, or dimensions), test cases (per dimension for VBench, per chain length for Visual Shell Game), further data, and evaluated models (Mod.). Scores come from metrics and extractors, a VLM or LLM judge, or humans (\gropt\ validation only). Checks: prescribed state, input preservation, revisit memory, 3D self-consistency, and visual quality.}
\label{tab:benchmark-scope}
\setlength{\tabcolsep}{1.35pt}
\renewcommand{\arraystretch}{1.12}
\begin{tabularx}{\linewidth}{@{}L{30.5mm}L{16.4mm}L{9.2mm}YL{13.0mm}L{7.4mm}L{16.0mm}>{\centering\arraybackslash}p{3.15mm}*{8}{>{\centering\arraybackslash}p{3.15mm}}@{}}
\toprule
& & & & \multicolumn{4}{c}{\cmphead{Scale}} & \multicolumn{3}{c}{\cmphead{Scoring}} & \multicolumn{5}{c}{\cmphead{Checks}}\\
\arrayrulecolor{black!35}\cmidrule(lr{0.5em}){5-8}\cmidrule(lr{0.5em}){9-11}\cmidrule(l{0.5em}){12-16}\arrayrulecolor{black}\addlinespace[1.5pt]
\cmphead{Benchmark} & \cmphead{Input} & \cmphead{Output} & \cmphead{Target} & \makebox[\linewidth][l]{\cmphead{Breakdown}} & \cmphead{Cases} & \cmphead{Data} & \makebox[0pt][l]{\hspace{-1.1mm}\rotatebox[origin=bl]{55}{\cmphead{Mod.}}} & \makebox[0pt][l]{\hspace{-1.1mm}\rotatebox[origin=bl]{55}{\cmphead{Met.}}} & \makebox[0pt][l]{\hspace{-1.1mm}\rotatebox[origin=bl]{55}{\cmphead{VLM}}} & \makebox[0pt][l]{\hspace{-1.1mm}\rotatebox[origin=bl]{55}{\cmphead{Hum.}}} & \makebox[0pt][l]{\hspace{-1.1mm}\rotatebox[origin=bl]{55}{\cmphead{Stat.}}} & \makebox[0pt][l]{\hspace{-1.1mm}\rotatebox[origin=bl]{55}{\cmphead{Inp.}}} & \makebox[0pt][l]{\hspace{-1.1mm}\rotatebox[origin=bl]{55}{\cmphead{Mem.}}} & \makebox[0pt][l]{\hspace{-1.1mm}\rotatebox[origin=bl]{55}{\cmphead{3D}}} & \makebox[0pt][l]{\hspace{-1.1mm}\rotatebox[origin=bl]{55}{\cmphead{Vis.}}}\\
\midrule
\cmpgroup{16}{Stage 1: specification construction (an agent or program builds the scene)}
\cmpmethod{3DCodeBench}{gao2026threedcodebench} & \gri{text}\gri{image} & Both & GT mesh, renders & 2 tracks & 212 & -- & 12 & \grmark & \gropen & \grmark & \grmark & \grmark & \gropen & \gropen & \grmark \\
\cmpmethod{Code4Scene}{ye2026code4scene} & \gri{text}\gri{image}\gri{proxy} & Scene & Checklist; GT & 2 tasks & 170 & -- & 14 & \grmark & \grmark & \gropt & \grmark & \grmark & \gropen & \gropen & \grmark \\
\cmpmethod{4DCodeBench}{shen2026fourdcodebench} & \gri{video} & Both & Video; 4D GT & 2 sets & 200 & 1{,}251 VQA & 18 & \grmark & \grmark & \gropt & \grmark & \grmark & \gropen & \gropen & \grmark \\
\cmpmethod{BVB}{tang2026bvb} & \gri{video} & Render & Video \& QA & 1 task & 288 & 5{,}130 QA & 51 & \grmark & \grmark & \gropt & \grmark & \grmark & \gropen & \gropen & \grmark \\
\cmpmethod{CodeCap-Bench}{tang2026codecap} & \gri{video} & Render & Video, focal pts. & 5 cat. & 323 & -- & 16 & \grmark & \grmark & \gropt & \grmark & \grmark & \gropen & \gropen & \grmark \\
\cmpmethod{CineRecon}{wang2026cinerecon} & \gri{text}\gri{video} & Render & Video; checklists & 3 settings & 360 & 49.7k checks & 13 & \gropen & \grmark & \gropt & \grmark & \grmark & \gropen & \grmark & \gropen \\
\cmpmethod{MAVEBench}{chang2026mave} & \gri{video} & Both & Cam., mask, depth & 3 axes & 50 & 416 kf. & 3 & \grmark & \gropen & \gropt & \grmark & \grmark & \gropen & \grmark & \gropen \\
\cmpmethod{VibePrevisBench}{chen2026vibeprevis} & \gri{text}\gri{image}\gri{video} & Both & Hidden facts & 4 briefs & 242 & 99.0k checks & 11 & \grmark & \grmark & \gropt & \grmark & \grmark & \gropen & \grmark & \gropen \\
\cmpgroup{16}{Stage 2: rendering a given specification (tiers 1--3)}
\cmpmethod{PROWBench}{huang2026prowbench} & \gri{text}\gri{proxy}\gri{semantics}\gri{boxes} & Clip & Engine log & 5 subsets & 170 & 600 videos & 11 & \grmark & \grmark & \gropt & \grmark & \gropen & \grmark & \gropen & \grmark \\
\cmpmethod{WorldDraft}{hou2026worlddraft} & \gri{text}\gri{proxy} & Clip & Sim.\ state; prompt & 48 worlds & 432 & -- & 12 & \grmark & \grmark & \gropt & \grmark & \grmark & \grmark & \gropen & \grmark \\
\cmpmethod{ProxyGenBench}{tang2026proxygenbench} & \gri{text}\gri{image}\gri{audio}\gri{proxy} & Clip & Checklists; inputs & 3 tasks & 312 & 60 scenes & 5 & \grmark & \grmark & \gropt & \grmark & \grmark & \gropen & \grmark & \grmark \\
\cmpmethod{RenderBench}{qiu2026renderbench} & \gri{image}\gri{proxy}\gri{depth}\gri{semantics} & Clip & Real target video & 2 tracks & 12 & 1{,}496 frames & 4 & \grmark & \gropen & \gropt & \grmark & \grmark & \gropen & \gropen & \grmark \\
\cmpmethod{ProxyBench}{xu2026proxy2world} & \gri{text}\gri{image}\gri{camera}\gri{depth} & Clip & Input path; proxy & -- & 300 & 78 scored & 10 & \grmark & \grmark & \grmark & \grmark & \gropen & \gropen & \grmark & \grmark \\
\cmpmethod{OmniVBench}{li2026omnivbench} & \gri{text}\gri{image}\gri{video}\gri{proxy} & Clip & Ref.\ checklists & 7 families & 813 & 12.2k items & 11 & \grmark & \grmark & \gropt & \grmark & \grmark & \gropen & \gropen & \grmark \\
\cmpmethod{PAI-Bench-C}{zhou2026paibench} & \gri{text}\gri{depth}\gri{semantics} & Clip & Source controls & 5 controls & 600 & 3.6k prompts & 4 & \grmark & \gropen & \gropen & \grmark & \gropen & \gropen & \gropen & \grmark \\
\cmpmethod{WYD}{bugliarello2026wyd} & \gri{image}\gri{motion} & Clip & Video, mask, pose & 9 cat. & 1{,}544 & -- & 7 & \grmark & \gropen & \gropt & \grmark & \grmark & \gropen & \gropen & \grmark \\
\cmpgroup{16}{Stage 3: final video and interactive system}
\cmpmethod{VBench}{huang2024vbench} & \gri{text} & Clip & Prompt, labels & 16 dims & ${\sim}$100 & -- & 4 & \grmark & \gropen & \gropt & \gropen & \gropen & \gropen & \gropen & \grmark \\
\cmpmethod{VBench-2.0}{zheng2025vbench2} & \gri{text} & Clip & Expected outcomes & 18 dims & ${\sim}$70 & -- & 4 & \grmark & \grmark & \gropt & \gropen & \gropen & \gropen & \grmark & \grmark \\
\cmpmethod{WorldScore}{duan2025worldscore} & \gri{text}\gri{image}\gri{camera} & Clip & Path, objects & 2 types & 3{,}000 & -- & 20 & \grmark & \gropen & \gropt & \gropen & \gropen & \gropen & \grmark & \grmark \\
\cmpmethod{Orbia}{lu2026orbia} & \gri{text}\gri{image}\gri{camera}\gri{stream} & Clip & RGB-D; 1st visit & 2 lengths & 720 & 859 anchors & 27 & \grmark & \gropen & \gropt & \gropen & \grmark & \grmark & \grmark & \grmark \\
\cmpmethod{StrideWorld}{wang2026strideworld} & \gri{image}\gri{stream} & Stream & GT depth; stride & 6 actions & 140 & 54.6k videos & 15 & \grmark & \gropen & \gropt & \gropen & \grmark & \gropen & \grmark & \gropen \\
\cmpmethod{GAUGE}{wang2026gauge} & \gri{text}\gri{image} & Clip & Real trajectories & 5 tasks & 9 & 20 / task & 6 & \grmark & \gropen & \gropen & \grmark & \gropen & \gropen & \gropen & \gropen \\
\cmpmethod{RigidBench}{jain2026rigidbench} & \gri{text}\gri{image} & Clip & Sim.\ rollout & 5 tasks & 100 & -- & 8 & \grmark & \gropen & \gropen & \grmark & \grmark & \gropen & \gropen & \grmark \\
\cmpmethod{WMEval}{hu2026wmeval} & \gri{text}\gri{image}\gri{stream} & Stream & Unity rollout, logs & 6 dims & 9 & -- & 6 & \grmark & \grmark & \gropt & \grmark & \gropen & \grmark & \gropen & \grmark \\
\cmpmethod{StreamEval}{streamevalteam2026streameval} & \gri{text}\gri{image}\gri{video}\gri{audio} & Stream & Checkpoint oracles & 5 tasks & 300 & 1{,}347 events & 38 & \grmark & \grmark & \gropen & \grmark & \grmark & \grmark & \gropen & \grmark \\
\cmpmethod{WBench}{ying2026wbench} & \gri{text}\gri{image}\gri{stream} & Stream & Path; 1st frame & 4 types & 289 & 1{,}058 turns & 20 & \grmark & \grmark & \gropt & \grmark & \gropen & \grmark & \gropen & \grmark \\
\cmpmethod{WorldMark}{xu2026worldmark} & \gri{image}\gri{stream} & Stream & Flow; past frames & 2 views & 500 & -- & 10 & \grmark & \gropen & \gropt & \grmark & \gropen & \grmark & \gropen & \grmark \\
\cmpmethod{PlayWorld}{ding2026playworld} & \gri{image}\gri{stream} & Stream & Yes/no rubric & -- & 171 & 820+ QA & 9 & \grmark & \grmark & \gropt & \grmark & \gropen & \grmark & \grmark & \grmark \\
\cmpmethod{StateBench}{miao2026worldtrack} & \gri{text}\gri{video} & Clip & Annotated state & 3 types & 200 & -- & 6 & \gropen & \grmark & \gropen & \grmark & \gropen & \grmark & \gropen & \gropen \\
\cmpmethod{Visual Shell Game}{shin2026unobservedstate} & \gri{video}\gri{stream} & Stream & Simulated ball & -- & 64 & -- & \makebox[\linewidth][c]{\tiny own} & \grmark & \gropen & \gropen & \grmark & \gropen & \grmark & \gropen & \gropen \\
\bottomrule
\end{tabularx}
\end{table}

Evaluation follows the pipeline stage by stage, not only its output (Table~\ref{tab:benchmark-scope}), and since visual synthesis is open-ended, each stage needs several dimensions. Benchmarks for \emph{specification construction} check whether an agent or program builds the intended scene, from text and images \citep{gao2026threedcodebench,fang2026blenderworld,ye2026code4scene,zhang2026filmflow}, by reconstructing a video \citep{shen2026fourdcodebench,tang2026bvb,wang2026cinerecon,chang2026mave}, or as multi-shot previsualization \citep{chen2026vibeprevis}. The informative ones score the built scene or symbolic representation, not only its renders, as Code4Scene does for 3D scenes and VCode for SVG visual coding \citep{ye2026code4scene,lin2025vcode}. MAVEBench scores camera motion, spatial layout, and character blocking on 50 film shots and 416 keyframes \citep{chang2026mave}. Video understanding limits both the agent that reads a source video and the VLM judge, which enters the score of all but two stage-1 benchmarks in Table~\ref{tab:benchmark-scope}. Current VLMs are weak at spatial reasoning, geometric camera motion, and precise spatiotemporal grounding, and when they describe a video as code, leading models still miss complex temporal dynamics \citep{yang2025vsibench,lin2025camerabench,liu2026omnicompass,tang2026codecap}. In VibePrevisBench, spatial and camera understanding separate coding agents most.

Benchmarks for \emph{rendering} check whether a video model realizes a given specification, scoring it against a \emph{target} that follows the source of that specification: at tiers~1--2 the references or controls extracted from real video \citep{li2026omnivbench,zhou2026paibench,bugliarello2026wyd}, and at tier~3 an engine log, a simulated draft, an agent-built proxy, or a reconstructed scene \citep{huang2026prowbench,hou2026worlddraft}. ProxyBench scores renderings of agent-built proxies \citep{xu2026proxy2world}, ProxyGenBench evaluates proxy-guided generation paired with text, image, and audio references through verified case-specific checklists spanning structural preservation, completion, and binding \citep{tang2026proxygenbench}, and RenderBench adds what such proxies lack, a real target video, by pairing proxy renders of 12 digital twins with real footage of the same scenes \citep{qiu2026renderbench}.

Benchmarks for the \emph{final video or interactive system} assess quality, cinematic craft over multiple shots, consistency, memory, physics, and adherence to the user's request \citep{huang2024vbench,zheng2025vbench2,wu2024t2vscore,wang2026filmbench,ying2026wbench,xu2026worldmark}. Table~\ref{tab:benchmark-scope} lists representative end-stage benchmarks spanning 3D consistency (WorldScore \citep{duan2025worldscore}), physics (GAUGE \citep{wang2026gauge}), interactive streams (WMEval, PlayWorld \citep{hu2026wmeval,ding2026playworld}), and hidden-state tracking (StateBench, Visual Shell Game \citep{miao2026worldtrack,shin2026unobservedstate}); \citet{liu2026interactivewmsurvey} survey interactive world-model benchmarks in full. A failure found at this last stage can be attributed to a stage only when the earlier stages are evaluated as well \citep{fan2026harness,huang2026agenticvisual}. Within each stage, measures must stay separate and targets independent of the output: in BVB the best agent reaches 88.6 latent similarity to the source video yet keeps only 53.7\% of its spatiotemporal facts, and across eight models in RigidBench, higher SSIM correlates with larger 3D trajectory error ($r=0.89$) \citep{jain2026rigidbench}. StrideWorld anchors 3D points to ground-truth depth, not the generated video, and finds scene deformation in 14 of 15 open models \citep{wang2026strideworld}.

\subsection{Three kinds of renderer evaluation}
\label{sec:three-kinds}

PROWBench serves as the running case \citep{huang2026prowbench}. An engine executes 170 episodes, logs entity states and timestamped events (including those outside the view), and renders 600 proxy videos in three representations that share state and camera: coarse 3D, a semantic proxy, and colored boxes. Box IoU scores entity placement, and a VLM judge checks whether each recorded event reaches its action and end state (ISR) and whether each segment of the timeline is visible in its window (LRA). The variants gISR and gLRA multiply each score by box IoU. The results raise three questions for any tier-3 renderer.

\begin{table}[t]
\centering\scriptsize
\caption{\textbf{Evaluation dimensions for generative video renderers.} Labels mark metrics used in surveyed papers \statusreported, adaptations of existing extractors \statusadapted, and protocols proposed here \statusproposed.}\label{tab:evaluation}
\setlength{\tabcolsep}{2.8pt}
\renewcommand{\arraystretch}{1.18}
\begin{tabularx}{\linewidth}{@{}L{21mm}L{29mm}YL{42mm}@{}}
\toprule
\cmphead{Dimension} & \cmphead{Core question} & \cmphead{Reported measurements in the literature} & \cmphead{Adaptations and proposed protocols} \\
\midrule
Visual quality & Is rendered appearance realistic? & FVD \citep{unterthiner2018fvd}, DOVER \citep{wu2023dover}, aesthetic score, VideoScore2, VBench / VBench-2.0 \citep{huang2024vbench,zheng2025vbench2}; VLM preference \statusreported & Blind human preference with proxy hidden \statusadapted \\
Structural fidelity & Does output obey specified factors? & Point-track error \citep{karaev2025cotracker3}, edge F1 \citep{fang2026solarrenderer}; vulnerable-road-user PCK \citep{azer2026bodybridge}; entity/state accuracy \citep{liu2026anygamerenderer,huang2026pwm}; placement-gated ISR/LRA \citep{huang2026prowbench} \statusreported & Factor-specific $\Phi_f$ evaluated strictly on $D(\mathcal{C})$ (depth, mIoU, 3D box IoU, PCK), across proxy granularity (Exp.~A) \statusadapted \\
Reference fidelity & Are reference factors kept and bound? & Subject consistency, naturalness \citep{yuan2025opens2v}; face similarity \citep{wang2026refalign}; factor checklists \citep{li2026omnivbench} \statusreported & Factor checks reported with pose and background leakage $L_g$ of Equation~\eqref{eq:leakage} \statusproposed \\
Condition leakage & Do incidental proxy traits leak in? & VLM proxy-leakage judge \citep{huang2026edenlive}; counterfactual leakage diagnostics \citep{chan2026statefulharness}; source leakage under conflicting drafts \citep{hou2026worlddraft} \statusreported & Counterfactual leakage rate $L_g$ at every tier; proxy-style classifier score \statusproposed \\
Temporal consistency & Do free factors stay coherent? & Flicker \citep{teed2020raft}, adjacent DINO, warped tLPIPS \citep{zhang2018lpips}, chunk-seam MSE/SSIM; revisit and reappearance IoU \citep{lu2026orbia,huang2026prowbench} \statusreported & Entity identity stability across occlusion and long-horizon revisits \statusadapted \\
Generalization & Does it transfer to unseen proxies? & 16 structural representations, 11 unseen in training \citep{fang2026solarrenderer}; cross-genre agent games \citep{liu2026anygamerenderer}; unseen Doom maps \citep{zhang2026playgen2} \statusreported & Held-out engine and representation suite with paired ground truth \statusproposed \\
Intervention obedience & Does it reflect state edits promptly? & Trigger, suppress, paired counterfactual, on-time \citep{wu2026boxworld}; hidden-state twin pairs \citep{chan2026statefulharness}; scripted streams \citep{streamevalteam2026streameval}; command-switch response latency \citep{xu2026worldmark} \statusreported & State-transition lag $\Delta$ and false-transition rate (Exp.~B) \statusproposed \\
Interactive latency & How fast do actions reach pixels? & Keypress-to-frame (112\,ms) \citep{zhang2026matrixgame4}; end-to-end breakdown \citep{zhan2026magpie}; first-chunk latency \citep{huang2026edenlive} \statusreported & Standardized input-to-photon measurement of Equation~\eqref{eq:latency}, separating control vs.\ render FPS \citep{rajpal2026waypoint15} \statusadapted \\
Compute cost & What hardware budget is needed? & Steady-state FPS, peak VRAM, step count, GPU class \statusreported & Throughput normalized at matched resolution, boundary, and joules/sec \statusadapted \\
\bottomrule
\end{tabularx}
\end{table}

\paragraph{Per-factor specification adherence.}
Plausibility does not imply adherence. In PROWBench's opening example, CLIP rates a clip that realizes none of three prescribed interactions above one that realizes all three (24.51 against 22.29), and LingBot-World~2.0 \citep{gao2026lingbot2} has the highest ISR in the setting with a verified first frame (0.727) but ranks fifth in gISR (0.238). Adherence is therefore scored per factor on $D(\mathcal{C})$, with behavior gated by placement. Current evaluations use point tracks, edges, keypoints, and DINO features (Table~\ref{tab:evaluation}), and edge scores can reward copying: Cosmos-Transfer2.5 and Wan2.2-VACE-Fun trace edges closely yet score low in appearance \citep{fang2026solarrenderer}. Entity and state checks go further: CombatStateBench counts living characters and confirms deaths, with 94\% and 98\% accuracy on 50 clips \citep{huang2026pwm}, and BoxWorld's PairedStateBench checks triggered and suppressed consequences, counterfactual pairs, and onset timing \citep{wu2026boxworld}. High average structural scores hide failures to meet constraints jointly. On ProxyGenBench (312 cases across 60 scenes, scored on 32 checklist criteria), adding a proxy raises action-transition accuracy from 0.894 to 1.000 and cross-shot spatial consistency from 0.833 to 0.952, yet leading models Seedance~2.5 and Kling~4.0 (Strict scores 0.450 and 0.425 without independent audio) pass all 12 critical Preserve checks together in only 14.0\% and 15.0\% of cases (7.2--17.4\% across five generators), and action--object binding averages 0.636 against 0.897--0.909 for identity matching \citep{tang2026proxygenbench}. Within one proxy video, adherence can split across factors and backbones. When SimPWM freezes simulated objects and keeps recorded robot-arm motion on unseen DROID setups, rigid-object lift rate falls from 42\% to 10\% for fine-tuned MiniMax-H3 but only from 57\% to 49\% for LTX-2.3 trained on the same 3,000 episodes, so the latter largely inferred grasps from arm motion, not the simulated object state \citep{liao2026simpwm}.

\paragraph{Sensitivity to proxy precision.}
Because a renderer is valuable for completing rough proxies (Section~\ref{sec:why-now}), adherence should be reported across proxy precision. WorldDraft drafts each of 48 executable 4D world families at three granularities, from primitives to previsualization, and pairs each draft with neutral, aligned, or conflicting source appearance, giving 432 paired cases for 12 models \citep{hou2026worlddraft}. ProxyGenBench steps proxy detail from a coarse block-out (Pr0) to detailed geometry (Pr2) on five commercial and open multi-reference generators \citep{tang2026proxygenbench}. Both measure the precision--completion trade-off of Section~\ref{sec:same-problem}. In WorldDraft, conflicting source colors persist in up to 64\% of source-color probes (Wan2.1-VACE) and still in 27.4\% and 28.6\% for Wan3.0 and MiniMax-H3. What a proxy encodes matters as much as its detail. Swapping PROWBench's three proxies barely changes box IoU (0.503--0.514 on ten pairs), yet a box does not bind an appearance to a person, and MiniMax-H3 \citep{minimax2026h3} swaps two people's appearances in 12 of 62 multi-person scenes. Background objects matter too: adding half of them to a boxes-only proxy cuts LynnReal-Omni's camera rotation error from 6.89$^\circ$ to 3.31$^\circ$ \citep{mao2026lynnreal}.

\paragraph{Memory probes.}
A memory probe asks whether content persists when the camera leaves and returns. If a camera pans away from five apples and back, a return view with four apples violates the specification, which fixes count and position at tier~3, whereas apples with a different color violate the visual memory that the renderer owns (Section~\ref{sec:truth-memory}). Orbia separates these obligations for static scenes, scoring preservation of the input against registered RGB-D and persistence of newly generated regions against their first appearance \citep{lu2026orbia}. Across 27 models, that persistence drops from 66.21 to 40.96 for world models on forward--backward paths extended to one minute, and among world models visual quality has a rank correlation of only 0.33 with the mean consistency score. In PROWBench's 30-second recordings, box IoU falls to 0.175--0.280, and returning entities reach a reappearance IoU of only 0.053--0.131. Position and state of a returning entity need separate scores: Code World Model (CWM) has the lowest reappearance IoU (0.053) but a state persistence of 0.886 on only 17--21 judged events \citep{chen2026cwm}.

\subsection{How current systems evaluate themselves}
\label{sec:measured}

Most code world models and agentic systems evaluate themselves on their own data. The common protocol is VLM-judged pairwise preference summarized as Elo, as in SolarRenderer, Code World Model~2.0 (CWM~2.0), and EdenLive \citep{fang2026solarrenderer,wang2026cwm2,huang2026edenlive}, while CWM and Wizard report qualitative results only \citep{chen2026cwm,wu2026wizard}. A shared benchmark can change these conclusions: on PROWBench, CWM has lower box IoU than its base MiniMax-H3 in 71\% of the pairs with an unverified first frame, whereas Programmable World Model, trained only on gunfights, reaches an ISR of 0.850 against 0.600 for MiniMax-H3 on 20 gunfight scenes. Two limits remain. A single ``overall'' score mixes quality, adherence, and identity. Responsiveness is measured as event timing in offline clips \citep{wu2026boxworld}, task completion in scripted streams \citep{streamevalteam2026streameval}, or command-switch response latency in WorldMark, but no surveyed paper reports how many frames a streaming renderer needs to reflect a sudden proxy change.

\subsection{Reference fidelity and leakage across tiers}
\label{sec:ref-eval}

At tiers~1--2, holistic similarity rewards copying the reference. OpenS2V-Eval documents models that transfer the pose, lighting, and contours of the reference image \citep{yuan2025opens2v}, and in RefAlign's ablation, removing the alignment loss lowers the total score from 55.73\% to 49.93\% while face similarity rises from 53.15\% to 68.45\% \citep{wang2026refalign}. OmniVBench therefore checks with 12,172 case-specific items whether each intended factor is preserved, disentangled, and bound to its intended entity \citep{li2026omnivbench}. Copying is one form of leakage, which we define at every tier. Let $g$ be a property of the condition outside $D(\mathcal{C})$, such as the pose of a reference or the flat shading of a proxy, let $\mathcal{C}'$ differ from $\mathcal{C}$ only in $g$, and let $\obsfn_g$ extract $g$ from a video. The leakage rate
\begin{equation}
  L_g = \Pr_{Y\sim\Rtheta(\mathcal{C})}\Big[\, d_g\big(\obsfn_g(Y), g(\mathcal{C})\big) < d_g\big(\obsfn_g(Y), g(\mathcal{C}')\big) \Big]
  \label{eq:leakage}
\end{equation}
is $1/2$ if the renderer ignores $g$ and approaches $1$ if it copies $g$. It quantifies the reference-replacement test of \citet{huang2026agenticvisual}, and WorldDraft's source leakage sets $\mathcal{C}'$ to the requested attribute.

\subsection{Open protocol and diagnostic experiments}
\label{sec:protocol}

Table~\ref{tab:evaluation} labels each measurement \statusreported, \statusadapted, or \statusproposed. Besides the leakage rate $L_g$, four measurements are still missing: (i) interface-specific adherence restricted to $D(\mathcal{C})$; (ii) the transition lag $\Delta = \min\{t\ge t_0 : d_f(\obsfn_f(Y_t),\mathcal{A}_f(P_t))\le\epsilon_f\} - t_0$ of the output frames $Y_t$ after a valid proxy change to factor $f$ at step $t_0$, together with a false-transition rate; (iii) input-to-photon latency that states which terms of Equation~\eqref{eq:latency} it includes; and (iv) generalization to an unseen engine or representation.

\paragraph{Diagnostic experiments.}
\label{sec:diagnostics}
Four experiments would measure gaps (i) and (ii), source conflicts, and drift. \textbf{(A)} Train one renderer per interface exported from one engine state, under matched budgets, to find each factor's sufficiency floor. \textbf{(B)} Inject valid proxy discontinuities and measure transition lag and false transitions against chunk size and memory design. \textbf{(C)} Set the proxy against text, history, and references to see which source wins (Section~\ref{sec:leakage}). \textbf{(D)} Track structural and appearance drift over multi-minute revisits. Parts already exist: WorldDraft has run zero-shot parts of A and C \citep{hou2026worlddraft}, ProxyGenBench probes the precision--completion trade-off across five generators \citep{tang2026proxygenbench}, and SimPWM runs a fine-tuned counterfactual test of C by freezing simulated objects while keeping robot-arm motion \citep{liao2026simpwm}.

\begin{runningexample}[breakable=false]{Evaluating adherence on the courtyard knockdown}
For the two fighters, coverage checks each fighter's identity against the portrait and pose against the skeleton, and precision is the keypoint error against the projected skeletons for box, skeleton, and clay versions of the same fight. Authority asks whether the red fighter stays down after \texttt{0:04}, as Programmable World Model's state accuracy checks for deaths in gunfights \citep{huang2026pwm}. A memory probe then checks that both fighters look the same when the circling camera returns.
\end{runningexample}

\begin{takeaway}
\begin{itemize}[leftmargin=*,itemsep=1pt,topsep=0pt]
  \item Evaluate each stage against its own target, independent of the generated video.
  \item Plausibility can rank renderers against adherence, so score per factor, gated by placement.
  \item Report adherence across proxy precision, together with leakage.
  \item Memory probes separate fixed state from created appearance, and long horizons remain unsolved.
\end{itemize}
\end{takeaway}

\section{The Other Path: End-to-End Generalist Video Models}
\label{sec:other-path}

Chapter~\ref{sec:introduction} framed our thesis as a prediction that can fail. Its primary alternative holds that end-to-end video foundation models will absorb geometry, physics, and world state inside their weights, making external specifications unnecessary. This chapter states that generalist position at its strongest, separates what scaling and training cannot supply, weighs the costs of the renderer route, and defines three measurable conditions under which the division would fold back toward end-to-end generation.

\subsection{The generalist position}
\label{sec:generalist}

The counter-position holds that video models are becoming general visual foundation models that internalize world knowledge. Wiedemer et al.\ report that Veo~3 performs perception, editing, and visual reasoning tasks such as segmentation, edge detection, and maze solving zero-shot~\citep{wiedemer2025zeroshot}, although on VIPER, requiring the intermediate process to be correct as well as the final frame lowers the best model from 70\% to 23.3\%~\citep{li2025viper}. NVIDIA's Cosmos~3 subsumes vision--language models, video generators, world simulators, and world action models in a single framework~\citep{nvidia2026cosmos3}. Interactive world models keep all state inside the network~\citep{bruce2024genie,sun2025worldplay,gao2026lingbot2}: Genie~3 generates navigable worlds in real time at 24\,FPS and 720p that DeepMind reports stay largely consistent for minutes~\citep{deepmind2025genie3}, and Genie~4 adds native audio and dialogue~\citep{deepmind2026genie4}.

The generalist position also has a convergent form, and current products follow it. Frontier generalists accept structure as one more optional reference: Seedance~2.5 and Kling~4.0 take untextured 3D renders and white-box videos as references (Section~\ref{sec:dom-commercial})~\citep{bytedance2026seedance25,kling2026kling4}, and 14 of the 54 tier-3 renderers in Appendix~\ref{app:master} pass their structure through MiniMax-H3's native reference sequence~\citep{minimax2026h3}. In this form the renderer is not a separate model but a mode of the generalist, switched on when a shot must follow a specification.

The opposite reading holds that planning lives solely in language and coding agents and that a video model contributes no intelligence however well it renders. The domains of Chapter~\ref{sec:domains} lean toward this split, and even Genie~4 keeps Gemini~3.8 Flash in the loop as a guiding agent that breaks goals into steps and reviews incoming frames to verify each step, and DeepMind names hybrid world models, which combine code and language reasoning with pixel-level simulation, as a promising path~\citep{deepmind2026genie4}. Some reasoning credited to video generators also originates upstream: Wan2.5 loses almost all of its text-reasoning ability on VideoThinkBench once its prompt rewriter is disabled~\citep{tong2025thinkingwithvideo}. Yet executing a specification still takes judgment: telling authoritative proxy structure from placeholders, binding each reference to its entity, and completing what is left open (Chapter~\ref{sec:architectures}). Our thesis sits between the two poles: planning moves to agents, and the video model's intelligence shifts to rendering their specifications faithfully, whether as a dedicated renderer or as a generalist reading optional structure.

\subsection{What a stronger video prior cannot internalize}
\label{sec:cannot-internalize}

Training and retrieval can move some external structure or physical knowledge into video generation~\citep{cheng2026physrag}. VideoREPA distills spatiotemporal relations from a video understanding model into a generator~\citep{zhang2025videorepa}, PhysOPSD uses executable simulation code purely as a training-time privilege~\citep{chen2026physopsd}, and DreamZero makes short-term planning implicit by denoising future video and executable actions together~\citep{ye2026dreamzero}. What is absorbed this way does not yet obey explicit physical quantities stated by a user: on PhysResponse, prompted gravity and the gravity recovered from generated video correlate at $-0.13$ to $+0.16$ across ten models, against $+0.77$ for real video~\citep{li2026physresponse}, and Cosmos~3-Super answers all 22 physics probes correctly in text yet lands within tolerance in only 1 of 24 video bounces~\citep{zollicoffer2026twostories}.

Even a much stronger prior cannot supply three things raised by Chapter~\ref{sec:domains}: unstated user intent, off-screen state under intervention, and physical execution verification. A model that knows how balls roll down ramps still cannot infer a director's intended release height or collision timestamp from one sentence. Those initial conditions exist only with the user and have to reach the model through an interface. Interaction sharpens the gap: once a player removes the blue ball, the world must remember which collisions can still happen while the camera looks elsewhere. On FlipTest, where a millimeter-scale boundary shift flips the physical outcome, the strongest model, Gemini Omni Flash~1.1, averages 18.3\% pair accuracy (below 25\% random guessing) and Cosmos~3-Super reaches 13.7\%~\citep{luo2026fliptest}. DeepMind itself notes that object permanence in Genie~4 can still drift over long sessions, repeated edits, or extended navigation~\citep{deepmind2026genie4}. Even in static scenes, 14 of 15 open interactive world models deform geometry during camera motion, and the one that stays rigid, Lyra~2.0 with an explicit 3D cache, holds it at the wrong depth~\citep{wang2026strideworld}.

Physical tasks expose a third boundary: predicting an outcome is not evidence that an action succeeded, nor does predicting consequences choose an intervention. Told which outcome occurs, Gemini Omni Flash~1.1 rises on FlipTest from 18.3\% to 73.7\%, showing it can draw the future without inferring which future unfolds~\citep{luo2026fliptest}. In a DreamZero oven task, the predicted video showed the robot taking bread before opening the oven door, and the arm followed suit and jammed~\citep{ye2026dreamzero}. Fast-WAM instead keeps video prediction as a training signal and generates no future at test time~\citep{yuan2026fastwam}, and closed-loop robot agents check their attempts with hidden verifiers or fresh camera images, never with generated rollouts~\citep{lyu2026codeactionbench,jia2026agentaspolicy}. Give the director two candidate ramp previews, one in which the ball clears the exit and one in which it stays blocked. Changing the brief leaves both previews untouched and changes only which one to pick. A system plans only if it chooses correctly both when the goal changes over fixed futures and when the winning action changes under a fixed goal.

\paragraph{Partial externalization along the ladder.}
\label{sec:spectrum}
Between pure end-to-end generation (no factors fixed outside) and full G-buffer rendering~\citep{liang2025diffusionrenderer}, systems allocate control factor by factor and region by region along the coverage dimension of the ladder (Section~\ref{sec:ladder}). Cosmos-Transfer1 weights its depth, edge, and segmentation branches across space and time~\citep{nvidia2025cosmostransfer1}, PSIVG and WonderPlay compute motion in a simulator~\citep{foo2026psivg,li2025wonderplay}, and Coda-DaVinci adapts proxy granularity to each entity~\citep{ji2026codadavinci}. Programmable World Model keeps game factions in the engine while streaming identity, semantic, and motion-direction maps~\citep{huang2026pwm}. The boundary can also move within a session. AW-0 denoises a program jointly with future video and actions before executing it~\citep{liu2026agenticworldaction}, WonderPlay feeds the synthesized video back to update its coarse simulation~\citep{li2025wonderplay}, and in Oneira an agent registers an object invented during exploration in the world-state table so that later actions can reach it~\citep{yang2026oneira}. Whether runtime video synthesis is needed at all at the fully explicit end is examined alongside code-native worlds in Section~\ref{sec:paradigm-open}.

\subsection{Costs of the renderer route}
\label{sec:costs}

\begin{insight}[breakable=false]{Externalizing dynamics moves complexity to the external system}
Moving dynamics out of the video model simplifies the renderer's job, but only by requiring the external system to produce reliable structure, as Wizard's reconstruction, rigging, and motion retrieval pipeline and the exclusion of skeletal pose in Code World Model (CWM) both illustrate \citep{wu2026wizard,chen2026cwm}. The renderer then inherits the external system's coverage: it can render only what the proxy represents, while secondary dynamics such as cloth, smoke, splashes, and hit reactions are completed by the prior without any guarantee of consistency with the external rules. This defines the renderer's design problem: be robust to sparse, imperfect, agent-built proxies, and make the boundary between specified and invented content explicit.
\end{insight}

Externalization has its own overhead: authoring references or proxies at inference time, coverage limited to what the external system models, condition-preparation latency (Section~\ref{sec:latency}), proxy leakage (Section~\ref{sec:same-problem}), and brittle hand-offs. Few works report full authoring cost. PhysLoop estimates \$29.37 per video (\$25.07 for the agent) and 7--12 minutes excluding scene construction~\citep{chen2026physloop}. VibePrevisBench tasks cost \$0.73--\$32.59 depending on the coding agent~\citep{chen2026vibeprevis}, against \$3.20 for one 8-second Veo~3.1 clip~\citep{geirhos2026vipe}. Only World Narrative Model compares end-to-end effort across routes in a user study~\citep{chen2026worldnarrative}.

Verification does not disappear either. PhysAgent checks scene reconstruction and event simulation separately~\citep{li2026physagent}, PhysLoop still verifies the final rendered video after simulation passes~\citep{chen2026physloop}, and engine-held state requires checking whether a missing character was dropped by the engine, misprojected, or omitted by the renderer~\citep{huang2026pwm,wang2026opis}. Hand-offs can also contaminate automated judges. When a clip comes with a trace reporting a successful tool call, three open-weight Qwen-VL judges accept 78--90\% of failed clips, against 7--19\% without the trace, and a regeneration loop gated by such a judge reaches a judge pass rate of 1.00 while only 0.28 of its clips pass by human labels~\citep{xu2026dontreadlog}. Frontier proprietary judges resist this trace. A judge should see only the evidence its criterion needs and report agreement with human labels.

\subsection{When end-to-end generation is the better choice}
\label{sec:when-e2e}

End-to-end generation is preferable whenever nothing has to persist, be edited selectively, or be verified. Exploratory mood shots and early ideation prioritize plausible novelty over exact arrangement, so constructing a proxy costs more than sampling (Section~\ref{sec:ladder}). Open-ended exploration of unauthored worlds, the native regime of Genie-style models, likewise favors the end-to-end route, because no engine exists to hold state and content is meant to be invented.

The division would fold back toward end-to-end generation under three falsifiable conditions: (i) implicit models keep objects and causal physics consistent over long interactive rollouts without external state, or absorb executable proxies purely as a training-time privilege~\citep{chen2026physopsd}; (ii) text and references alone reach the adherence a task requires; or (iii) building and updating proxies costs more than sampling a stronger generator. Each condition is measurable via counterfactual state-boundary probes~\citep{luo2026fliptest}, tier-3 adherence trackers run on text/reference control, and total authoring-cost studies. Current readings favor the renderer route on the first two: under interrupted observation, every model on StEvo-Bench evolves hidden state in fewer than 10\% of tasks~\citep{ma2026stevobench}, and on WorldExam explicit 3D reprojection scores 97.33 on camera control against 63.29 for the best language-driven model, which leads instead on physical reactions~\citep{yang2026worldexam}. The cost condition remains open, and recovering simulator parameters from video to build proxies cheaply is still hard~\citep{kundu2026physimcode}. For the convergent form of Section~\ref{sec:generalist}, the telling comparison holds the model fixed and varies only whether it receives the structure. ProxyGenBench runs it, and adding a proxy raises action-transition accuracy from 0.894 to 1.000~\citep{tang2026proxygenbench}, while most other comparisons set structure-conditioned renderers against baselines that never see the state.

\section{Open Problems and Future Directions}
\label{sec:challenges}

\begin{figure}[t]
\centering
\includegraphics[width=\linewidth]{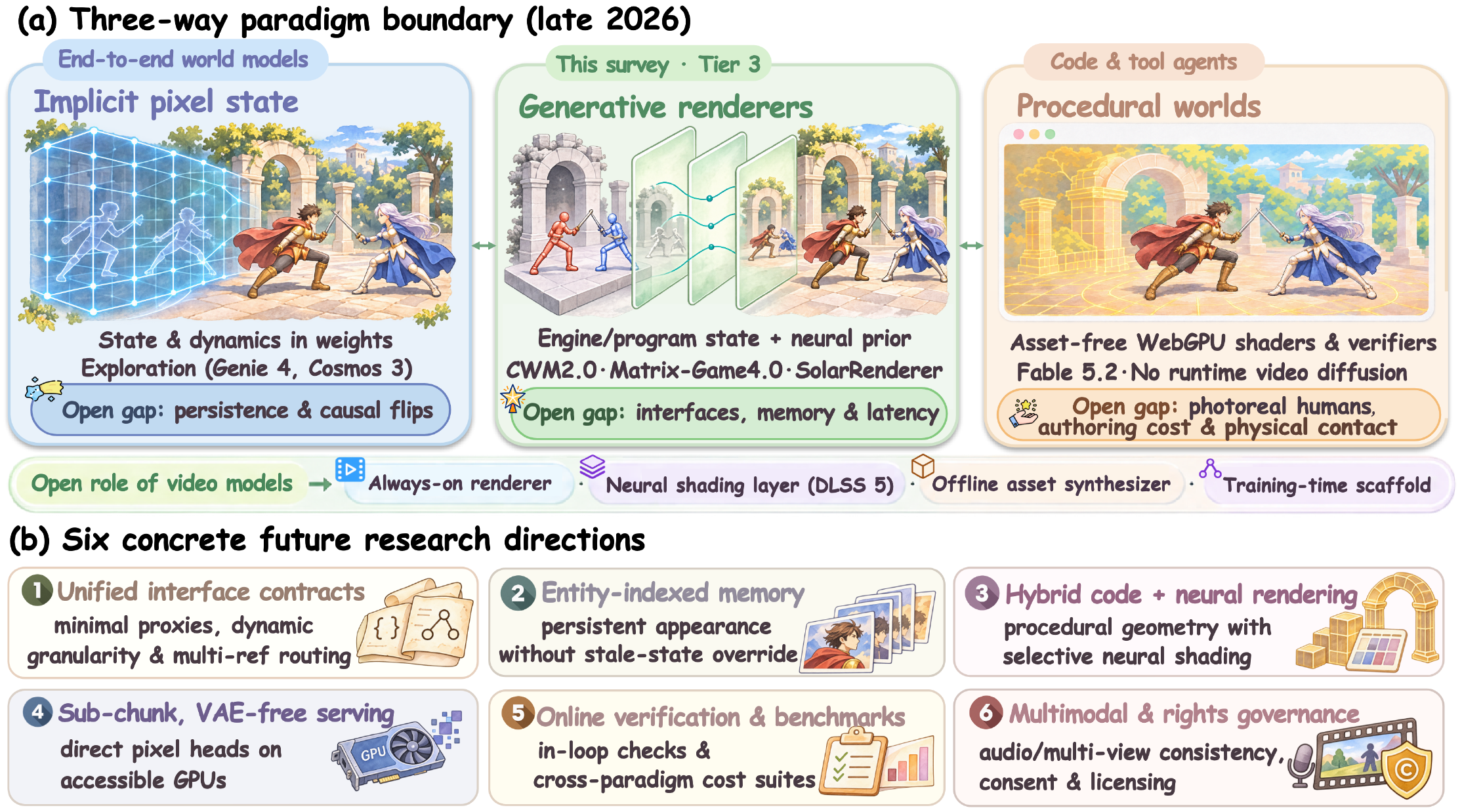}
\caption{\textbf{Open problems in generative rendering.} (a) Schematic courtyard vignettes illustrate how three paradigms represent state and synthesize pixels. The strip lists four possible roles for video models. (b) Six research directions cover rendering interfaces, system design, evaluation, and governance.}
\label{fig:open-problems}
\end{figure}

The preceding chapters trace how external specifications help current video models maintain layout, rules, and interactive state (Chapters~\ref{sec:interfaces}--\ref{sec:evaluation}) and contrast that division against implicit end-to-end video world models (Chapter~\ref{sec:other-path}). Looking forward, open questions arise at two levels: structural questions about how video models, code-driven graphics pipelines, and tool-use agents divide responsibilities (Section~\ref{sec:paradigm-open}), and concrete technical directions within the rendering pipeline and its governance (Section~\ref{sec:future-directions}). Figure~\ref{fig:open-problems} summarizes this three-way paradigm boundary and the six research directions.

\subsection{Paradigm-level open questions}
\label{sec:paradigm-open}

By late 2026, interactive world synthesis and visual simulation sit under a three-way tension. On the left, implicit generalist video world models such as Genie~4 and Cosmos~3 aim to internalize geometry, memory, and dynamics inside network weights (Chapter~\ref{sec:other-path}). In the middle, externally specified generative renderers keep state in a program, simulator, or engine and use a video model to synthesize pixels (Chapters~\ref{sec:interfaces}--\ref{sec:evaluation}). On the right, a growing code-native camp skips runtime video diffusion altogether and raises the reverse question: why use a video model once structure is already explicit?

Code-only generation already serves structured domains where executable programs or symbolic SVG code draw every frame directly, including motion graphics, educational explainers, and scientific presentations~\citep{chen2025code2video,zhu2025paper2video,lin2025vcode}, with the strongest system on VibeVideoBench satisfying every core requirement in 76.3\% of tasks~\citep{diao2026vibevideobench}.\footnote{Code2Video~\citep{chen2025code2video} pioneered code-centric educational video, and SenseNova~6.8 releases an open 27B model~\citep{sensetime2026code2video}; unlike Coda-DaVinci~\citep{ji2026codadavinci} (proxies for a video model), these and Code2Video-Compass~\citep{chen2026code2videocompass} render frames directly.} Frontier multimodal coding agents such as Claude Fable~5.2 extend code-only rendering to real-time interactive 3D worlds, authoring single-file HTML/WebGL2/WebGPU environments whose geometry, shaders, and audio are synthesized procedurally at load time without external assets or video diffusion~\citep{anthropic2026fable52,tan2026fablebrowser}. Agent-native asset stacks lower explicit authoring costs further: MeshAxiom generates editable low-poly meshes at a requested face count that agents can assemble into animated scenes, either for direct rasterization or as coarse proxies for a generative renderer~\citep{yu2026meshaxiom}. The same shift reaches robotics. After an independent evaluation found that GPT-6 Astra, used directly as the policy, tops the public RoboDojo board~\citep{zhang2026astrarobodojo}, tool-use agents that operate arms through code and camera images, with no video forecasting, multiplied~\citep{chu2026openrua}. In Anthropic's internal runs Claude Fable~5.2 reaches 64.9\% on the simulated benchmark~\citep{anthropic2026fable52}{}, yet it completes only 24.4\% of physical WetLabs attempts~\citep{mecka2026wetlabfable52}, so real physical contact remains open for pixel-predictive and tool-driven systems alike.

Neither extreme yet subsumes the other. Procedural code achieves deterministic state and high local frame rates, but faces authoring latency, token cost, and visual ceilings on photorealistic humans, natural clutter, and unrigged non-rigid surfaces. This three-way boundary raises two empirical questions that current benchmarks do not yet settle.

\paragraph{Where does runtime neural video rendering remain necessary?}
Current evidence shows that generative renderers earn their place on photoreal completion where finished 3D assets are unavailable or unamortized. On PhysLoop, refining simulator output with Seedance~2.5 raises both task success and realism, while unconditioned Seedance~2.5 looks more real still but succeeds in fewer tasks (73\% against 85\%)~\citep{chen2026physloop}. Economics also depends on asset reuse: commercial games amortize polished 3D environments across long play sessions and already rasterize them, so neural rendering enters as a shading and lighting layer over rasterized frames~\citep{nvidia2026dlss5,nvidia2026dlss5nba2k27}, whereas generative completion pays off where authoring grows with content, as when GameWM turns one engine mechanic into many character-specific interactions~\citep{he2026gamewm}, or for film and drama shots that are seen only once. Leaving room for completion, however, runs into the precision--completion trade-off of Section~\ref{sec:same-problem}: denser controls lower output diversity and carry more of the draft's appearance into the shot~\citep{hou2026worlddraft,nvidia2025cosmostransfer1}. As procedural shaders and agent-native 3D asset tools improve, where each camp wins on total authoring cost, visual fidelity, and interactive latency remains unmeasured on shared tasks that favor neither approach.

\paragraph{What is the durable role of video models in world-building stacks?}
Current systems assign video models at least four distinct roles (Figure~\ref{fig:open-problems}a): (i) an always-on per-frame generative renderer (e.g., Matrix-Game~4.0 and Code World Model~2.0 \citep{zhang2026matrixgame4,wang2026cwm2}), (ii) a lightweight neural shading and lighting layer over rasterized game frames (e.g., DLSS~5 \citep{nvidia2026dlss5,nvidia2026dlss5nba2k27}), (iii) an offline synthesizer of reusable visual assets or previsualizations amortized across sessions, and (iv) a training-time privileged prior or auxiliary objective that is dropped at inference (e.g., PhysOPSD and Fast-WAM \citep{chen2026physopsd,yuan2026fastwam}). Whether frontier systems converge on one of these roles or specialize by domain and asset-reuse horizon remains open.

\subsection{Future research directions}
\label{sec:future-directions}

Within and across these paradigms, the gaps of Chapters~\ref{sec:interfaces}--\ref{sec:other-path} point to six research directions (Figure~\ref{fig:open-problems}b).

\paragraph{1. Unified, minimal sufficient interface contracts and multi-reference routing.}
Current systems arbitrate among conflicting proxies, text, multiple subject references, and visual history mostly through implicit prompts or task-specific masks \citep{fang2026solarrenderer,nvidia2025cosmostransfer1,wu2026wizard,zhang2026matrixgame4}. Under the precision--completion trade-off of Section~\ref{sec:same-problem}, denser proxies weaken text-driven appearance binding while conflicting draft colors still leak into outputs \citep{hou2026worlddraft}. Denser proxies also complicate agent authoring \citep{chen2026vibeprevis}. Promising directions include formal interface contracts that specify frame rate, coordinate conventions, identity encoding, and precedence rules across multiple references and structural streams. Two further directions are dynamic mid-stream switching between coarse and fine proxy granularities \citep{wang2026cwm2} and systematic maps from task fidelity requirements to minimal sufficient representations (Experiment~A in Section~\ref{sec:protocol}).

\paragraph{2. Entity-indexed long-horizon appearance memory.}
Sliding KV windows eventually evict off-screen scene details \citep{wang2026cwm2}, and short-window distilled rollouts accumulate appearance drift unless explicitly re-anchored \citep{zhao2026referenceforcing}. Keying appearance memory by the external system's persistent entity identities---combining slot-based identity tokens \citep{huang2026pwm,wu2026wizard} with geometry-aligned 3D retrieval \citep{mallya2020wcvid2vid,zhang2026matrixgame4}---would restore a character's appearance on re-entry and discard destroyed entities, so that stale pixels do not override state changes (Section~\ref{sec:memory}). Mallea, MemoRenderer, and M2R already key appearance memory by entity or surface \citep{liu2026mallea,lin2026memorenderer,shin2026m2r}, but none yet discards the memory of destroyed entities.

\paragraph{3. Hybrid procedural-code and lightweight neural rendering.}
Procedural WebGPU/rasterization and neural video rendering need not exclude each other. Hybrid stacks can let coding agents author deterministic geometry, shaders, and reusable environments while invoking generative rendering selectively for photoreal lighting and materials, non-rigid character interactions \citep{he2026gamewm}, or regions where procedural shaders fall short. Investigating adaptive per-entity or per-region hand-offs between classical rasterization and neural completion \citep{ji2026codadavinci} connects the graphics and video-model communities.

\paragraph{4. Sub-chunk, VAE-free interactive serving on accessible hardware.}
Tier~3b renderers built on 33B backbones still need multi-GPU nodes to run in real time, and chunk duration $T_{\mathrm{chunk}}$ plus 3D VAE decoding remain primary contributors to input-to-photon latency (Section~\ref{sec:latency}). Emerging directions include compact 1--5B few-step backbones, decoder-free and direct pixel-space heads that eliminate multi-frame VAE blocking (Section~\ref{sec:codecs}), speculative execution of likely next chunks, and consumer-GPU serving stacks that report standardized input-to-photon latency alongside throughput.

\paragraph{5. Online closed-loop verification and cross-paradigm ground-truth benchmarks.}
Because external state is known, adherence monitors that extract $\obsfn_f(Y\chunk{k})$ online for each specified factor $f$ and trigger re-generation, stronger guidance, or a fallback render pass could close the loop at runtime \citep{fan2026harness}. Fitting pixel-level verification within interactive latency budgets remains unsolved, and execution logs shown to a judge can contaminate its verdicts \citep{xu2026dontreadlog}. On evaluation, the field lacks licensed, cross-engine benchmarks that pair multiple exported proxy interfaces with photoreal ground truth for transfer to unseen engines and representations (Section~\ref{sec:protocol}), as well as unified protocols that compare end-to-end video models, generative renderers, and procedural code on identical tasks and end-to-end authoring cost.

\paragraph{6. Multimodal, multi-viewer consistency and rights-aware data governance.}
Extending external control beyond single-view RGB requires audio synchronized with external events \citep{minimax2026h3,lu2026streamrender}, exact programmatic text and HUD overlays \citep{huang2026edenlive}, and real-time multi-view consistency for shared multi-player states \citep{zhang2026matrixgame4,li2026cocodeworld}. Because tiers~1--3 rely on human likeness references and recorded commercial game footage, open governance questions concern subject consent for identity references, watermarking and provenance of rendered outputs, and transparent licensing of game-recorded and multi-source training corpora.

\section{Conclusion}
\label{sec:conclusion}

Across modern video generation, decisions about what a scene contains and how it unfolds are steadily moving upstream of the video model, which increasingly acts as a \emph{generative renderer}. Along the \emph{specification ladder}, prompts and rewritten captions describe scenes in words at tier~0, reference portraits lock in who appears at tier~1, and multimodal inputs combine portraits, reference clips, audio, and timed text at tier~2. At tier~3, artists, coding agents, game engines, and simulators build frame-aligned spatial proxies from an explicit scene state. These tiers classify specifications, not historical stages, since tier~3 grew out of computer graphics and video translation and not out of subject customization. Even so, the geometry and appearance threads now meet in unified interfaces, where spatial proxies settle layout and motion while visual references supply character identity and look.

At tier~3, this division of labor works because each side compensates for the other's weaknesses. An external program, engine, or simulator keeps scene state inspectable, editable, replayable, and checkable, while a pretrained video prior fills in realistic surfaces, lighting, cloth, and hair from rough proxies, so no finished 3D assets are needed. Several practical lessons run through Chapters~\ref{sec:interfaces}--\ref{sec:evaluation}. Interface design trades ease of building proxies against geometric precision, and renderers must follow a rough block-out's trajectories but not copy its stiff placeholder motion or color. Training data quality depends on frame-level alignment, anti-leakage proxy construction, and visibility-matched annotations. Few-step distillation must preserve structural adherence explicitly, not just visual quality. In streaming tier~3b systems, rolling caches must subordinate visual memory to updated state, and evaluation must report input-to-photon latency, which chunk duration and codec delay bound from below, separately from frame rate.

Whether this division lasts is an empirical question. The division would fold back toward end-to-end generation under the three conditions of Section~\ref{sec:when-e2e}, and code-native graphics could take over tasks that need no neural synthesis at runtime. Counterfactual state-boundary probes \citep{luo2026fliptest}, factor-level adherence suites, and comparisons of total authoring cost can test whether these conditions hold, and with them which role video models end up playing, from always-on renderer to neural shading layer, offline asset synthesizer, or training-time scaffold. Where the division holds, the most consequential work lies at the hand-offs collected in Chapter~\ref{sec:challenges}, from interface contracts and entity-indexed memory to verification benchmarks and data governance. Making video models dependable rendering infrastructure will depend on that work as much as on scaling the generators.

\clearpage
\begingroup
\raggedright
\setlength{\bibsep}{2pt}
\bibliographystyle{unsrtnat}
\bibliography{references,references_extra}
\endgroup
\clearpage
\appendix
\section{Detailed Comparison Records}
\label{app:presentation-details}
Tables~\ref{tab:backbones}--\ref{tab:evidence-context} supplement the compact main-text tables with the backbone inventory across tier-3 renderers, detailed causal training and runtime recipes, and broader within-paper conditioning ablations.
\begingroup
\setlength{\intextsep}{6.5pt plus 2pt minus 2pt}
\setlength{\abovecaptionskip}{4pt}
\setlength{\belowcaptionskip}{3pt}
\begin{table}[H]
\centering\scriptsize
\caption{\textbf{Base video backbones across surveyed tier-3 renderers.} Two open families (Wan and MiniMax-H3) anchor the majority of recent systems, and the injection pathway each family exposes natively strongly shapes how downstream renderers condition on structure (Section~\ref{sec:injection-sites}). UND/GEN~=~understanding/generation.}
\label{tab:backbones}
\setlength{\tabcolsep}{2.8pt}
\renewcommand{\arraystretch}{1.18}
\begin{tabularx}{\linewidth}{@{}L{30mm}L{38mm}Y@{}}
\toprule
\cmphead{Backbone} & \cmphead{Native conditioning interface} & \cmphead{Surveyed tier-3 renderers}\\
\midrule
\cmpmethod{Wan family}{wan2025wan} & Control latents in Fun-Control \citep{alibabapai2025wan22fun}; VACE context blocks \citep{jiang2025vace}; camera adapters & ControlHair \citep{lin2025controlhair}, VerseCrafter \citep{zheng2026versecrafter}, Coarse-to-Real \citep{gomeznogales2026c2r}, RealWonder \citep{liu2026realwonder}, RealMaster \citep{cohenbar2026realmaster}, Gen.\ World Renderer \citep{huang2026gwr}, DriveCtrl \citep{zhao2026drivectrl}, ProxyUp \citep{zhou2026proxyup}, AlayaRenderer-Flash \citep{lin2026alayaflash}, Closing the Loop \citep{ma2026closingloop}, DAR \citep{chen2026dar}, RGBX-Next \citep{zeng2026rgbxnext}, Magpie \citep{zhan2026magpie}, Proxy2World \citep{xu2026proxy2world}, GenCine \citep{zhang2026gencine}, EdenLive \citep{huang2026edenlive}, Matrix-Game~4.0 \citep{zhang2026matrixgame4}, NeuralSRender \citep{lu2026neuralsrender}, DeXplicit \citep{lee2026dexplicit} (VACE / Causal-rCM), BoxWorld \citep{wu2026boxworld} (via LongLive \citep{yang2025longlive}), Wizard \citep{wu2026wizard}, Fight World Model \citep{li2026fightwm}, GSExplorer \citep{yu2026gsexplorer}, GameWM (5B/14B) \citep{he2026gamewm}, ContextRenderer (5B/14B) \citep{wang2026contextrenderer}, MemoRenderer (1.3B) \citep{lin2026memorenderer}\\
\cmpmethod{MiniMax-H3 (33B)}{minimax2026h3} & Unified Ref2VA sequence; H3 ControlNet-Union / LoRA adapters & Code World Model \citep{chen2026cwm}, Streaming CWM \citep{liao2026streamingcwm}, LynnReal-Omni \citep{mao2026lynnreal}, CoDeR \citep{fang2026coder}, WorldWeave \citep{huang2026worldweave}, Code Video Model \citep{cvm2026codevideomodel}, Stateful Harness \citep{chan2026statefulharness}, SolarRenderer \citep{fang2026solarrenderer}, AnyGameRenderer \citep{liu2026anygamerenderer}, UniWorld \citep{zhang2026uniworld}, Video-Coder \citep{wang2026videocoder}, StreamRender-H3 \citep{lu2026streamrender}, CoCode-World \citep{li2026cocodeworld}, GameWM (33B) \citep{he2026gamewm}, Code World Model~2.0 \citep{wang2026cwm2}, ContextRenderer (33B) \citep{wang2026contextrenderer}, Eidetic CWM \citep{tian2026eideticcwm}\\
\cmpmethod{Cosmos family}{nvidia2025cosmostransfer1,nvidia2026cosmos3} & Modality-specific control branches; UND/GEN sequence towers & Cosmos-Transfer1 \citep{nvidia2025cosmostransfer1}, AgentGarten \citep{chi2026agentgarten}, BodyBridge \citep{azer2026bodybridge}, M2R (Cosmos3-Nano, 8B) \citep{shin2026m2r}\\
\cmpmethod{CogVideoX / SVD / SD}{blattmann2023svd} & Latent channel concat., ControlNet, or hybrid self-attention & Diffusion as Shader \citep{gu2025das}, LightCrafter \citep{guo2026lightcrafter} (CogVideoX); DiffusionRenderer \citep{liang2025diffusionrenderer} (SVD); X2Video \citep{huang2025x2video}, FrameDiffuser \citep{beisswenger2025framediffuser} (SD)\\
\cmpmethod{LingBot-World}{robbyant2026lingbot} & Dedicated camera conditioning branch & Programmable World Model \citep{huang2026pwm}\\
Trained from scratch & \gropen & PlayGen2 \citep{zhang2026playgen2} (cross-attending to depth/semantic projections of a learned explicit state)\\
Other / undisclosed & Draft-conditioned video editor; undisclosed & VideoCoCo \citep{li2026videococo} (OmniWeaving editor); Mallea \citep{liu2026mallea} (undisclosed)\\
\bottomrule
\end{tabularx}
\end{table}

{\scriptsize
\setlength{\tabcolsep}{2.2pt}
\renewcommand{\arraystretch}{1.07}
\setlength{\LTcapwidth}{\linewidth}
\begin{longtable}{@{}L{20.8mm}L{25.5mm}L{21.5mm}L{24.5mm}L{37.2mm}L{22.5mm}@{}}
\caption{\textbf{Detailed architecture and training recipes} across causal, sequential, and learned-state renderers (corresponding to Table~\ref{tab:archtrain}, whose abbreviations apply here). bd.\ = bidirectional; CD = consistency distillation; MFD = Mean Flow Distillation; VDN = Video DeltaNet; RRE = Relative Ray Encoding; UND/GEN = understanding/generation towers; $H{+}C$ = clean history and current proxy; NR = not reported in primary sources.}\label{tab:archtrain-detail}\\
\toprule
\cmphead{System} & \cmphead{Conditioning \& align.} & \cmphead{Trainable params.} & \cmphead{Causal conversion} & \cmphead{Few-step distillation} & \cmphead{Memory \& codec} \\
\midrule
\endfirsthead
\toprule
\cmphead{System} & \cmphead{Conditioning \& align.} & \cmphead{Trainable params.} & \cmphead{Causal conversion} & \cmphead{Few-step distillation} & \cmphead{Memory \& codec} \\
\midrule
\endhead
\bottomrule
\endfoot
Code World Model \citep{chen2026cwm} & H3 Ref2VA; 11 proxy frames to MLLM & Rank-128 LoRA, 50 blocks ($\approx$596M) & None (124-frame win., 34 overlap) & None (20 Euler steps) & First-frame anchor per win.; full VAE \\
FrameDiffuser \citep{beisswenger2025framediffuser} & ControlNet (10 ch.) + ControlLoRA & ControlNet; ControlLoRA r64 & Frame-AR; 50\% self-conditioning & None (10 DPM-Solver steps) & Previous frame + irradiance \\
RealWonder \citep{liu2026realwonder} & Sim.\ optical flow + coarse RGB concat. & LoRA on Wan2.1 & Autoregressive rollout & Distribution matching to 4 steps & First frame + reconstructed 3D sim. \\
AlayaRenderer-Flash \citep{lin2026alayaflash} & G-buffer latents at widened patch embed & Full DiT + tiny codecs & Chunk-AR w/\ tiered history & Guidance $\rightarrow$ prog.\ (32$\rightarrow$4) $\rightarrow$ MFD + GAN & 3-tier history + anchor; tiny codecs \\
Closing the Loop \citep{ma2026closingloop} & Engine depth via VACE + camera poses & None (training-free on causal VACE) & Base: causal Wan-VACE & Base: Self-Forcing DMD & Pose-retrieved KV + depth reprojection bias \\
Magpie \citep{zhan2026magpie} & White-box via history cross-attention & \grnr & Chunk-wise AR (5 latents) & Pyramid distill to 3 steps + SF & Anchor + FOV-retrieved + recent; LightTAE \\
Programmable WM \citep{huang2026pwm} & Copied-block ControlNet; ID/sem./dir. & Control branch + cross-chunk & Chunk-AR, bidir.\ in chunk & \grnr & Multi-scale hist.\ + spatial memory \\
AgentGarten \citep{chi2026agentgarten} & Seq.\ concat.; shared RoPE; zero-init & GEN tower (UND frozen) & Two-copy parallel teacher forcing & Adversarial Forcing (DMD + replay + R1/R2) & 49-frame KV window; tiny decoder \\
EdenLive \citep{huang2026edenlive} & Fine-tuned DINOv3 ch.\ concat. & Generator (5B / 14B) & Two-copy TF, bounded context & Self-Forcing DMD w/\ rollout--replay (4 steps) & Sink + rolling KV; RoPE shift; LightTAE \\
SolarRenderer (causal) \citep{fang2026solarrenderer} & Structural latents at video RoPE; untyped & Control LoRA r384 + causal LoRA & TF; $\le$5-latent blocks see 5 prior & Structure-guided DM ($w{=}1.5$, 4 steps) & Fixed-window KV; training-free streaming H3 VAE \\
Matrix-Game 4.0 \citep{zhang2026matrixgame4} & 148-ch.\ patch concat.; dyn.\ captions & Full 5B model per game & Causal Forcing++ stage 1 & Causal CD + asymmetric DMD (1--2 steps) & 3 pose-retrieved + 20 chunks; TAEHV \\
UniWorld \citep{zhang2026uniworld} & Shared-timeline rolling depth latents & 5-block H3 ControlNet-Union & Noise-aligned overlapping windows & VDN hybrid attention (DMD, 8 steps) & Bitwise-identical committed latents \\
BoxWorld \citep{wu2026boxworld} & Box-masked gated cross-attention & Module (S1); LoRA r16/r64 (S2--3) & DF (stage 1) $\rightarrow$ TF (stage 2) & Self-Forcing DMD, 400 iters.\ (4 steps) & LongLive frame sink + short window \\
Wizard \citep{wu2026wizard} & Proxy concat.\ + ref.\ tokens + masks & DiT (VAE, UMT5 frozen) & Teacher forcing (10k steps) & Causal CD w/\ EMA + DMD (2 steps) & 20 latents + sink; masks stale IDs \\
GSExplorer \citep{yu2026gsexplorer} & Multimodal 3DGS adapter + ray branch & Adapter + RRE (10k), then +DiT (20k) & Step-wise AR coupled w/\ SLAM & None reported & Persistent filtered 3DGS-SLAM map \\
StreamRender-H3 \citep{lu2026streamrender} & Semantic ref.\ video w/\ prefix mask & Ref2VA fine-tune; LoRA critic & TF $\rightarrow$ Resampling Forcing & Streaming DMD + guidance fit (2 steps) & Sink + recent KV; 1.62B causal H3 VAE \\
Streaming CWM \citep{liao2026streamingcwm} & CWM proxy via H3 Ref2VA & LoRA on released CWM & Diffusion Forcing, noisy history & Self-Forcing DMD (4 steps) & 6-chunk KV w/\ RoPE rotation; full VAE \\
GameWM \citep{he2026gamewm} & H3 Ref2VA (33B); temporal prefix (5B/14B) & r128 LoRA (14B/33B); full FT (5B) & Teacher-forced AnyFlow \citep{gu2026anyflow} (5-lat.\ chunks) & Proxy-conditioned DMD + SGF (4 steps) & Anchor + sheet + 5-chunk window \\
Code World Model 2.0 \citep{wang2026cwm2} & H3 ref.\ pathway + RoPE; GFT ($\beta{=}2$) & Full 33.12B causal DiT (bd.\ LoRA) & TF $\rightarrow$ detached Resampling Forcing & RF-DMD + GAN $\rightarrow$ cont.\ SF-DMD (4 steps) & Sink + clean $H{+}C$ KV; TAE + causal dec. \\
ContextRenderer \citep{wang2026contextrenderer} & Shared local RoPE; DCL + CRFA alignment & Flow-matching DiT (Wan 5B/14B; H3 33B) & Chunk-AR w/\ dynamic context & None (30--50 flow steps) & Anchor + Recurrent History Compression \\
M2R \citep{shin2026m2r} & Proxy latents added through a zero-init patch embedding; keys via MLP & Cosmos3-Nano video tower (8B) & Causal Forcing++ (8-frame chunks) & Self Forcing to 2 steps, then memory distillation from a full-context teacher & Sink + 1-chunk window + $\le$2 mesh-surface KV tokens per token; FastVAE \\
MemoRenderer \citep{lin2026memorenderer} & Ch.\ concat.\ of normal, instance, world- and canonical-coordinate map latents & Wan2.1 1.3B generator & Teacher-forcing SFT, 3-latent chunks & Self-Gradient Forcing: DMD + LPIPS (4 steps) & Sink + 8 recent + instance KV bank (geometry retrieval); TinyVAE \\
DeXplicit \citep{lee2026dexplicit} & Transported 3D point appearance scaffold & 3D dynamics net + video DiT & Causal block conditioning on history & 2-step causal post-training (57$\times$ speedup) & Generated RGB history + metric 3D cloud \\
PlayGen2 \citep{zhang2026playgen2} & Depth/semantics + RGB-history x-attn. & Scratch DiT; VAE frozen & Mixed recorded/generated history & None (8 sampling steps) & 4 RGB frames + occupancy/entity grid \\
\end{longtable}}

\begin{table}[H]
\centering\scriptsize
\caption{\textbf{Broader within-paper comparisons of structural and reference conditioning.} The setting, intervention, observation, and reported takeaway are recorded for each study.}\label{tab:evidence-context}
\setlength{\tabcolsep}{2.8pt}
\renewcommand{\arraystretch}{1.16}
\begin{tabularx}{\linewidth}{@{}L{23mm}L{25mm}L{34mm}YL{21mm}@{}}
\toprule
\cmphead{Study} & \cmphead{Setting} & \cmphead{Ablated factor} & \cmphead{Reported result} & \cmphead{Takeaway} \\
\midrule
SolarRenderer \citep{fang2026solarrenderer} & MiniMax-H3 33B; mixed proxies & Native reference pathway vs.\ ControlNet branch & Auto.\ control 48.0 vs.\ 46.8; stability 91.6 vs.\ 90.5; quality 59.6 vs.\ 60.2 & In-context $\gtrsim$ branch \\
SolarRenderer & Same (half res.) & Shared vs.\ separate RoPE; full vs.\ half proxy res. & Shared RoPE 46.6 vs.\ 46.4; full res.\ control 48.0 vs.\ 46.6 & Aligned RoPE \& res.\ help \\
DAR \citep{chen2026dar} & Wan2.2-Fun-5B; animated mesh & Tracking + world position vs.\ camera-space depth & Replacing world position with depth drops PSNR by 1.26--1.55\,dB across checkpoints & World coords $>$ depth \\
BodyBridge \citep{azer2026bodybridge} & Cosmos; CARLA pedestrians & Canonical SMPL correspondence vs.\ depth / normal maps & +22\% near-range PCK@0.5 over depth; $-18\%$ body flips vs.\ normal maps & Body corr.\ $>$ depth/normals \\
Magpie \citep{zhan2026magpie} & Wan2.2-5B; white-box RGB & Latent embed vs.\ AdaLN vs.\ history cross-attention & Embed suppresses detail; AdaLN breaks chunk seams; cross-attention adopted & X-attn.\ preferred \\
Coarse-to-Real \citep{gomeznogales2026c2r} & Wan 14B; DINOv3 features & Element-wise addition vs.\ multi-head cross-attention & Addition matches or outperforms cross-attention at lower cost & Addition $\gtrsim$ x-attn. \\
RGBX-Next \citep{zeng2026rgbxnext} & Wan2.1; G-buffers & Typed frame-wise seq.\ concat.\ vs.\ channel concat. & Higher generality, visual quality, and faster convergence for sequence concat. & Seq.\ $>$ ch.\ concat. \\
BoxWorld \citep{wu2026boxworld} & LongLive; 2D boxes & Spatial box mask \& entity attributes vs.\ unmasked / generic & Mask: mIoU 0.572 vs.\ 0.291 (FVD 62 vs.\ 79); attributes: 0.572 vs.\ 0.323 & Masks \& ID text vital \\
EdenLive \citep{huang2026edenlive} & Wan 5B; mixed proxies & Fine-tuned vs.\ frozen pretrained DINOv3 encoder & Lower camera rotation error and cleaner proxy-to-detail transfer & Task-tuned encoder helps \\
\bottomrule
\end{tabularx}
\end{table}

\endgroup

\section{Master Table}
\label{app:master}

Table~\ref{tab:master} consolidates the systems surveyed across tiers~1--3 under a shared comparison schema: what content decisions occur upstream, what conditioning signals enter the video model, which component holds persistent state, how conditions are injected, what training data are used, and whether generation runs at interactive rates. The 54 tier-3 systems split into 27 clip-level systems at tier~3a and 27 streamed or stateful systems at tier~3b, and the table ends with 18 representative reference systems from tiers~1--2.

{\scriptsize
\setlength{\tabcolsep}{2.2pt}
\renewcommand{\arraystretch}{1.11}
\begin{longtable}{@{}L{26.5mm}L{24.5mm}L{26mm}L{15mm}L{19.5mm}L{20.5mm}L{13mm}@{}}
\caption{\textbf{Master comparison table across surveyed generative renderers and reference-conditioned systems.} \textbf{RT} reports whether interactive-rate throughput is achieved, which is orthogonal to the split between tiers~3a and~3b (Section~\ref{sec:ladder}): \emph{Stream var.} and \emph{Causal var.} (under tier~3a) denote pre-fixed clip renderers that also report a secondary tier~3b streaming or causal variant; \emph{Flash var.} (under tier~3b) denotes a distilled low-step variant; NR~=~undisclosed or not reported in primary sources. SF~=~Self Forcing; DVA/ACG~=~drift-adaptive value amplification / anchor contrast guidance; DUV~=~packed depth--semantics video; VDA~=~Video Depth Anything; VRU~=~vulnerable road user.}\label{tab:master}\\
\toprule
\cmphead{System} & \cmphead{Settled upstream} & \cmphead{Renderer inputs} & \cmphead{State owner} & \cmphead{Injection} & \cmphead{Training data} & \cmphead{RT} \\
\midrule
\endfirsthead
\toprule
\cmphead{System} & \cmphead{Settled upstream} & \cmphead{Renderer inputs} & \cmphead{State owner} & \cmphead{Injection} & \cmphead{Training data} & \cmphead{RT} \\
\midrule
\endhead
\bottomrule
\endfoot
\cmpgroup{7}{Tier 3a: Externally constructed structure, fixed per clip before sampling (27 systems)}
Diffusion as Shader {\tiny\textcolor{grblue}{\citep{gu2025das}}} & 3D mesh, motion, camera & 3D point-tracking video, first frame & 3D scene / mesh & Channel concat. & $<\!10$k synthetic + real clips & \grcross \\
DiffusionRenderer {\tiny\textcolor{grblue}{\citep{liang2025diffusionrenderer}}} & Geometry, PBR materials, light & 5 G-buffers, env.\ map & Scene renderer & Concat.\ + light x-attn. & Synthetic + auto-labeled real & \grcross \\
Cosmos-Transfer1 {\tiny\textcolor{grblue}{\citep{nvidia2025cosmostransfer1}}} & Segmentation, depth, edges & Multimodal control videos, text & Simulator / workflow & Modality branches & Large-scale video + sim.\ pairs & \grcross \\
ControlHair {\tiny\textcolor{grblue}{\citep{lin2025controlhair}}} & Strand physics, wind, motion & Simulated hair maps, portrait & Blender physics & Conv.\ + DiT LoRA & 10k curated hair clips & \grcross \\
X2Video {\tiny\textcolor{grblue}{\citep{huang2025x2video}}} & Geometry, PBR intrinsics, light & 5 intrinsic channels, ref.\ image, text & 3D interior scene & Input fusion + hybrid attn. & InteriorVideo + InteriorNet & \grcross \\
VerseCrafter {\tiny\textcolor{grblue}{\citep{zheng2026versecrafter}}} & Static cloud + 3DGS paths & Rendered 4D control maps, text & 4D world scaffold & GeoAdapter branch & VerseControl4D (35k real) & \grcross \\
Coarse-to-Real {\tiny\textcolor{grblue}{\citep{gomeznogales2026c2r}}} & Urban layout, trajectories & Coarse CG as DINOv3 features, text & Crowd / traffic sim. & Additive features & 240k real + 1.3k synth.\ pairs & \grcross \\
RealMaster {\tiny\textcolor{grblue}{\citep{cohenbar2026realmaster}}} & Scene geometry, dynamics, IDs & Engine RGB render, text & 3D engine (GTA V) & IC-LoRA token concat. & Anchor-propagated VACE pairs & \grcross \\
Gen.\ World Renderer {\tiny\textcolor{grblue}{\citep{huang2026gwr}}} & Geometry, surface materials & 5 G-buffers, text & Game engine & Channel concat. & 4M AAA game frames & \grcross \\
DriveCtrl {\tiny\textcolor{grblue}{\citep{zhao2026drivectrl}}} & Road layout, agent dynamics & Simulator depth, style ref., text & Driving simulator & Dual-noise Fun-Control & Cityscapes + Waymo depth pairs & \grcross \\
ProxyUp {\tiny\textcolor{grblue}{\citep{zhou2026proxyup}}} & Foreground physics / motion & Coarse proxy RGB + fg.\ mask, text & Physics sim.\ / clip & Training-free inv. & None (frozen Wan2.2) & \grcross \\
LightCrafter {\tiny\textcolor{grblue}{\citep{guo2026lightcrafter}}} & Relit PBR geometry \& light & Relit PBR proxy video, text & PBR renderer & Proxy latent fusion & Synthetic pairs + unpaired real & \grcross \\
VideoCoCo {\tiny\textcolor{grblue}{\citep{li2026videococo}}} & Physics-consistent 3D scene & Blender clay draft video, text & Coding agent (Blender) & Draft video editor & VideoCoCo-3K paired clips & \grcross \\
DAR {\tiny\textcolor{grblue}{\citep{chen2026dar}}} & Animated mesh, camera path & Neural 4D G-buffer, Pl\"ucker rays, ref. & 4D mesh scene & Widened cam.\ branch + LoRA & Synthetic + 4D dynamic scenes & \grcross \\
RGBX-Next {\tiny\textcolor{grblue}{\citep{zeng2026rgbxnext}}} & Geometry, materials, irradiance & G-buffers, irradiance, text & Renderer & Typed seq.\ concat. & Real videos w/\ est.\ G-buffers & Stream var. \\
Code World Model {\tiny\textcolor{grblue}{\citep{chen2026cwm}}} & World state, rules, camera & Depth + semantic-ID proxy, anchor, text & Coding agent + code & H3 ref.\ + LoRA & GTA V pairs (9.4k clips) & \grcross \\
WorldWeave {\tiny\textcolor{grblue}{\citep{huang2026worldweave}}} & Metric terrain, placed 3D assets & Queried metric depth + mask, style ref. & Versioned 3D world & Depth adapter (H3) & Read-only world queries & \grcross \\
Proxy2World {\tiny\textcolor{grblue}{\citep{xu2026proxy2world}}} & Coarse layout, camera path & Proxy depth, camera, first frame & 3D scene editor & Hybrid early denoising & Posed RGB-D (no proxy pairs) & \grcross \\
GenCine {\tiny\textcolor{grblue}{\citep{zhang2026gencine}}} & 3D handles, camera trajectory & Handle ID + 3D world-pos.\ maps, image & 3D scene scaffold & Guidance branch + LoRA & 45k real + 5k synthetic clips & \grcross \\
Code Video Model {\tiny\textcolor{grblue}{\citep{cvm2026codevideomodel}}} & Layout, motion, physics, camera & Three.js proxy video, ref.\ image & Agent program & H3 early-step (25\%), training-free & None (frozen MiniMax-H3) & \grcross \\
BodyBridge {\tiny\textcolor{grblue}{\citep{azer2026bodybridge}}} & Road geometry + articulated VRUs & Depth + SMPL correspondence + masks & CARLA simulator & Cosmos body branch & 1.65k CARLA-HABIT clips & \grcross \\
SolarRenderer {\tiny\textcolor{grblue}{\citep{fang2026solarrenderer}}} & Layout, geometry, bodies, camera & Any structural video, optional 1st frame & Engine or agent & H3 ref.\ + r384 LoRA & 136k aligned clips (8 sources) & Causal var. \\
NeuralSRender {\tiny\textcolor{grblue}{\citep{lu2026neuralsrender}}} & Driving geometry \& materials & 5 G-buffers, weather/time text & Driving simulator & Projector + 2-stage LoRA & GenReal synth.\ + est.\ real & \grcross \\
AnyGameRenderer {\tiny\textcolor{grblue}{\citep{liu2026anygamerenderer}}} & Entities, layout, game timing & Crude gameplay RGB, style ref., text & Agent-made game & H3 ref.\ + LoRA & 10k pairs (38 agent games + UE) & \grcross \\
Video-Coder {\tiny\textcolor{grblue}{\citep{wang2026videocoder}}} & Multi-turn 3D scene \& motion & Blender white-box draft video, text & RL coding agent & Frozen H3 ref.\ pathway & SFT-6k + RL-2k (agent side) & \grcross \\
CoCode-World {\tiny\textcolor{grblue}{\citep{li2026cocodeworld}}} & Shared 3D scene, 2-player cams.\ \& IDs & Paired 3D proxy videos, joint ref., text & Shared map + engine & H3 2-view ref.\ + LoRA & 7,846 2-player GTA V clips & \grcross \\
Eidetic CWM {\tiny\textcolor{grblue}{\citep{tian2026eideticcwm}}} & Static code scene, camera route & Gray proxy + 3DGS appearance render, recent frames, text & Code state + 3DGS memory & H3 ref.\ blocks + LoRA & \grnr & \grcross \\
\cmpgroup{7}{Tier 3b: Externally constructed structure, streamed or updated across stateful turns (27 systems)}
FrameDiffuser {\tiny\textcolor{grblue}{\citep{beisswenger2025framediffuser}}} & Geometry, materials, lighting & 9 G-buffer ch.\ + irradiance, prev.\ frame & Game engine & ControlNet + LoRA & UE5 per-environment captures & \grcross\ ($\approx\!1$\,FPS) \\
RealWonder {\tiny\textcolor{grblue}{\citep{liu2026realwonder}}} & 3D forces, rigid/fluid physics & Sim.\ optical flow + coarse RGB, image & Physics simulator & Flow concat.\ + LoRA & Distilled flow-conditioned data & \grmark\ (13\,FPS) \\
AlayaRenderer-Flash {\tiny\textcolor{grblue}{\citep{lin2026alayaflash}}} & Geometry, PBR materials & 5 G-buffers, switchable prompt & Game / physics engine & Channel concat. & Wukong + SuperTuxKart captures & \grmark\ (32\,FPS) \\
Closing the Loop {\tiny\textcolor{grblue}{\citep{ma2026closingloop}}} & Scene geometry, camera poses & Engine depth, camera poses, KV loop & 3D engine & Causal VACE + attn.\ bias & None (training-free on SF base) & \grmark \\
Magpie {\tiny\textcolor{grblue}{\citep{zhan2026magpie}}} & Layout, rules, state, motion & White-box RGB, init.\ frame + prompt & UE game engine & History x-attn. & 300\,h human UE sessions & \grmark\ (1.55\,s) \\
Programmable WM {\tiny\textcolor{grblue}{\citep{huang2026pwm}}} & Entities, states, rules, camera & ID / sem.\ / dir.\ maps, cam., 1st frame & Agent-coded engine & Spatial ControlNet & Cyberpunk, Forza, GTA V & \grcross \\
LynnReal-Omni {\tiny\textcolor{grblue}{\citep{mao2026lynnreal}}} & Scene renders, multimodal refs. & Typed 3D renders, image/audio refs., text & Agentic workflow & Typed H3 sequence & Curated multi-shot corpus & Flash var. \\
CoDeR {\tiny\textcolor{grblue}{\citep{fang2026coder}}} & Executable world rules \& multi-agent & White-box Canny + depth, text, reg.\ obs. & 5-role coding agents & ControlNet + LoRA (H3) & Visual Cue Hacking synth.\ tuples & \grcross \\
AgentGarten {\tiny\textcolor{grblue}{\citep{chi2026agentgarten}}} & Scene program, interactive state & Depth or normals, ref.\ frame, text & Simulators / code & In-context seq.\ concat. & Simulated + augmented est.\ video & \grmark\ ($>\!35$\,FPS) \\
EdenLive {\tiny\textcolor{grblue}{\citep{huang2026edenlive}}} & Game state, layout, live events & Proxy as DINOv3 features, 1st frame, text & Upstream program & Feature ch.\ concat. & Paired + self-paired video & \grmark\ (74\,FPS) \\
Mallea {\tiny\textcolor{grblue}{\citep{liu2026mallea}}} & Object rules, edits, user steering & White-box + depth/edges, obj.\ tex.\ mem. & Coding agent & \grnr & Agent-constructed episodes & \grcross \\
Stateful Harness {\tiny\textcolor{grblue}{\citep{chan2026statefulharness}}} & Hidden state, combat/quest rules & 3D preview clip, 1st frame, compiled text & Rule harness & Frozen H3 video ref. & None (frozen MiniMax-H3) & \grcross \\
Matrix-Game 4.0 {\tiny\textcolor{grblue}{\citep{zhang2026matrixgame4}}} & Rules, state, layout, motion, cam. & Low-poly RGB, dyn.\ caption, mem.\ frames & UE5 game engine & 148-ch.\ patch concat. & 1,712\,h paired UE5 captures & \grmark\ (83\,FPS) \\
DeXplicit {\tiny\textcolor{grblue}{\citep{lee2026dexplicit}}} & Hand actions $\rightarrow$ metric 3D state & Projected 3D point scaffold, history & Learned 3D dynamics & Scaffold fusion (2-step) & HOT3D, OakInk2, PhysTwin & \grmark \\
UniWorld {\tiny\textcolor{grblue}{\citep{zhang2026uniworld}}} & Rolling depth trajectory, edits & Windowed depth latents, ref.\ image, text & Simulator / depth state & H3 ControlNet-Union & Sim.\ + VDA-annotated long clips & \grmark\ (14+\,FPS) \\
BoxWorld {\tiny\textcolor{grblue}{\citep{wu2026boxworld}}} & Object boxes, attributes, status & Per-frame 2D boxes + status tokens, text & Coding-agent engine & Box-masked x-attn. & VideoGen-1M, 4DNeX, 4k gameplay & \grmark\ (21\,FPS) \\
Wizard {\tiny\textcolor{grblue}{\citep{wu2026wizard}}} & Geometry, skeletons, combat state & Height/slot/depth proxy, char.\ refs. & Agentic framework & Concat.\ + ref.\ + masks & 50.3\,h Elden Ring, UE, WildWorld & \grmark\ (20\,FPS) \\
Fight World Model {\tiny\textcolor{grblue}{\citep{li2026fightwm}}} & Hit resolution, HP, skill windows & Fighter boxes, action stripes, HP, refs. & Fighting-game engine & Gated token concat. & FightWorld Corpus (187 chars.) & \grcross \\
GSExplorer {\tiny\textcolor{grblue}{\citep{yu2026gsexplorer}}} & Persistent SLAM-updated 3DGS & 3DGS multimodal renders + relative rays & 3DGS-SLAM backend & Adapter + ray branch & 293k degraded-3DGS pairs & \grcross \\
PlayGen2 {\tiny\textcolor{grblue}{\citep{zhang2026playgen2}}} & Occupancy grid + entity 3D states & Projected depth, semantics, 4 RGB frames & Learned explicit state & Scene/history x-attn. & Doom state-observation rollouts & \grcross\ (6.2\,FPS) \\
StreamRender-H3 {\tiny\textcolor{grblue}{\citep{lu2026streamrender}}} & Track map, physics, racing rules & 13-class semantic stream, ref., narration & Code game engine & H3 ref.\ + DMD & 10k H3-generated racing clips & \grmark\ (8$\times$ GB200) \\
Streaming CWM {\tiny\textcolor{grblue}{\citep{liao2026streamingcwm}}} & Driving state, layout, camera & CWM depth+semantic proxy, 1st frame & CARLA / code state & H3 ref.\ + LoRA & 342 CARLA clips (3.7\,h) & \grcross\ (5.1\,s) \\
GameWM {\tiny\textcolor{grblue}{\citep{he2026gamewm}}} & Rules, state, layout, hit timing & DUV, depth, sem., capsule, sheet, 1st frame & GameWM-engine & H3 ref.\ / prefix + LoRA & Game buffers + screen rec.\ + sheets & \grmark\ (13--18\,FPS) \\
Code World Model 2.0 {\tiny\textcolor{grblue}{\citep{wang2026cwm2}}} & Scene state, multi-gran.\ motion, cam. & Coarse/fine proxies, 1st frame, text & Upstream engine / code & H3 ref.\ + ProForcing & $\sim\!200$\,h multi-gran.\ game + public & \grmark\ (18\,FPS) \\
ContextRenderer {\tiny\textcolor{grblue}{\citep{wang2026contextrenderer}}} & Game state, interactions, style shifts & Multi-format proxy, dyn.\ text, subject refs. & Interactive game engine & Shared-RoPE seq.\ (H3/Wan) & WorldPrism (20k clips, 11 formats) & \grcross \\
M2R {\tiny\textcolor{grblue}{\citep{shin2026m2r}}} & Meshes, object poses, agent boxes & Flat-shaded mesh proxy, 1st frame, text, keys & Explicit mesh world & Additive proxy embed.\ + surface KV memory & $\approx$200k UE episodes (Isekai3D) & \grmark\ (41\,FPS) \\
MemoRenderer {\tiny\textcolor{grblue}{\citep{lin2026memorenderer}}} & Scene state, geometry, instance identity & Normal, instance, world/canon.\ coord.\ maps, 1st frame, text & Code-driven engine & Ch.\ concat.\ + instance KV bank (geom.\ retrieval) & 20k UE/Blender paired clips & \grmark\ (26\,FPS) \\
\midrule
\cmpgroup{7}{Tiers 1--2: Subject and multimodal reference conditioning (18 representative systems)}
CustomCrafter {\tiny\textcolor{grblue}{\citep{wu2025customcrafter}}} & Subject identity (T1) & Subject photos, prompt & \gropen & Staged subject LoRA & 20-subject DreamBooth + LAION & \grcross \\
ConsisID {\tiny\textcolor{grblue}{\citep{yuan2024consisid}}} & Human facial identity (T1) & Face reference + keypoints, prompt & \gropen & Low/high-freq.\ adapters & Curated human-centric video & \grcross \\
PersonalVideo {\tiny\textcolor{grblue}{\citep{li2024personalvideo}}} & Human identity (T1) & ID portrait(s), prompt & \gropen & Late-step ID adapter & Filtered portrait-video pairs & \grcross \\
DreamVideo-2 {\tiny\textcolor{grblue}{\citep{wei2024dreamvideo2}}} & Subject + box trajectory (T1/T2) & Subject image, 2D box masks, prompt & \gropen & Box-masked ref.\ attn. & Segmented subject-motion clips & \grcross \\
Movie Weaver {\tiny\textcolor{grblue}{\citep{liang2025movieweaver}}} & Multi-concept cast (T2) & Face/body/animal refs., anchored text & \gropen & Concept anchor tokens & 100k+ multi-entity clips & \grcross \\
Phantom {\tiny\textcolor{grblue}{\citep{liu2025phantom}}} & Single/multi-subject look (T1/T2) & Reference images, prompt & \gropen & MMDiT window concat. & Cross-modal text-image-video & \grcross \\
CINEMA {\tiny\textcolor{grblue}{\citep{deng2025cinema}}} & Multi-subject cast \& roles (T2) & 1--6 RGBA entity images, prompt & \gropen & MLLM-guided conditioning & 1.46M multi-reference clips & \grcross \\
Concat-ID {\tiny\textcolor{grblue}{\citep{zhong2025concatid}}} & Single/multi-identity (T1/T2) & VAE-encoded face images, prompt & \gropen & 3D self-attn.\ seq.\ concat. & Cross-video paired faces & \grcross \\
SkyReels-A2 {\tiny\textcolor{grblue}{\citep{fei2025skyreelsa2}}} & Characters, props, bg.\ (T2) & Multi-element images, prompt & \gropen & Joint image-text embed. & Curated element-video triplets & \grcross \\
HunyuanCustom {\tiny\textcolor{grblue}{\citep{hu2025hunyuancustom}}} & Subject + audio/video cues (T2) & Ref.\ images, audio, driving video, text & \gropen & LLaVA + AudioNet + patch & Multimodal customized corpus & \grcross \\
MAGREF {\tiny\textcolor{grblue}{\citep{deng2025magref}}} & Multi-subject appearance (T2) & Region-masked subject refs., prompt & \gropen & Masked ch.\ concat. & 4-stage cross-paired video & \grcross \\
TalkingMachines {\tiny\textcolor{grblue}{\citep{low2025talkingmachines}}} & Live dialogue audio (T2) & Portrait image, streaming speech audio & Upstream audio LLM & Local-window audio x-attn. & Distilled causal avatar corpus & \grmark \\
OmniHuman-1.5 {\tiny\textcolor{grblue}{\citep{jiang2025omnihuman15}}} & Script \& gesture plan (T2) & Portrait, speech audio, MLLM plan & MLLM cognitive planner & MMDiT audio/ref.\ branches & Multi-stage avatar video corpus & \grcross \\
Kling-Avatar {\tiny\textcolor{grblue}{\citep{ding2025klingavatar}}} & Multimodal shot blueprint (T2) & Portrait, Whisper audio, blueprint & MLLM director & Audio x-attn.\ + blueprint & Multi-resolution avatar corpus & \grcross \\
BindWeave {\tiny\textcolor{grblue}{\citep{li2026bindweave}}} & Subjects, roles, relations (T2) & Subject images, relational prompt & \gropen & Qwen2.5-VL $\rightarrow$ DiT MLP & Augmented cross-paired refs. & \grcross \\
Kaleido {\tiny\textcolor{grblue}{\citep{zhang2025kaleido}}} & Multi-subject appearance (T2) & Multiple subject images, prompt & \gropen & Reference RoPE (R-RoPE) & 2.5M cross-paired S2V clips & \grcross \\
Kling-Omni {\tiny\textcolor{grblue}{\citep{klingteam2025klingomni}}} & Multimodal context (T2) & Text, images, video references & \gropen & Shifted-window asym.\ attn. & Proprietary omni-modal corpus & \grcross \\
Custom Forcing {\tiny\textcolor{grblue}{\citep{ok2026customforcing}}} & Streaming subject identity (T1) & 5 subject anchor images, prompt & \gropen & Persistent KV + DVA/ACG & None (training-free on Rolling Forcing) & \grmark \\
\end{longtable}
}

\clearpage
\section{Recurring Anti-Overreach Remedies Across Tiers}
\label{app:families}

Table~\ref{tab:parallel} groups five remedies that recur independently at tiers~1--2 and tier~3 to keep conditions from spilling into unintended factors (Section~\ref{sec:same-problem} and Chapter~\ref{sec:architectures}).

\begin{table}[H]
\centering\scriptsize
\caption{\textbf{Five anti-overreach remedies recurring independently at tiers~1--2 and tier~3.} No published study compares a remedy's tiers~1--2 and tier~3 variants under a shared protocol. VRU~=~vulnerable road user.}\label{tab:parallel}
\setlength{\tabcolsep}{2.8pt}
\renewcommand{\arraystretch}{1.12}
\begin{tabularx}{\linewidth}{@{}L{25mm}L{61mm}Y@{}}
\toprule
\cmphead{Remedy family} & \cmphead{Tiers 1--2: Subject \& multimodal references} & \cmphead{Tier 3: Externally constructed structure} \\
\midrule
Stagger conditions across noise steps & CustomCrafter sets subject LoRA weight to 0.4 for the first 5 steps and 0.8 thereafter \citep{wu2025customcrafter}; PersonalVideo injects ID only in the final 25\% of steps \citep{li2024personalvideo} & Code Video Model supplies proxy tokens only in the first 25\% of steps \citep{cvm2026codevideomodel}; BoxWorld enables box grounding at noise $>0.8$ \citep{wu2026boxworld}; DriveCtrl splits high/low-noise adapters \citep{zhao2026drivectrl} \\
Use appearance-insensitive features & RefAlign aligns reference features to DINOv3; dropping alignment lowers overall score (55.73\%$\rightarrow$49.93\%) while inflating copy-paste face similarity (53.15\%$\rightarrow$68.45\%) \citep{wang2026refalign} & Coarse-to-Real conditions on DINOv3 features of coarse CG \citep{gomeznogales2026c2r}; EdenLive fine-tunes DINOv3 to strip white-box shading while preserving geometry \citep{huang2026edenlive} \\
Bind conditions spatially via masks & DreamVideo-2 restricts reference attention using 2D box masks \citep{wei2024dreamvideo2}; MAGREF combines region masks with channel concatenation \citep{deng2025magref} & Wizard restricts character references to expanded (+25\%) skeleton masks \citep{wu2026wizard}; BoxWorld masks cross-attention per 2D box \citep{wu2026boxworld}; BodyBridge masks VRU regions \citep{azer2026bodybridge} \\
Break trivial same-clip pairing & Phantom-Data pairs subjects across contexts (Reward-TA 2.074$\rightarrow$3.827; GPT-4o ID 2.481$\rightarrow$3.041) \citep{chen2025phantomdata}; Concat-ID and Kaleido use cross-video pairs \citep{zhong2025concatid,zhang2025kaleido} & AgentGarten perturbs estimated depth/normals (dropout, warps, noise) \citep{chi2026agentgarten}; EdenLive self-pairs appearance-perturbed clips \citep{huang2026edenlive}; GSExplorer synthesizes degraded 3DGS renders \citep{yu2026gsexplorer} \\
Specify roles via text or position & Movie Weaver binds concept embeddings to anchored prompts (human ID separation 42.9\%$\rightarrow$99.3\%) \citep{liang2025movieweaver}; Kaleido assigns Reference RoPE \citep{zhang2025kaleido} & SolarRenderer pairs untyped proxies with explicit text retention/exclusion rules \citep{fang2026solarrenderer}; RGBX-Next attaches QK modality-type embeddings \citep{zeng2026rgbxnext} \\
\bottomrule
\end{tabularx}
\end{table}

\end{document}